\documentclass[12pt]{article}
\usepackage{times,authblk}
\usepackage[T1]{fontenc}
\RequirePackage{amsthm,amsmath,amsfonts,amssymb}
\usepackage[numbers,square,sort&compress]{natbib}
\usepackage{mathabx,bm}
\usepackage{graphicx}
\usepackage[caption=false]{subfig}
\usepackage{url,verbatim,algorithmic}
\usepackage[ruled,boxed]{algorithm}
\usepackage{enumitem,booktabs,xcolor}
\usepackage[bookmarks=true,bookmarksnumbered=true,colorlinks=true,
  linkcolor=blue,citecolor=blue,urlcolor=blue]{hyperref}

\def\R{\mathbb{R}}                            
\def\P{\mathbb{P}}

\def\EE{\mathbb{E}}

\newcommand{\KL}{\mathrm{KL}}

\newcommand{\norm}[1]{\left\|#1\right\|}

\newcommand{\argmin}{\operatornamewithlimits{argmin}} 
\newcommand{\rank}[1]{\mathrm{rank}\left(#1\right)}

\def\calB{\mathcal{B}}
\def\calC{\mathcal{C}}
\def\calD{\mathcal{D}}
\def\calE{\mathcal{E}}

\def\calH{\mathcal{H}}
\def\calG{\mathcal{G}}

\def\calX{\mathcal{X}}

\def\qc{q_{\textup{c}}}

\def\calN{\mathcal{N}}

\def\op{\textup{op}}

\newcommand{\Gfull}{\calG_{q,H}^{\beta,N}(L,B_\phi)}
\newcommand{\estClass}{\calG_{K_{M}}^{\hat{H}_M,\beta}}

\newcommand{\estimator}{\widehat g_M}

\theoremstyle{plain}
\newtheorem{theorem}{Theorem}

\theoremstyle{definition}
\newtheorem{definition}[theorem]{Definition}
\theoremstyle{plain}
\theoremstyle{definition}

\theoremstyle{plain}
\newtheorem{lemma}[theorem]{Lemma}
\newtheorem{proposition}[theorem]{Proposition}
\theoremstyle{definition}
\newtheorem{remark}[theorem]{Remark}
\theoremstyle{plain}

\theoremstyle{definition}
\newtheorem{assumption}{Assumption}[section]
\theoremstyle{plain}

\numberwithin{equation}{section}
\numberwithin{theorem}{section}

\title{Statistical Limits in Learning Multi-Head Attention Interactions}
\author[1]{Shai Zucker\thanks{\href{mailto:shaizucker@mail.tau.ac.il}{\texttt{shaizucker@mail.tau.ac.il}}}}
\author[2]{Fei Lu\thanks{\href{mailto:feilu@math.jhu.edu}{\texttt{feilu@math.jhu.edu}}}}
\author[1,3]{Inbar Seroussi\thanks{\href{mailto:inbarser@tauex.tau.ac.il}{\texttt{inbarser@tauex.tau.ac.il}}}}
\affil[1]{Department of Applied Mathematics, School of Mathematical Science, Tel Aviv University}
\affil[2]{Department of Mathematics, Johns Hopkins University, Baltimore, USA}
\affil[3]{School of Computer Science, Tel Aviv University}
\date{}

\begin{document}
\maketitle
\begin{abstract}

Multi-head attention aggregates pairwise token interactions, making recovery of the underlying token interaction a statistical inverse problem. We study this problem through an interacting particle system formulation, asking how smoothness and head sparsity determine recovery accuracy and the number of heads needed for estimation. Each head has unknown query-key and value matrices and a $\beta$-H\"{o}lder activation, with head strengths constrained by an $\ell^q$ budget, $0<q\le1$. Under suitable assumptions on the token distribution and interaction class, we establish finite-sample minimax lower bounds and upper bounds for empirical risk minimization that avoid the nonparametric curse of dimensionality.
As the sample size increases, the lower bound distinguishes three regimes: a saturation regime, a balanced regime in which a sample-dependent number of heads is selected, and a dense regime. In the dense regime, the dependence on the available head count $H$ changes at $\qc=2/(2\beta+1)$: the nonparametric term is independent of $H$ under stronger sparsity, $q\le \qc$, but increases with $H$ under weaker sparsity, $q>\qc$. The upper bound exhibits the same transition and, for fixed sequence length, matches the lower bound up to logarithmic factors once both bounds are in the dense regime and the matrix-estimation term does not dominate. 
Balancing approximation and estimation errors in the upper bound yields a sample-dependent choice of the number of heads, which can be substantially smaller than $H$.

\end{abstract}

\section{Introduction}

Multi-head self-attention plays a central role in transformer architectures, which have achieved state-of-the-art performance across a wide range of tasks \citep{vaswani2023attentionneed}. The attention mechanism aggregates pairwise token interactions, but the individual contributions of these interactions are not directly observable. Recovering the underlying pairwise interaction is therefore a statistical inverse problem. This raises the statistical questions of how accurately these interactions can be recovered from training data, how many heads the data can support, and what the trade-offs are between the number of heads, their amplitude, and the structure within each head.
This study aims to answer these questions by establishing minimax rates for learning the multi-head attention interaction of a single attention layer.

We study the interaction recovery problem through an interacting particle system (IPS) formulation. Tokens are viewed as particles, and each token's output from the attention layer is determined by its aggregated pairwise interactions. For a model with $H$ heads, we consider the following interaction model: 
\[
g_\star(x,y)=\sum_{h=1}^H \phi_{\star,h}({x}^\top A_{\star,h}y)W_{\star,h}y,
\]
where the query-key matrices $A_{\star,h}\in\mathbb R^{d\times d}$,
value matrices $W_{\star,h}\in\mathbb R^{d_V\times d}$, and the $\beta$-H\"older
scalar activations $\phi_{\star,h}$ are unknown. We observe $M$ independent
input--output sequences $\calD=\{(X^m,Y^m)\}_{m=1}^M$, each containing
$N\ge2$ tokens $X_i^m\in[-1,1]^d$ and outputs $Y_i^m\in\mathbb R^{d_V}$:
\[
 Y_i^m=\frac1{N-1}\sum_{j\ne i}g_\star(X_i^m,X_j^m)+\eta_i^m,
 \qquad i=1,\ldots,N,
\]
where the centered observation noise is independent of the tokens.
We seek to quantify the sample complexity of recovering $g_\star$.

The model is, in a sense, a generalization of the multi-index model, where each summand contains both an unknown activation function and the attention-matrix parameters. The crucial difference from the multi-index model is that self-attention is nonlocal: each token's output depends on itself and on the aggregation of all the others. To quantify the effect of sparsity in the learned model, we allow unequal contributions across heads; we constrain their strengths by
\[
\|\phi_{\star,h}\|_\infty\le B_\phi\theta_h, \quad 
\sum_{h=1}^H\theta_h^q\le1,\qquad 0<q\le1, 
\]
where $B_\phi>0$ is a constant independent of the head index $h$.
Smaller $q$ imposes stronger sparsity, i.e., fewer heads contribute.  

Our central question is how this sparsity interacts with activation smoothness and matrix complexity to determine the accuracy of kernel recovery.

The distinction between available heads and their effective contributions is
motivated by empirical observations: many trained attention heads can be pruned
with little change in task performance, while a smaller set of specialized heads
can make substantial contributions
\citep{michel_pruning,voita_analyzing}. Our results identify conditions
under which a multi-head interaction is compressible and quantify the
estimation cost of retaining additional heads. They describe statistical
recovery of the attention interaction under the described sparsity assumption, showing that for sparse models some heads can be pruned. 

\subsection{Main contributions}

For a target class $\Gfull$ of $H$-head interaction functions with $\beta$-H\"older smooth activations and head sparsity $q$ (see Definition~\ref{def:full_class}), write
\begin{equation}\label{eq:minimax_risk_intro}
 \mathfrak R_M:=\inf_{\widehat g}\sup_{g_\star\in\Gfull}
 \mathbb E_{g_\star}\|\widehat g-g_\star\|_{L^2_\rho}^2,
\end{equation}
where the infimum is over all measurable estimators $\widehat g$ based on $\calD$, and
$\rho$ is the token-pair exploration measure in Definition~\ref{def:exploration_measures}.

\begin{enumerate}[leftmargin=*,label=\textup{(\arabic*)}]
\item \textbf{Error regimes determined by sample size.}
We derive and optimize a minimax lower bound, identifying three sample-size regimes as $MN$ increases: saturation below order $\log(eH)$, a balanced regime in which the error rate is determined by a sample-dependent number of active heads, and a dense regime above order $H^{2/q}$ (Theorem~\ref{thm:ri_fixed_rates}). These regimes describe how the minimax rate changes as more observations become available.
\item \textbf{A phase transition determined by head sparsity.}
The dependence on the number of available heads changes at
\begin{equation}\label{eq:q_c}
\qc:=\frac{2}{2\beta+1}.
\end{equation}
For $q\le \qc$, the bound has the single-head scalar nonparametric rate $(MN)^{-2\beta/(2\beta+1)}$. For $q>\qc$, many weak heads inflate this rate by the factor $H^{1-\qc/q}$, giving the rate $(MN)^{-2\beta/(2\beta+1)}H^{1-\qc/q}$. Thus, stronger sparsity prevents the dense nonparametric term from growing with $H$, whereas weaker sparsity allows head contributions to accumulate. The upper bound exhibits the same threshold. 
\item \textbf{An upper bound that matches in the dense regime.}
We analyze an empirical risk minimizer with learned matrices and piecewise-polynomial activations (Theorem~\ref{cor:upper_explicit_choices}). Under the described setting, the upper bound matches the lower bound up to logarithmic factors in the dense regime whenever $M\ge D^{2\beta+1}H^{2/q}$, where $D:=2rd+r_V(d+d_V)$ is the effective dimensionality and $N$, the context length, is fixed. The corresponding sample-size conditions are given in~\eqref{eq:matching_sample_size} in Section~\ref{sec:main_results}. More generally, balancing activation approximation, omitted-head error, and estimation error gives, up to logarithmic factors and integer rounding, the balancing choice for the number of heads in the estimator,
\[
\hat{H}_M = \left\lceil\left(\frac{M}{D}\right)^{q/2}\right\rceil\wedge H.
\]
For $M\ge D$, it yields the balanced and dense rates
below. In the balanced regime, surprisingly, this choice suggests an estimator with fewer heads than $H$ can yield a smaller risk bound. This aligns with practical observations and the head-pruning procedure.
\end{enumerate}

\begin{figure}[htbp]
\centering
\includegraphics[width=\linewidth]{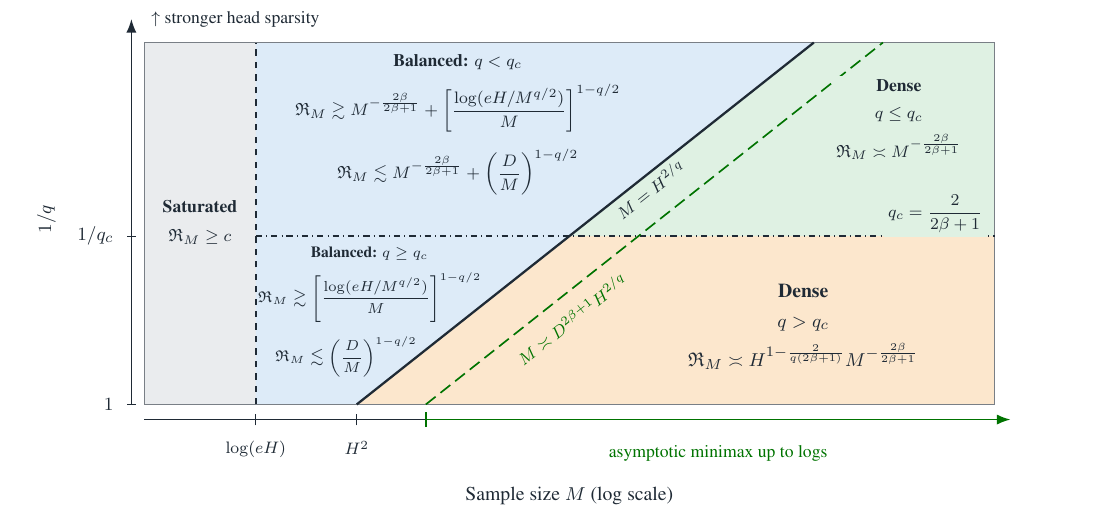}
\caption{Minimax error regimes, showing that the saturation regime is ill-posed. The balanced regions highlight the gap between the upper and lower bounds:
the lower bound has a logarithmic head term coming from nonparametric complexity, whereas the upper bound has $D$-dependent terms coming from parameter estimation.
The green line marks the threshold $M = D^{2\beta+1}H^{2/q}$ above which the bounds match. The diagram presents the rate up to logarithmic factors.}
\label{fig:lower_upper_phase_diagram}
\end{figure}
Precise rates and estimator definitions are given in Section~\ref{sec:main_results}, with proofs and tuning choices in Section~\ref{sec:proofs}. Section~\ref{sec:main_results} also compares the lower and upper bounds, while Section~\ref{sec:discussion} discusses the remaining gap in their dimensional dependence.

Figure~\ref{fig:lower_upper_phase_diagram} summarizes the lower- and upper-bound regimes, including the additional cost of learning the matrices; see Section~\ref{sec:main_results} for a detailed comparison.

\subsection{Related work}

\paragraph*{Structured nonparametric estimation}
Classical nonparametric rates deteriorate with the dimension of the input domain \citep{tsybakov2008introduction,gyorfi2006distribution}. Single-index, additive, and projection-pursuit models exploit lower-dimensional structure to avoid this dependence \citep{gaiffas2007optimal,horowitz_rate_optimal,yuan2016minimax}; related principles underlie estimation guarantees for compositionally structured neural networks and generative models \citep{Schmidt_Hieber_nonparametric,Lin_generative}. Our model is closely related to sparse additive models and multi-index models; unlike these models, it uses an aggregation operator to observe the target-function components. This structure introduces nonlocal dependence among the components and is well motivated by the self-attention mechanism. The nonlocal dependency makes inferring the interaction kernel function an inverse problem. Finally, we infer the kernel as a composition of an unknown kernel function, embedding interaction matrices, and vector projections.

\paragraph*{Approximation and generalization for transformers}
Existing theory studies transformer approximation capabilities \citep{Sato_approximation,Jiao_2,Jiao_1,suzuki_transformers_infinite}, statistical guarantees under compositional or low-dimensional data structure \citep{kohler_transformers,kohler_transformers_overparameterized,transformers_manifolds,Shmidt_hebier_transformers}, and in-context estimation \citep{kim2024transformers,ma2026optimalincontextadaptivitydistributional,shen2026understandingincontextlearningstructured,ching2026efficient}. These works primarily address sequence-level or task-level prediction. Our focus is recovery of the pairwise kernel underlying an attention-style layer from aggregated observations.

\paragraph*{Interacting particle systems and attention}
The IPS perspective has been used to study token clustering, mean-field limits, and transformer design \citep{geshkovski2023mathematical,geshkovski2024_EmergenceClusters,burger2025analysis,dutta2021redesigningtransformerarchitectureinsights}. A separate line of work develops statistical methods for inferring interaction kernels from particle observations \citep{LMT21_JMLR,wang2025optimalminimaxratelearning}. Most directly, \cite{zucker2026minimaxrateslearningpairwise} established minimax rates for scalar, single-head attention-style interactions with an unknown function i.e., without a value matrix and $H=1$. Here, we consider vector-valued multi-head kernels with unknown interaction and value projections, subject to an $\ell^q$ head-sparsity constraint. This structure, motivated by the actual self-attention layer, reveals new statistical regimes of learning.

\paragraph*{Attention beyond softmax}
Several works study alternatives to softmax attention.
ReLU-based mechanisms have been proposed to mitigate extreme-token
phenomena \citep{guo2024activedormantattentionheadsmechanistically},
while Gaussian-kernel, linear, and sigmoid attention provide
alternative ways to weight token interactions
\citep{SOFT,SIMA,sigmoid_attetion}.
These developments motivate our use of unknown, head-specific
scalar functions $\phi_h$, allowing us to study how activation
smoothness and head sparsity jointly determine the difficulty of
learning multi-head interactions. The formulation preserves
bilinear query-key interactions and value projections while allowing the nonlinear activation to be a general $\beta$-H\"older smooth function.

\paragraph*{Organization}
Section~\ref{sec:problem_formulation} introduces the model, risk, and design
assumptions. Section~\ref{sec:main_results} defines the target and estimator
classes and presents the main theorems. Sections~\ref{sec:lower_bound_proofs}
and~\ref{sec:upper_bound_proofs} prove the minimax lower and upper bounds, respectively. Section~\ref{sec:simulations} provides numerical simulations supporting the theory. Section~\ref{sec:discussion} discusses the results and concludes.

\paragraph*{Notation} For nonnegative quantities $a$ and $b$, write $a\lesssim b$ if
$a\le C[\log(eM)]^k b$ for constants $C>0$ and $k\ge0$ independent of the
sample size $M$, head count $H$, and embedding dimension $d$. Write
$a\asymp b$ if $cb\le a\le Cb$ for constants $c,C>0$ with the same
independence. Tokens take values in $\calC_d:=[-1,1]^d$, and the $L^2_\rho$ norm of an interaction $g:\calC_d\times\calC_d\to\mathbb R^{d_V}$ is defined in Section~\ref{sec:problem_formulation}. $\EE_{g_\star}$ and $\mathbb P_{g_\star}$ denote expectation and probability under the data distribution generated by the interaction $g_\star$.

\section{Problem formulation} \label{sec:problem_formulation}

\subsection{Model setup and learning task}

Pairwise token interactions are the main building blocks of the self-attention mechanism.
For one attention head, $h$, the query and key maps generate the bilinear form
\[
\frac{\langle Q_h x,K_h y\rangle}{\sqrt{d}} = x^\top A_h y, \qquad A_h:=\frac{Q_h^\top K_h}{\sqrt{d}}. 
\]
Thus, the bilinear form $x^\top A_hy$ can be viewed as a weighted correlation variable that describes the query-key interaction. These interactions are then passed through a scalar activation function and projected into the output vector $V_h=XW_h^\top$ via the value matrix $W_h$, summing over projected interactions to produce each token's output. 

Motivated by the self-attention structure, we consider a semi-parametric attention interaction model. The model preserves the pairwise structure above while allowing the scalar activations to be unknown functions. 

For integers $d,d_V,H\ge1$ and $N\ge2$, the target pairwise interaction is of the following form:
\begin{equation}\label{eq:multihead_Vectorized_gstar}
g_\star(x,y) := \sum_{h=1}^H \phi_{\star,h} \big(x^\top A_{\star,h}y\big)W_{\star,h}y, \qquad x,y\in \calC_d := [-1,1]^d 
\end{equation}
Here each $\phi_{\star,h}$ is a scalar activation function associated with head $h$,
each $A_{\star,h}\in\R^{d\times d}$ encodes a query-key interaction, and each
$W_{\star,h}\in\R^{d_V\times d}$ maps the interaction into a value vector. Given an input token sequence $X=(X_1,\dots,X_N)\in \calC_d^N$ with $N\ge 2$, the output sequence $Y=(Y_1,\dots,Y_N)$ of the model is the average of the pairwise interactions with additive observation noise: 
\begin{align}\label{eq:multihead_vectorized_data}
Y_i
&=
\frac1{N-1}\sum_{j\neq i} g_\star(X_i,X_j)+\eta_i,
\end{align} 
where $Y_i,\eta_i\in\R^{d_V}$.
In operator notation, the model can be written as the interaction operator $R_{g_\star}$ acting on the token sequence $X=(X_1,\dots,X_N)$:
\[
Y = R_{g_\star}[X]+\eta, 
\]
where 
$\eta=(\eta_1,\dots,\eta_N)\in(\R^{d_V})^N$,
and the operator $R_{g_\star}:\calC_d^N\to (\R^{d_V})^N $ is defined as the average of the pairwise interactions:
\begin{equation*}\label{eq:Rg_multihead}
R_g[X]_i := \frac1{N-1}\sum_{j\neq i}g(X_i,X_j)\in\R^{d_V}
\end{equation*}
for any measurable $g:\calC_d\times\calC_d\to\R^{d_V}$.

Our model differs from the standard softmax self-attention by replacing the sequence-dependent softmax denominator by the fixed average $1/(N-1)$ and using unknown, head-specific scalar activations. This pairwise formulation extends the scalar pairwise formulation \citep{zucker2026minimaxrateslearningpairwise} and offers an isolated interaction with only simplified normalization. Related models include the unnormalized self-attention surrogate in \cite{geshkovski2023mathematical} and ReLU and linear attention
variants that omit softmax normalization \citep{guo2024activedormantattentionheadsmechanistically,von2023transformers}.
The resulting pairwise structure isolates the interaction mechanism and
permits us to quantify the effects of activation smoothness and head sparsity.

Our goal is to characterize the minimax risk of estimating the unknown pairwise interaction $g_\star$ from $M$ i.i.d. input--output sequences 
of model \eqref{eq:multihead_vectorized_data}:
\[
\begin{aligned}
\calD = \{(X^m,Y^m)\}_{m=1}^M,
\qquad  &X^m=(X_1^m,\dots,X_N^m)\in \calC_d^N,
\\
&Y^m=(Y_1^m,\dots,Y_N^m)\in (\R^{d_V})^N. 
\end{aligned}
\]

Recovering $g_\star$ identifies how one token influences another before
aggregation. This permits comparison of pairwise mechanisms and assessment of
the error caused by removing heads, rather than only comparison of their
outputs on complete sequences. Different head parameterizations can represent
the same kernel, so our target is the interaction function itself, not a unique
decomposition into matrices and activations.

The observations contain only averages of these pairwise contributions.
Consequently, recovery is an inverse problem: an error bound for the aggregated
outputs must be transferred to a bound for the kernel. The coercivity inequality
in Lemma~\ref{lem:coercivity} makes this transfer possible under our token
assumptions, with error measured on token pairs explored by the data.

The pairs $(X_i,X_j)$ are observed through the distribution of sampled
sequences; therefore, the natural object to look at is the estimation error weighted by the distribution of token pairs. We denote this measure as the \textit{exploration measure}, and it is defined as follows: 
 
\begin{definition}[Exploration measures]\label{def:exploration_measures}
For measurable $B\subseteq\calC_d^2$, define the empirical exploration measure
\[
\rho_M(B) :=\frac{1}{MN(N-1)} \sum_{\ell=1}^M\sum_{i=1}^N\sum_{j\ne i} \mathbf 1_{\{(X_i^\ell,X_j^\ell)\in B\}}.
\]
Its population counterpart is
\[
\rho(B):=\EE[\rho_M(B)] =\frac{1}{N(N-1)}\sum_{i=1}^N\sum_{j\ne i} \P\big[(X_i,X_j)\in B\big].
\]
\end{definition}

We study the rate of the estimation error defined by this measure 
$\|g_\star - \widehat g\|_{L_{\rho}^2}^2$, where the $L^2_\rho$ norm is defined for any measurable $g:\calC_d\times\calC_d\to\R^{d_V}$, as 
$\norm{g}_{L^2_\rho}^2 := \int_{\calC_d\times\calC_d}\norm{g(x,y)}_2^2 \rho(dx,dy) 
$.

\subsection{Model assumptions and  definitions} 
We introduce the classes in which the target activation function $\phi_h$, the interaction matrix $A_h$, and the value matrix $W_h$ reside. The size and the properties of these classes determine the statistical difficulty of the estimation problem. 
We bound the magnitude of $x^\top Ay$ uniformly over $x,y\in\calC_d$, ensuring the activation arguments lie in  $[-\bar a,\bar a]$.
We also bound the Euclidean norm of the value vector $Wy$ uniformly
over $y\in\calC_d$. Together, these bounds give
$\|\phi(x^\top Ay)Wy\|_2\le\bar w\|\phi\|_\infty$ for each head.
\begin{definition}[Query-key and value matrix class]
\label{def:parameter_class}
For $\bar a,\bar w>0$, $1\le r\le d$, and
$1\le r_V\le\min(d,d_V)$, define
\begin{equation}\label{eq:theta_AV_def}
\Theta_{A,W}:=\left\{(A,W):
\begin{array}{l}
 A\in\R^{d\times d},\quad \rank{A}\le r,\quad
 \sup_{x,y\in\calC_d}|x^\top Ay|\le\bar a,\\[1mm]
 W\in\R^{d_V\times d},\quad \rank{W}\le r_V,\quad
 \sup_{y\in\calC_d}\|Wy\|_2\le\bar w
\end{array}\right\}.
\end{equation}
\end{definition}

Next we specify the regularity of the scalar activation functions
$\phi_h$. We place the activations in a
H\"older class. This is a common assumption in nonparametric and semiparametric estimation, as the H\"older class, and specifically its smoothness exponent $\beta$, determines the estimation error rate in many nonparametric problems \citep{tsybakov2008introduction}. 
\begin{definition}[H\"older class]\label{def:holder_class}
For $R\ge0$, $\bar a>0$, and $\ell_\beta:=\lceil\beta\rceil-1$, define
\begin{equation}\label{eq:holder_class_def}
\calC^\beta(R,\bar a):= \left\{ f:[-\bar a,\bar a] \to \R : \sum_{j=0}^{\ell_\beta}\norm{f^{(j)}}_\infty + \sup_{u \neq v \in [-\bar a, \bar a]}\frac{|f^{(\ell_\beta)}(u)-f^{(\ell_\beta)}(v)|} {|u-v|^{\beta-\ell_\beta}}  \le R \right\}.
\end{equation}
\end{definition}

We consider additive observation noise independent of
the tokens.

\begin{assumption}[Noise distribution]\label{assumption:noise}
The noise vectors $\eta^m\in(\R^{d_V})^N$ are centered, independent of the particles $X^m$, and satisfy:
\begin{enumerate}[label=(B\arabic*)]
\item\label{assump:noise_subG} For constants $c,C_\eta>0$ independent of $i,M,N$,
\[
 \max_{i\in[N]}\EE[e^{c\|\eta_i\|_2^2}]\le C_\eta.
\]
\item\label{assump:noise_kl} The noise has a density $p_\eta$ satisfying, for $c_\eta>0$ independent of $M,N$,
\[
\int_{\R^{N\times d_V}} p_\eta(u)\log\frac{p_\eta(u)}{p_\eta(u+v)} du
\le c_\eta \norm{v}_2^2
\qquad \forall v\in\R^{N\times d_V}.
\]
\end{enumerate}
\end{assumption}

Condition~\ref{assump:noise_subG} is used
only for the upper bound, and condition~\ref{assump:noise_kl} only
for the lower bound; a similar condition is considered in \cite{tsybakov2008introduction}. These conditions are quite mild and can be applied to various noise distributions. 
For example, independent noise vectors
$\eta_i\sim\mathcal N(0,\sigma^2I_{d_V})$, with fixed $\sigma>0$,
satisfy both conditions.

Our upper bound result requires additional assumptions on the token design. In particular, we require the tokens within a sequence to be exchangeable and conditionally independent.
These assumptions 
simplify the inverse problem and may be replaced by weaker constraints; see \cite{wang2025optimalminimaxratelearning, zucker2026minimaxrateslearningpairwise} for a discussion and the references therein.
These assumptions yield a coercivity condition on the
operator $R_g$, allowing us to derive bounds on the interaction kernel $g$ from bounds on the operator $R_g[X]$ (Lemma~\ref{lem:coercivity}). These assumptions hold, for example, when the tokens $(X_i)$ are i.i.d., or more generally, when they are conditionally iid given a latent variable.

\begin{assumption}[Token distribution]\label{assumption:data_dist}
The random vector $X=(X_1,\ldots,X_N)\in\calC_d^N$ satisfies:
\begin{enumerate}[label=(A\arabic*)]
\item\label{assump:exchangeable}
$X_1,\ldots,X_N$ are exchangeable.
\item\label{assump:conditional_independence}
For each $i\in[N]$, there exists a $\sigma$-algebra
$\calX_i\supseteq\sigma(X_i)$ such that the collection
$\{X_j:j\ne i\}$ is conditionally independent and identically distributed
given $\calX_i$.
\end{enumerate}
\end{assumption}

The lower bound uses compatible collections of localized interaction
functions with uniformly positive normalized energy, as specified in
Definition~\ref{def:ri_interaction_collection}. The following
matrix-based condition supplies one such construction.

Let $(X,X')\sim\rho$ denote a random token pair, with $X'$ the second
token.  For a matrix pair
$(A_h,W_h)$, set $U_h:=X^\top A_hX'$. Define the probability measure
$\mu_h$ on $(\mathbb R,\mathcal B(\mathbb R))$ by

\begin{equation*} \label{eq:conditional_sigma_definition}
 \mu_h(B) := \mathbb P(U_h\in B), \qquad B\in\mathcal B(\mathbb R).
\end{equation*}

Next, we introduce the notion of norm compatibility between the heads.

\begin{definition}
\label{def:compatible_matrix_collection}
For $1\le C_R\le H$, a collection $(A_h,W_h)_{h=1}^H\in\Theta_{A,W}^H$
is $C_R$-compatible if
\begin{equation}\label{eq:compatibility}
 \left\|\sum_{h=1}^H f_h(U_h)W_hX'\right\|_{L^2_\rho}^2
 \le C_R\sum_{h=1}^H\|f_h(U_h)W_hX'\|_{L^2_\rho}^2
\end{equation}
for every collection of measurable functions
$f_h:[-\bar a,\bar a]\to\mathbb R$ satisfying
$\|f_h(U_h)W_hX'\|_{L^2_\rho}<\infty$ for all $h$.

\end{definition}

\begin{assumption}
\label{assump:conditional_sigma}
For a fixed $1\le C_R\le H$, there exists a $C_R$-compatible collection
$(A_h,W_h)_{h=1}^H\in\Theta_{A,W}^H$, intervals
$I_h=[\alpha_h,\alpha_h+\ell_h]\subset[-\bar a,\bar a]$ with
$\ell_h\ge\ell_*>0$ and constants $c_{\mathrm{sc}},\kappa>0$ such that the law $\mu_h$ satisfies

\begin{equation}\label{eq:mu_lower_bound}
 \mu_h(B)\ge c_{\mathrm{sc}}\operatorname{Leb}(B)
 \quad\text{for every Borel }B\subseteq I_h,\quad h\in[H]
\end{equation}
and the projected second moment satisfies
\begin{equation}\label{eq:second_moment_lower_bound}
 \operatorname{tr}(W_h^\top W_h\Sigma_h(u))\ge\kappa
 \quad\text{for }\mu_h\text{-almost every }u\in I_h,\quad h\in[H],
\end{equation}
where $\Sigma_h(u):=\EE[X' (X')^\top\mid U_h=u]$. The constants $\ell_*,c_{\mathrm{sc}},\kappa$ are uniform over the
dimensions, head counts, and token laws indexed by $N$ under
consideration.
\end{assumption}

The two conditions prevent the effects of head components from being invisible in the observations. Condition~\ref{eq:mu_lower_bound} ensures that for each head there exists an interval on which each $U_h$ has a uniformly positive probability density. Condition~\eqref{eq:second_moment_lower_bound} ensures that the value projection does not annihilate the signal. 
For i.i.d.\ tokens uniform on $\calC_d$, Proposition~\ref{prop:CR_ddV_example} with $C_R=1$ verifies the assumptions
for every $H\le dd_V$.
\section{Main results} \label{sec:main_results}
We first define the target class over which we examine the minimax rate, then state the lower bound and the upper bound, which we prove using an empirical risk minimizer over a piecewise polynomial class. Proofs follow in Section~\ref{sec:proofs}.

We consider the following multi-head vectorized interaction class that the target interaction $g_\star$ belongs to, which is defined by composition of the $\beta$-H\"older smooth activation and matrices from the matrix class. 

\begin{definition}[Target function class]\label{def:full_class}
For $\beta,L,B_\phi>0$ and $0<q\le1$, set $\calB_{\ell^q}(1):=\left\{\theta\in[0,1]^H:\sum_{h=1}^H\theta_h^q\le1\right\}$ and define

\[
\calG_{q,H}^{\beta,N}(L,B_\phi)
=\left\{
\begin{aligned}
&g(x,y)=\sum_{h=1}^H \phi_h(x^\top A_h y)\,W_h y\;:\;\\
&\exists\,\theta=(\theta_1,\ldots,\theta_H)\in\calB_{\ell^q}(1),\quad
\forall h\in[H],\\
&\phi_h\in\calC^\beta(L\theta_h,\bar a),\quad
\|\phi_h\|_\infty\le B_\phi\theta_h,\\
&(A_h,W_h)\in\Theta_{A,W}
\end{aligned}
\right\}.
\] 
\end{definition}

The coordinate $\theta_h$ is the effective strength of head $h$. For $0<q\le1$, the
constraint $\|\theta\|_{\ell^q}^q\le1$ is a head-sparsity level: it allows a few
large heads or many weaker ones but penalizes spreading equal mass across many
heads, since if there are $m$ active heads that have comparable strengths, then each $\theta_h$
is of order at most $m^{-1/q}$. In particular, $q=1$ is the least restrictive sparsity (mass may be shared across heads), while smaller $q$ forces stronger concentration. A similar
formalism is used for sparse additive models in \cite{yuan2016minimax}.

The size of a sum of head interactions depends on how their outputs
align in $L^2_\rho$. The compatibility inequality in \eqref{eq:compatibility} bounds its squared
norm by $C_R$ times the sum of the individual squared norms, uniformly
over the interaction kernel function strength of each head. We use this condition
to restrict the representations allowed for the target. Since the
same interaction kernel may have several head representations, we
require the existence of one compatible representation. 
\begin{assumption}[Target class]
\label{assump:target_compatibility}
There exists a constant $C_R\ge 1$ independent of $H$ and $D$ such that 

$g_\star\in\Gfull(C_R)$, where
\[
 \Gfull(C_R):=\left\{g\in\Gfull:\text{$g$ admits a
 $C_R$-compatible representation}\right\}.
\]
Here, a function admits a $C_R$-compatible representation if there exists a representation of the form \eqref{eq:multihead_Vectorized_gstar} with $(A_h,W_h)_{h=1}^H$ $C_R$-compatible as in Definition~\ref{def:compatible_matrix_collection}.
\end{assumption}

\begin{remark}
By Cauchy--Schwarz, every collection $(A_h,W_h)_{h=1}^H\in\Theta_{A,W}^H$ is $H$-compatible, so
$\Gfull(H)=\Gfull$. If the output ranges of the matrices $W_h$ are
pairwise orthogonal, then \eqref{eq:compatibility} is an equality with
$C_R=1$. Considering a constant $C_R<H$ restricts the collections of matrix pairs used to represent the target
class. Similar norm conditions appear in sparse additive and multiple-kernel
models
\citep{meier_norm_inequality,Yuan_Kernel_Nurom_inequality,Raskutti_Sparse_minimax,yuan2016minimax}. 
\end{remark}

\subsection{Minimax lower bound}
The lower bound follows from an information-theoretic construction of
interaction functions with different combinations of active heads and
scalar activations. 

Optimizing the construction over the number of active heads and the
activation resolution yields the sample-size regimes below.
Recall the minimax interaction risk defined in \eqref{eq:minimax_risk_intro}.

\begin{theorem}[Lower bound]
\label{thm:ri_fixed_rates}
Consider the
class parameters in Definitions~\ref{def:parameter_class}
and~\ref{def:full_class} and the  model~\eqref{eq:multihead_vectorized_data}. 
Assume noise independent of the tokens satisfying \ref{assump:noise_kl}, and that 
Assumption~\ref{assump:conditional_sigma} holds.
There is a constant $c>0$, which may depend on $C_R, c_{\mathrm{sc}}, \kappa$ and noise constants, but not on $H,M,N$, such that
for $0<q\le \qc$ with $\qc$ as in \eqref{eq:q_c},
\begin{equation}\label{eq:lower_explicit_small_q}
\mathfrak R_{M}\ge c
\begin{cases}
1
&MN\le\log(eH),\\[2mm]
\displaystyle
(MN)^{-\frac{2\beta}{2\beta+1}}
+\left(\frac{\log(eH
/(MN)^{\frac{q}{2}}
)}{MN}\right)^{1-\frac{q}{2}}
&\log(eH)<MN<H^{\frac{2}{q}},\\[3mm]
\displaystyle (MN)^{-\frac{2\beta}{2\beta+1}}
&MN\ge H^{\frac{2}{q}},
\end{cases}
\end{equation}
and for $\qc < q\le1$,
\begin{equation}\label{eq:lower_explicit_large_q}
\mathfrak R_{M}\ge c
\begin{cases}
1
&MN\le\log(eH),\\[2mm]
\displaystyle
\left(\frac{\log(eH
/(MN)^{\frac{q}{2}}
)}{MN}\right)^{1-\frac{q}{2}}
&\log(eH)<MN<H^{\frac{2}{q}},\\[3mm]
\displaystyle
(MN)^{-\frac{2\beta}{2\beta+1}}
H^{1-\frac{\qc}{q}}
&MN\ge H^{\frac{2}{q}}.
\end{cases}
\end{equation}
\end{theorem}

\subsection{Estimator and upper bound}
We obtain an upper bound by minimizing the empirical squared loss over a
class of interactions with at most ${\hat{H}_M}$ heads. Each head has freely chosen
query-key and value matrices, while its scalar activation is a bounded
piecewise polynomial. The head count ${\hat{H}_M}$ and the total number of polynomial
intervals $K_M$ control the tradeoff between approximation error and
estimation error. We first define the scalar activation class, then the
interaction class and the estimator.

\begin{definition}[Piecewise-polynomial class]
\label{def:piecewise_polynomial_activations}
Fix $\beta>0$, take
$B_0\ge C_{\mathrm{app}}\max\{L,B_\phi\}$, where $C_{\mathrm{app}}>0$ is the
approximation constant of Lemma~\ref{lem:holder_stable_piecewise_approximation}, depending
only on $\beta$ and $\bar a$, and let
$s:=\max\{\lfloor\beta\rfloor,1\}$. 
For an integer $K\ge1$, let $\mathcal P_K^s$ be the space of
continuous piecewise polynomials of degree at most $s$ on
$[-\bar a,\bar a]$, with $K$ equal-length pieces.
For $a\in[0,1]$, define
\[
\Phi_K^s(a):=
\left\{\phi\in\mathcal P_K^s: \|\phi\|_\infty\le B_0a, \sup_{\substack{u,v\in[-\bar a,\bar a]\\u\ne v}} \frac{|\phi(u)-\phi(v)|}{|u-v|^{\min\{\beta,1\}}} \le B_0a
\right\}.
\]
\end{definition}

The target has at most $H$ heads, whereas the estimator uses at most $\hat{H}_M$
heads, where $\hat{H}_M$ may differ from $H$, with freely learned matrices. The approximation argument chooses the $\hat{H}_M$ target heads with the largest strength parameters $\theta_h$ to construct a candidate in the estimator class. 

\begin{definition}[$\hat{H}_M$-head estimator class]\label{def:estimator_class}
For integers $1\le \hat{H}_M\le H$ and $K_M\ge2{\hat{H}_M}$, define
\begin{equation}\label{eq:sparse_estimator_class}
\mathcal{G}_{K_M}^{\hat{H}_M,\beta}:=
\left\{
\begin{array}{@{}l@{}}
\displaystyle g(x,y)=\sum_{h=1}^{\hat{H}_M}\phi_h(x^\top A_hy)W_hy:\\[2pt]
(A_h,W_h)\in\Theta_{A,W},\quad a_h\in[0,1],\quad
\sum_{h=1}^{\hat{H}_M}a_h^q\le1,\\[2pt]
K_{M,h}\ge1,\quad \sum_{h=1}^{\hat{H}_M}K_{M,h}\le K_M,\quad
\phi_h\in\Phi_{K_{M,h}}^{s}(a_h)
\end{array}
\right\}.
\end{equation}
\end{definition}

Here $K_M$ encodes the number of intervals across all $\hat{H}_M$ activation functions, and $K_{M,h}$ is the specific number of intervals for each head. Combining the scalar activation class with query-key
and value matrices forms the full $\hat{H}_M$-head kernel estimator class. We bound the amplitude through the aggregation over $\hat{H}_M$ using the $a_h$ parameters, and the resolutions of the piecewise polynomials $K_{M,h}$ share the
total interval budget $K_M$. 

The estimator class is uniformly bounded. Indeed, for every
$g\in\estClass$,
\begin{equation}\label{eq:uniform_bound}
\|g(x,y)\|_2
\le
\sum_{h=1}^{\hat{H}_M}\|\phi_h\|_\infty\|W_hy\|_2
\le
B_0\bar w\sum_{h=1}^{\hat{H}_M} a_h
\le
B_0\bar w\sum_{h=1}^{\hat{H}_M} a_h^q
\le B_0\bar w,
\end{equation}
where we used the uniform bound on the value vectors, $0<q\le1$, and
$0\le a_h\le1$. The same bound holds for every
$g_\star\in\Gfull$ with $B_0$ replaced by $B_\phi$. 

\paragraph*{Empirical risk minimizer (ERM)}
For $g:\calC_d\times\calC_d\to\R^{d_V}$, define the empirical squared loss,
averaged over the $M$ observed sequences and the $N$ tokens in each
sequence, by
\begin{equation*}\label{eq:upper_empirical_risk_sparse}
\calE_M(g) := \frac1N\sum_{i=1}^N\calE_M^{(i)}(g), 
\qquad
\calE_M^{(i)}(g) := \frac1M\sum_{\ell=1}^M \|Y_i^\ell-R_g[X^\ell]_i\|_2^2.
\end{equation*}
Throughout the error analysis of the upper bound, we consider the empirical risk minimizer over the $\hat{H}_M$-head estimator class in Definition~\ref{def:estimator_class}:
\begin{equation}\label{eq:erm}
\estimator
\in
\argmin_{g\in\estClass}\calE_M(g).
\end{equation}
We prove an upper bound using the above ERM estimator. 
The integer
$\hat{H}_M$ is a tuning parameter, and the target function may have up to $H$ heads. 
To analyze the estimator, we approximate the target by keeping its $\hat{H}_M$ strongest heads and approximating their scalar activations by piecewise polynomials. The variance is controlled by a covering-number bound for the learned $\hat{H}_M$-head class.

\begin{theorem}
\label{cor:upper_explicit_choices}

Assume \ref{assump:exchangeable}--\ref{assump:conditional_independence}
and centered noise independent of the tokens satisfying \ref{assump:noise_subG}.
Let $D:=2rd+r_V(d+d_V)$. For $M\ge D$, there exist choices of $\hat{H}_M,K_M$ that
make the ERM \eqref{eq:erm} satisfy the following bounds up to logarithmic
factors in $M$.
For $0<q\le \qc$ with $\qc$ as in \eqref{eq:q_c},
\begin{equation}\label{eq:upper_explicit_rate}
\sup_{g_\star\in{\Gfull(C_R)}}\EE\|\widehat g_M-g_\star\|_{L^2_\rho}^2\\[2mm]
\lesssim
(N-1)
\begin{cases}
M^{-\frac{2\beta}{2\beta+1}} +\left(\frac{D}{M}\right)^{1-\frac{q}{2}}
& D\le M< DH^{\frac{2}{q}}
\\[3mm]
M^{-\frac{2\beta}{2\beta+1}} +\frac{HD}{M}
& M\ge DH^{\frac{2}{q}}.
\end{cases}
\end{equation}
For $\qc<q\le1$,
\begin{multline}
\label{eq:upper_explicit_rate_large_q}
\sup_{g_\star\in{\Gfull(C_R)}}\EE\|\widehat g_M-g_\star\|_{L^2_\rho}^2
\lesssim (N-1)
\begin{cases}
\left(\frac{M}{D}\right)^{\frac{q-\qc}{2}
} M^{-\frac{2\beta}{2\beta+1}} +\left(\frac{D}{M}\right)^{1-\frac{q}{2}}
& D\le M<DH^{\frac{2}{q}}
\\[3mm]
H^{1-\frac{\qc}{q}} M^{-\frac{2\beta}{2\beta+1}} +\frac{HD}{M}
& M\ge DH^{\frac{2}{q}}.
\end{cases}
\end{multline}
\end{theorem}

The lower and upper bounds (Theorems~\ref{thm:ri_fixed_rates}
and~\ref{cor:upper_explicit_choices}) identify a common nonparametric
rate but differ in the cost of learning the matrices and in their
dependence on sequence length. In the
comparison below, we hold $N$ and

suppress logarithmic factors in the upper bound.
The matching statements concern the compatible target class
$\Gfull(C_R)$: the lower-bound construction lies in this class and hence
also gives a lower bound on $\Gfull$, whereas the upper bound is uniform
over $\Gfull(C_R)$.

\paragraph*{Avoiding the curse of dimensionality}
Although the interaction kernel depends on a pair of $d$-dimensional tokens, each unknown activation is univariate. Consequently, the nonparametric exponent $2\beta/(2\beta+1)$ is independent of the ambient dimensions. With the remaining model constants held fixed, dimension affects the bounds through the matrix-estimation complexity $D=2rd+r_V(d+d_V)$, which grows linearly with the input and output dimensions for fixed ranks.
\paragraph*{Sample-size regimes}
The lower bound distinguishes three sample-size regimes. 
\begin{itemize}
      \item When
$MN\le\log(eH)$, the minimax risk is bounded below by a positive
constant. This is a finite-sample saturation regime: the observations
cannot reliably distinguish even a coarse collection of possible active
heads. 
\item In the balanced regime
$\log(eH)< MN< H^{2/q}$, the lower bound contains the
following term
\[
 \left[\frac{\log(eH/(MN)^{\frac{q}{2}})}{MN}\right]^{1-\frac{q}{2}}.
\]
This term represents the cost of the active dominant heads; a similar term appears also in the sparse additive model \citep{yuan2016minimax}.
When $q\le\qc$,
the single-head nonparametric term may be of the same order or larger.
\item In the dense regime $MN\ge H^{2/q}$, the lower bound has the rate
\[
 (MN)^{-\frac{2\beta}{2\beta+1}}
 \max\{1,H^{1-\frac{\qc}{q}}\}.
\]
This shows that the combination of smoothness and sparsity determines the cost of the active heads.  
\end{itemize}

\paragraph*{Tightness of the bounds} 
For fixed sequence length, once $M \ge DH^{2/q}$, both the upper bound and lower bound retain all $H$ heads, and the upper bound becomes
\[
 M^{-\frac{2\beta}{2\beta+1}}\max\{1,H^{1-\frac{\qc}{q}}\}
 +\frac{HD}{M}.
\]
Consequently, entering the dense regime alone need not give matching
bounds: the matrix-estimation term must also be no larger than the
nonparametric term. In particular, both conditions hold for 
\begin{equation}\label{eq:matching_sample_size}
 M\ge
 \begin{cases}
 \max\{(DH)^{2\beta+1},\,DH^{\frac{2}{q}}\},&q\le \qc,\\[1mm]
 D^{2\beta+1}H^{\frac{2}{q}},&q>\qc.
 \end{cases}
\end{equation}  
The case $q>\qc$ is the green line in Figure~\ref{fig:lower_upper_phase_diagram}. Beyond these
scales, the bounds match.

\paragraph*{The smoothness threshold $\beta=1/2$}
The restriction $0<q\le1$ makes $\beta=1/2$ a threshold for the phase transition to exist.
If $0<\beta\le1/2$, then $\qc\ge1$, so every $q\in(0,1]$ lies at or
below $\qc$. The dense nonparametric rate therefore has no growing
factor in $H$. If $\beta>1/2$, then $\qc<1$ and the
range $\qc<q\le1$ becomes available: many weak heads increase the dense
rate by $H^{1-\qc/q}$.

This conclusion may seem counterintuitive: for rougher activations
($\beta\le1/2$), the dense rate does not grow with $H$, whereas for
smoother activations it can. The absence of an explicit
$H$ factor might suggest that rougher functions are easier to
estimate. However, the comparison must also account for the sample-size exponent
and the dense-regime condition. This condition gives
$H\le (M/D)^{q/2}\le M^{q/2}$. Hence, when $q>\qc$,
\[
 H^{1-\frac{\qc}{q}}M^{-\frac{2\beta}{2\beta+1}}
 \le M^{-(1-\frac{q}{2})}.
\]
Since $1-q/2\ge1/2$, the smooth multi-head rate decays at least as fast
as $M^{-1/2}$, even when $H$ grows up to the dense-regime boundary.
By contrast, for $0<\beta\le1/2$, the exponent
$2\beta/(2\beta+1)$ is at most $1/2$. For rougher activations, the slower
nonparametric decay already governs the difficulty; additional
smoothness improves that decay enough for the cost of distributing
signal across many heads to become visible.

\section{Proofs of the minimax theorems} \label{sec:proofs}

\subsection{Lower bound}
\label{sec:lower_bound_proofs}

We construct the lower-bound hypotheses by selecting localized interaction
functions whose linear combinations satisfy a lower norm bound.

Each such function is associated with one head
and one scalar bump and has the form
$v(x,y)=\psi(x^\top Ay)\,Wy$. Here, $\psi$ localizes $x^\top Ay$ to a small interval and $Wy$ is the corresponding value vector.
The definition below states the conditions needed on the interactions to prove the lower bound.
Proposition~\ref{prop:sigma_interaction_collection} establishes its existence.

\begin{definition}[Compatible collections of interactions]
\label{def:ri_interaction_collection}
Fix $C_R$, $c_b>0$, $C_b>0$, $B_b>0$ and an integer $L_0\ge1$.
A compatible collection of localized interaction functions at resolution $L_0$
is specified by matrix pairs $(A_h,W_h)_{h=1}^H\in\Theta_{A,W}^H$ and scalar functions
$\psi_{h,k}$, $h\in[H]$, $k\in[L_0]$ satisfying:
\begin{enumerate}[label=\textup{(\roman*)}]
\item\label{item:ri_bump_regularity} For each $h$, the scalar bump supports are pairwise disjoint, and for
every $b\in[-1,1]^{L_0}$,
\[
 \sum_{k=1}^{L_0}b_k\psi_{h,k}
 \in\calC^\beta(C_b,\bar a),\qquad
 \left\|\sum_{k=1}^{L_0}b_k\psi_{h,k}\right\|_\infty
 \le B_b L_0^{-\beta}.
\] 
\item\label{item:ri_bump_energy} The localized interaction functions
\[
 v_{hk}(x,y)=\psi_{h,k}(x^\top A_hy)W_hy
\]
satisfy $\|v_{hk}\|_{L^2_\rho}^2\ge c_b L_0^{-2\beta-1}$.

\item\label{item:ri_bump_compatibility} For every real coefficient array $(a_{h, k})$ the function $\sum_k a_{h, k} v_{hk}$ satisfies 

\begin{equation}\label{eq:ri_collection_upper}
    \left\|\sum_{h,k}a_{hk}v_{hk}\right\|_{L^2_\rho}^2
    \le C_R\sum_h\left\|\sum_k a_{hk}v_{hk}\right\|_{L^2_\rho}^2.
\end{equation}

\end{enumerate}
The collection may depend on $\rho$ and $L_0$, but is fixed across all
hypotheses at that resolution.
\end{definition}

Next, we show that a compatible collection of localized interaction functions exists at any resolution $L_0$. The proof is given in Section~\ref{subsec:proof_compatible_interaction}.
\begin{proposition}[Construction of localized interaction functions]
\label{prop:sigma_interaction_collection}
Under Assumption~\ref{assump:conditional_sigma}, for every integer
$L_0\ge1$ there exists a compatible collection of localized interaction functions satisfying the conditions of Definition~\ref{def:ri_interaction_collection} with the same constants     
$C_R,c_b,C_b,B_b$ at every resolution $L_0$.

\end{proposition}

\begin{remark}
For i.i.d.\ tokens uniform on $\calC_d$, coordinate value matrices
give pairwise $L^2_\rho$-orthogonal head interactions for every
$H\le dd_V$. Proposition~\ref{prop:CR_ddV_example}
uses this construction to verify Assumption~\ref{assump:conditional_sigma}
and show compatibility with $C_R=1$ and $\ell_*,c_{\mathrm{sc}},\kappa$ independent of
$d,d_V,H,N,M$.
\end{remark}

To use a collection from
Definition~\ref{def:ri_interaction_collection} in the lower bound, we need
more than positive energy for each individual interaction. Different heads
can cancel, so well-separated coefficient arrays need not produce
well-separated interaction kernels. The compatibility condition controls
the norm of a sum from above; it does not by itself rule out this
cancellation. Lemma~\ref{lem:ri_rectangular_selection} extracts a subcollection
on which a lower norm bound also holds.

For fixed $C_R$, the retained number of heads is comparable to $H$,
with the same number of bumps in each head. This rectangular array lets
the packing vary both the active heads and their bump signs, while the
lower norm bound transfers coefficient separation to separation in
$L^2_\rho$. The precise selection lemma and its proof are given in
Section~\ref{sec:proof_ri_rectengular_selection}.

Combining the selection and packing arguments with the comparison
between the retained head count and $H$ gives the following pre-optimized
lower bound. Its proof appears in
Section~\ref{sec:proof_preoptimized_lower_bound}.

\begin{theorem}[Pre-optimized lower bound]
\label{thm:preoptimized_lower_bound}
Assume noise independent of the tokens satisfying \ref{assump:noise_kl}
and Assumption~\ref{assump:conditional_sigma}. For $M\ge1$ and $N\ge2$,
there is $c>0$ such that
\begin{equation}\label{eq:ri_preoptimized}
 \mathfrak R_M
 \ge c\max_{\substack{1\le m\le H\\J\in\mathbb N,\ J\ge1}}
 \min\left\{
 m^{1-2/q}J^{-2\beta},
 \frac{m\log(eH/m)+mJ}{MN}
 \right\}.
\end{equation}
Here $c$ may depend on $C_R,\beta,q,L,B_\phi,\bar a,\bar w,c_b,C_b,B_b,c_\eta$,
but not on $H,M,N$.
\end{theorem}

\paragraph*{Main steps of the proof}
The proof builds on the preceding constructions and consists of the following steps. 
\begin{enumerate}
    \item \textbf{Construction of interaction hypotheses.} The lower bound uses an information-theoretic argument: we construct interaction kernels that are separated by a controlled positive distance in $L^2_\rho$ but are difficult to distinguish from the observations. This yields unavoidable estimation error, as in standard nonparametric lower-bound arguments \citep{tsybakov2008introduction}. Each head activation is a linear combination of the localized bumps as in Definition~\ref{def:ri_interaction_collection}, whose existence follows from Proposition~\ref{prop:sigma_interaction_collection}. Lemma~\ref{lem:ri_rectangular_selection} selects a subcollection with $J$ bumps per retained head. On this subcollection, the squared $L^2_\rho$ norm of a linear combination is bounded below by a constant times $J^{-(2\beta+1)}$ times the sum of the squared coefficients. This prevents cancellation from destroying the separation of the hypotheses.
    \item \textbf{Hypothesis separation.} Lemma~\ref{lem:matrix_packing} 
    constructs coefficient arrays with different sets of $m$ active heads among the $H_0$ retained heads and different signs on their $J$ bumps. The logarithm of the number of arrays is bounded below by a constant times $m\log(eH_0/m)+mJ$, and distinct arrays have squared coefficient distance at least $mJ/2$. Scaling each active activation by $\tau m^{-1/q}$, with $\tau>0$ sufficiently small, ensures the squared interaction separation
    \[
    \|g_B^\tau-g_{B'}^\tau\|_{L^2_\rho}^2
    \ge c\tau^2m^{1-\frac{2}{q}}J^{-2\beta},\qquad B\ne B',
    \]
for some constant $c>0$.
    \item \textbf{KL bound.} Using the noise shift condition~\ref{assump:noise_kl}, we bound the statistical distance between each hypothesis and the zero interaction to show that they are difficult to distinguish from the observations:
    \[
    \mathrm{KL}(\mathbb P_{g_B^\tau},\mathbb P_0)
    \le c MN\,\tau^2m^{1-\frac{2}{q}}J^{-2\beta},
    \]
    for some constant $c>0$.
    \item \textbf{Lower bound on the estimation error.} We choose $\tau$ so that the hypotheses remain in the target class and their KL divergences are small relative to the logarithmic hypothesis count. Fano's inequality (Lemma~\ref{lem:holder_fano_risk}) then implies that every estimator has expected squared error at least a constant times the squared separation for at least one hypothesis. Substituting this choice of $\tau$ gives the minimum in~\eqref{eq:ri_preoptimized}; maximizing over $m$ and $J$, with the retained-head comparison, yields the stated lower bound.
\end{enumerate}

We can now prove the lower bound by optimizing the choices of $m$ and $J$ in \eqref{eq:ri_preoptimized} for the different regimes. \\
\begin{proof}[Proof of Theorem~\ref{thm:ri_fixed_rates}]
First, we show that for all regimes the minimal lower bound matches the single-head case ($m=1$ in \eqref{eq:ri_preoptimized}), which reduces the lower bound to the standard nonparametric scalar case.
Choose 
\[
 m=1,\qquad J=\left\lceil(MN)^{\frac{1}{2\beta+1}}\right\rceil.
\]
Since $(MN)^{1/(2\beta+1)}\le J\le2(MN)^{1/(2\beta+1)}$, both
terms in the minimum are bounded below by a constant multiple of
$(MN)^{-2\beta/(2\beta+1)}$. Hence
\begin{equation}\label{eq:cor_single_head_rate}
 \inf_{\widehat g}\sup_{g_\star\in\Gfull(C_R)}
 \mathbb E_{g_\star}\|\widehat g-g_\star\|_{L^2_\rho}^2
 \ge c (MN)^{-\frac{2\beta}{2\beta+1}},
\end{equation}
for some constant $c>0$.
We use this minimal bound throughout the regimes, but the regimes highlight different behavior through changes in the optimal choice of $m$ and $J$. 

\paragraph*{Saturation regime: $MN\le\log(eH)$}
Choose $m=J=1$ in~\eqref{eq:ri_preoptimized}. Then
\[
 \min\left\{1,\frac{\log(eH)+1}{MN}\right\}=1,
\]
which proves the first line of both displayed bounds.

\paragraph*{Balanced regime: $\log(eH)<MN<H^{2/q}$}
Set
\begin{equation}\label{eq:lower_support_optimizer}
 m_*:=\left(\frac{MN}{\log(eH/(MN)^{\frac{q}{2}})}\right)^{q/2},
 \qquad m=\lfloor m_*\rfloor,\qquad J=1.
\end{equation}
Here $1\le m_*<H$, since
$1\le\log(eH/(MN)^{q/2})\le\log(eH)<MN$ and $(MN)^{q/2}<H$.
Moreover,
\begin{align*}
 \log(eH/m_*)
 &=\log(eH/(MN)^{\frac{q}{2}})
   +\frac q2\log\!\bigl(\log(eH/(MN)^{\frac{q}{2}})\bigr)\\
 &\asymp\log(eH/(MN)^{\frac{q}{2}}),\\
 m_*^{1-\frac{2}{q}}
 &=\frac{m_*\log(eH/(MN)^{\frac{q}{2}})}{MN}
 =\left(\frac{\log(eH/(MN)^{\frac{q}{2}})}{MN}\right)^{1-\frac{q}{2}}.
\end{align*}
Using $m_*/2\le m\le m_*$  gives
\[
 m^{1-\frac{2}{q}}\ge m_*^{1-\frac{2}{q}},\qquad
 \frac{m\log(eH/m)+m}{MN}
 \ge\frac{m_*\log(eH/(MN)^{\frac{q}{2}})}{2MN}.
\]
Thus~\eqref{eq:ri_preoptimized} yields
\begin{equation}\label{eq:cor_selection_rate}
 \inf_{\widehat g}\sup_{g_\star\in\Gfull(C_R)}
 \mathbb E_{g_\star}\|\widehat g-g_\star\|_{L^2_\rho}^2
 \ge c
 \left(\frac{\log(eH/(MN)^{q/2})}{MN}\right)^{1-\frac{q}2}
\end{equation}
for some constant $c>0$.
Combining~\eqref{eq:cor_selection_rate} with the single-head
bound~\eqref{eq:cor_single_head_rate}, using
$\max\{a,b\}\ge(a+b)/2$, proves the second line
of~\eqref{eq:lower_explicit_small_q}.
For $q\ge \qc$, the single-head term is dominated by the selection term:
\[
 (MN)^{-\frac{2\beta}{2\beta+1}}
 \le (MN)^{-(1-q/2)}
 \le\left(\frac{\log(eH/(MN)^{q/2})}{MN}\right)^{1-q/2}.
\]
This gives the second line of~\eqref{eq:lower_explicit_large_q}.

\paragraph*{Dense regime: $MN\ge H^{2/q}$}
For $q\le \qc$, the choice $m=1$ in the single-head construction gives
the nonparametric rate appearing in the theorem. For $q>\qc$, choose
\[
 m=H,\qquad
 J=\left\lceil\left(\frac{MN}{H^{2/q}}\right)^{1/(2\beta+1)}\right\rceil.
\]
The expression inside the ceiling is at least one. Therefore
\begin{align*}
 H^{1-2/q}J^{-2\beta}
 &\ge 2^{-2\beta}(MN)^{-\frac{2\beta}{2\beta+1}}
                  H^{1-\frac{2}{q(2\beta+1)}},\\
 \frac{H\log(eH/H)+HJ}{MN}
 &\ge\frac{HJ}{MN}
 \ge (MN)^{-\frac{2\beta}{2\beta+1}}
                  H^{1-\frac{2}{q(2\beta+1)}}.
\end{align*}
Substitution in~\eqref{eq:ri_preoptimized} proves the third line
of~\eqref{eq:lower_explicit_large_q}. At $q=\qc$, the power of $H$ is
zero, so the single-head construction already gives the same rate.

The same risk lower bounds hold over $\Gfull$ by the inclusion
$\Gfull(C_R)\subseteq\Gfull$.
\end{proof}

\subsection{Upper bound for the ERM}\label{sec:upper_bound_proofs}

The proof of this theorem is based on the following key lemmas.
We first prove the coercivity lemma (Lemma~\ref{lem:coercivity}) which allows us to analyze the error over interactions by using the aggregated observations. When decomposing the aggregated errors, exchangeability \ref{assump:exchangeable} allows us to show that the cross terms are nonnegative by conditional independence \ref{assump:conditional_independence} and therefore control the error by the kernels' error.

\begin{lemma}[Coercivity]\label{lem:coercivity}
Under \ref{assump:exchangeable}--\ref{assump:conditional_independence},
with $N\ge2$ and centered noise independent of $X$, every pair
$g,g_\star\in L^2_\rho(\calC_d\times \calC_d;\mathbb R^{d_V})$ satisfies
\begin{equation}\label{eq:coercivity_multihead}
\frac1{N-1}\norm{g-g_\star}_{L^2_\rho}^2
\le
\calE_\infty(g)-\calE_\infty(g_\star),
\end{equation}
where $\calE_\infty(g):=\frac1N\EE\big[\norm{Y-R_g[X]}_2^2\big]$.
\end{lemma}
The proof of Lemma~\ref{lem:coercivity} is given in
Appendix~\ref{app:upper_bound}. \\

We use the coercivity lemma and decompose
the population excess risk into the terms $T_{\mathrm{approx},M}$, $T_{\mathrm{var},M}$, and
$T_{\mathrm{trunc},M}$ in \eqref{eq:error_decomposition} accounting for the approximation error, estimation error, and the noise truncation, respectively. The ERM bounds
$\EE T_{\mathrm{approx},M}$ by the best approximation error in the estimator class.
Keeping the $\hat{H}_M$ strongest target heads and allocating the polynomial
intervals among them controls this error through the scalar approximation
bound in Lemma~\ref{lem:holder_stable_piecewise_approximation} and target compatibility.
This step accounts for both the approximation of the retained activations and
the error from omitting weaker heads.

To control the estimation term $T_{\mathrm{var},M}$, the proof compares the original
losses with losses for radially truncated observations $Y_{i,M}$.
Lemma~\ref{lem:truncated_regression_reduction} bounds the change in
$T_{\mathrm{var},M}$ when the losses are centered at the truncated
conditional mean. Theorem~\ref{thm:hamers_kohler} and Lemma~\ref{lem:sparse_covering} then control the loss deviations
from their mean. Lemma~\ref{lem:truncation_remainder} bounds
$T_{\mathrm{trunc},M}$, the change in population excess risk.
Lemma~\ref{lemma:upper_bound_preoptimized} gives the full error bound
for each choice of $\hat{H}_M$ and $K_M$.

Note that the estimator remains the ERM of the
original observations defined in \eqref{eq:erm}; our analysis simply takes into account the error in truncation of the target due to the unbounded noise. 

Combining these estimates
gives Lemma~\ref{lemma:upper_bound_preoptimized} below. For its statement, define
\begin{equation}\label{eq:L3M_def_sparse}
    B_M:=\log M,
    \qquad
    L_{3,M}:=C_0B_M^4,
    \qquad
    \lambda_M:=C\frac{L_{3,M}\log(CMK_M\hat{H}_M)}{M}.
\end{equation}
Here $C_0\ge1$ is a sufficiently large absolute constant.

\begin{lemma}[Pre-optimized upper bound]
\label{lemma:upper_bound_preoptimized}

Assume conditions \ref{assump:exchangeable}--\ref{assump:conditional_independence} and that the
noise satisfies
\ref{assump:noise_subG}.
Fix $0<q\le1$ and $1\le C_R\le H$ throughout the target class and choose $B_0$ as in~equation~\eqref{eq:B0_approximation_choice}. Let $\estimator$ be the ERM in \eqref{eq:erm}, and assume $\beta>0$.
Then, for every $M,N \ge2$, $1\le \hat{H}_M\le H$, and $K_M\ge2\hat{H}_M$,
\begin{align}
\sup_{g_\star\in{\Gfull(C_R)}} \EE\|\estimator-g_\star\|_{L^2_\rho}^2
&\le
C(N-1)
\Bigg[
\Gamma_{\hat{H}_M}^{2\beta+1}K_M^{-2\beta} +\mathbf 1_{\{\hat{H}_M<H\}}\hat{H}_M^{1-2/q}
\notag\\
&\qquad
+\lambda_M\left\{K_M+\hat{H}_M(2rd+r_V(d+d_V))\right\} +\frac{\log M}{M} \Bigg],
\label{eq:sparse_preoptimized}
\end{align}
where
\begin{equation} \label{def:gamma_def}
\Gamma_{\hat{H}_M}:=
\begin{cases}
1 & q\le 2/(2\beta+1)\\[1mm]
\hat{H}_M^{1-\frac{2}{q(2\beta+1)}} & q>2/(2\beta+1).
\end{cases}
\end{equation}
\end{lemma}

\begin{proof}[Proof of Lemma~\ref{lemma:upper_bound_preoptimized}]
Define the auxiliary thresholds
\begin{equation}\label{eq:upper_M0}
 B_*:=\max\{B_0,B_\phi\}\bar w,\qquad
M_0:=\left\lceil\exp\!\left(\max\left\{1,1+B_*\right\}\right)\right\rceil, 
\end{equation}
so that $B_{M_0}\ge\max\{1,B_*\}$ for $B_M=\log M$. 

We first prove the bound for $M\ge M_0$, so that 
$B_M\ge\max\{1,B_*\}$. The bounded range $2\le M<M_0$ is handled
at the end by enlarging the risk-bound constant.
\paragraph*{Step 1: Decomposition}
By Lemma~\ref{lem:coercivity}, with $c_{\calH}:=(N-1)^{-1}$,
\begin{equation}\label{eq:coercive_main}
c_{\calH} \EE\big[\norm{\widehat g_M-g_\star}_{L^2_\rho}^2\big]
\le
\EE[\calE_\infty(\widehat g_M)-\calE_\infty(g_\star)], 
\end{equation}
where
$\calE_\infty(g):=N^{-1}\EE\|Y-R_g[X]\|_2^2$ is the untruncated
population risk and $\calE_\infty(\widehat g_M) = N^{-1}\EE[ \|Y-R_{\widehat g_M}[X]\|_2^2 \mid \calD_M]$ is the conditional population
risk evaluated on $(X,Y)$ independent of $\calD_M:=\{(X^m,Y^m)\}_{m=1}^M$.
Define the truncated outputs $Y_{i,M}$:  
\[
Y_M = (Y_{1,M},\ldots,Y_{N,M}), \quad 
Y_{i,M}:=
\begin{cases}
Y_i,& \norm{Y_i}_2\le B_M,\\
B_M\dfrac{Y_i}{\norm{Y_i}_2},& \norm{Y_i}_2>B_M.
\end{cases}
\]    
To control the error, we decompose the excess risk into three terms. Set
\begin{align}
T_{\mathrm{approx},M}
&:=2\{\calE_M(\estimator)-\calE_M(g_\star)\}, 
\label{eq:T1M_upper}\\
T_{\mathrm{var},M}
&:=\frac1N\EE\big[\|Y_M-R_{\estimator}[X]\|_2^2\mid\calD_M\big]
-\frac1N\EE\big[\|Y_M-R_{g_\star}[X]\|_2^2\big]-T_{\mathrm{approx},M},
\label{eq:T2M_upper}\\
T_{\mathrm{trunc},M}
&:=\frac1N\EE\big[\|Y-R_{\estimator}[X]\|_2^2\mid\calD_M\big]
-\frac1N\EE\big[\|Y-R_{g_\star}[X]\|_2^2\big]
\notag\\
&\qquad
-\frac1N\EE\big[\|Y_M-R_{\estimator}[X]\|_2^2\mid\calD_M\big]
+\frac1N\EE\big[\|Y_M-R_{g_\star}[X]\|_2^2\big].
\label{eq:T3M_upper}
\end{align}
Adding and subtracting the truncated empirical and population risks in \eqref{eq:coercive_main} gives
\begin{align}
\EE\|\estimator-g_\star\|_{L^2_\rho}^2
& \le 
c_{\calH}^{-1} \EE[\calE_\infty(\widehat g_M)-\calE_\infty(g_\star)] \notag \\
& = c_{\calH}^{-1} 
\left(\EE T_{\mathrm{approx},M} + \EE T_{\mathrm{var},M} + \EE T_{\mathrm{trunc},M}\right). \label{eq:error_decomposition}
\end{align}
The first term $\EE T_{\mathrm{approx},M}$ is the approximation bias, the second term $\EE T_{\mathrm{var},M}$ is the sample variance, and the third term $\EE T_{\mathrm{trunc},M}$ is the truncation error. 

We shall now bound each of these terms separately.

\paragraph*{Step 2: Approximation term $T_{\mathrm{approx},M}$}
Since $\estimator$ minimizes $\calE_M(g)$ over $g\in\estClass$, we have 
\begin{align*}
\frac12\EE T_{\mathrm{approx},M}
&=  \EE[\calE_M(\estimator)-\calE_M(g_\star)] 
\le \EE[ \inf_{g\in\estClass } [ \calE_M(g)-\calE_M(g_\star)]] \\
&\le \inf_{g \in \estClass} \EE[\calE_M(g)-\calE_M(g_\star)]  
= \inf_{g \in \estClass}
\left\{\calE_\infty(g)-\calE_\infty(g_\star)\right\}.
\end{align*}
Recall that, for deterministic $g$,
$\calE_\infty(g)= \frac{1}{N}\sum_{i=1}^N\EE\|Y_i-R_g[X]_i\|_2^2$ and
$Y_i=R_{g_\star}[X]_i+\eta_i$. Since $\eta_i$ is centered and independent of $X$, we have
\[
\calE_\infty(g)-\calE_\infty(g_\star) = \frac1N\sum_{i=1}^N\EE\|R_{g-g_\star}[X]_i\|_2^2
\le
\|g-g_\star\|_{L^2_\rho}^2.
\]
Hence, the approximation term is bounded by
\begin{equation}\label{eq:T1M_upper_bound}
\EE T_{\mathrm{approx},M}
\le
2\inf_{g \in \estClass}\|g-g_\star\|_{  L^2_\rho}^2,
\end{equation}  
and it remains to select a function $\widetilde g\in \estClass$ that approximates $g_\star$ well.

Fix $g_\star\in\Gfull(C_R)$ and choose a representation
\[
g_\star(x,y)=\sum_{h=1}^H
\phi_{\star,h}(x^\top A_{\star,h}y)W_{\star,h}y
\]
whose collection is $C_R$-compatible, as guaranteed by
Assumption~\ref{assump:target_compatibility}. Let $\theta_h$ be the
corresponding head strengths in Definition~\ref{def:full_class}
and relabel the heads so that
$\theta_1\ge\cdots\ge\theta_H\ge0$.

To select $\widetilde g\in \estClass$ (defined in \eqref{eq:sparse_estimator_class}), we fix the true matrices $(A_{\star,h},W_{\star,h})$ and approximate only $\phi_{\star,h}$, as the class contains the candidate with the true matrices. For each selected head $h\in[\hat{H}_M]$, let $K_{M,h}$ be the number of intervals assigned
to the approximation of its scalar activation.  
For each retained head $h\in[\hat{H}_M]$, let
$p_h\in\Phi_{K_{M,h}}^s(\theta_h)$ be the piecewise polynomial approximation
to $\phi_{\star,h}$ given by Lemma~\ref{lem:holder_stable_piecewise_approximation}. The choice of $B_0$ in
Definition~\ref{def:piecewise_polynomial_activations} ensures both the envelope and
the required global $\min\{\beta,1\}$-H\"older bound. Moreover,
\[
 \|p_h-\phi_{\star,h}\|_\infty
 \le C_{\mathrm{app}}L\theta_hK_{M,h}^{-\beta}.
\]
Now define the candidate function that approximates the $\hat{H}_M$ strongest heads of $g_\star$: 
\[
    \widetilde g(x,y):=\sum_{h=1}^{\hat{H}_M} p_h(x^\top A_{\star,h}y)W_{\star,h}y.
\]
Then $\widetilde g \in \estClass$, because
$\sum_{h=1}^{\hat{H}_M} \theta_h^q\le1$.
Both $\widetilde g$ and $g_\star$ use the target's weight matrices, with zero activations on omitted heads in $\widetilde g$.
Then
\begin{align} \label{eq:approximation_split}
\|\widetilde g-g_\star\|_{L^2_\rho}^2
&\le
C_R\sum_{h = 1}^{\hat{H}_M}
\|(p_h-\phi_{\star,h})(x^\top A_{\star,h}y)W_{\star,h}y\|_{L^2_\rho}^2 \notag  \\
&\qquad
+C_R\sum_{h > \hat{H}_M}
\|\phi_{\star,h}(x^\top A_{\star,h}y)W_{\star,h}y\|_{L^2_\rho}^2 \notag \\
&\le
C\sum_{j=1}^{ \hat{H}_M}\theta_{j}^2K_{M,j}^{-2\beta}
+C\sum_{j>{ \hat{H}_M}}\theta_{j}^2.  
\end{align}
Now we optimize for $K_{M,j}$: minimize
$\sum_j\theta_{j}^2t_j^{-2\beta}$ subject to $\sum_jt_j\le K_M/2$ and
$t_j>0$.

Apply Lemma~\ref{lem:budget_allocation_upper} with budget
$K_M/2$ on the indices for which $\theta_{j}>0$, round those $t_j$ up,
and assign one interval to each zero-weight index.  The resulting integer
allocation has total at most $K_M/2+{ \hat{H}_M}\le K_M$  and cannot increase the
positive-weight approximation error, so by \eqref{eq:budget_allocation_min}
\[
\sum_{j=1}^{ \hat{H}_M}\theta_{j}^2K_{M,j}^{-2\beta}
\le
C K_M^{-2\beta}
\left(\sum_{j=1}^{ \hat{H}_M}\theta_{j}^{2/(2\beta+1)}\right)^{2\beta+1}.
\]
Applying \eqref{eq:T1M_upper_bound} and \eqref{eq:approximation_split} and the allocation bound above gives
\begin{equation}\label{eq:T1_final_upper}
\EE T_{\mathrm{approx},M}
\le
C\left[
K_M^{-2\beta}
\left(\sum_{j=1}^{ \hat{H}_M}\theta_{j}^{2/(2\beta+1)}\right)^{2\beta+1}
+\sum_{j>{ \hat{H}_M}}\theta_{j}^2
\right].
\end{equation}
The two summands are the head-approximation bias and the omitted-head
tail, respectively.  Lemma~\ref{lem:lq_uniform_bounds} bounds them uniformly over
$\theta\in\calB_{\ell^q}(1)$, and we obtain
\begin{equation}\label{eq:ET_1}
\EE T_{\mathrm{approx},M}
\le
C\left[
\Gamma_{\hat{H}_M}^{2\beta+1}K_M^{-2\beta}
+\mathbf 1_{\{\hat{H}_M<H\}}{ \hat{H}_M}^{1-2/q}
\right].
\end{equation}

\paragraph*{Step 3: Variance term $T_{\mathrm{var},M}$} 

By \eqref{eq:uniform_bound} both $\estimator$ and $g_\star$ are
bounded by $B_*$. Since $M\ge M_0$, \eqref{eq:upper_M0} gives
$B_M\ge\max\{1,B_*\}$, as required for the bounded-loss argument below.

Set $\widetilde R_{g_\star}[X]_i:=\EE[Y_{i,M}\mid X]$ and define
\[
f_g(X,Y_M):=\frac1N\sum_{i=1}^N
\left(\|Y_{i,M}-R_g[X]_i\|_2^2
-\|Y_{i,M}-\widetilde R_{g_\star}[X]_i\|_2^2\right).
\]
Using the independent test observation $(X,Y_M)$, set
\[
\widetilde T_{\mathrm{var},M}
:=\EE\big[f_{\widehat g_M}(X,Y_M)\mid\calD_M\big]
-\frac{2}{M}\sum_{m=1}^M f_{\widehat g_M}(X^m,Y_M^m).
\]
Lemma~\ref{lem:truncated_regression_reduction} gives
\begin{equation}\label{eq:T2_truncated_regression_reduction}
\left|\EE T_{\mathrm{var},M}-\EE\widetilde T_{\mathrm{var},M}\right|
\le C\frac{\log M}{M}.
\end{equation}
Since $\widehat g_M\in\estClass$,
\begin{equation}\label{eq:tail_T2_multihead}
\widetilde T_{\mathrm{var},M}
\le\sup_{g\in\estClass}
\left\{\EE\big[f_g(X,Y_M)\big]
-\frac{2}{M}\sum_{m=1}^M f_g(X^m,Y_M^m)\right\}.
\end{equation}
We apply \cite[Theorem~3.1]{hamers2006nonasymptotic}, stated as
Theorem~\ref{thm:hamers_kohler}, to this class of losses.
Conditional-mean orthogonality gives
\begin{equation}\label{eq:truncated_pythagoras}
\EE\big[f_g(X,Y_M)\big]=\frac1N\sum_{i=1}^N
\EE\|R_g[X]_i-\widetilde R_{g_\star}[X]_i\|_2^2.
\end{equation}
The responses, predictions, and conditional means have norm at most $B_M$.
By \eqref{eq:truncated_pythagoras} and Jensen's inequality over $i$,
\begin{equation}\label{eq:averaged_loss_moments}
|f_g|\le4B_M^2,\qquad \EE f_g\ge0,\qquad
\EE f_g^2\le16B_M^2\,\EE f_g. 
\end{equation}
Indeed, the absolute value of the $i$th summand is at most
$4B_M\|R_g[X]_i-\widetilde R_{g_\star}[X]_i\|_2$, so squaring the
average and taking expectations proves the last inequality.
With $c_2=(32B_M^2)^{-1}$, it follows that
\[
\EE f_g-\frac2M\sum_{\ell=1}^M f_g(X^\ell,Y_M^\ell)
\le2\left\{\EE f_g-\frac1M\sum_{\ell=1}^M f_g(X^\ell,Y_M^\ell)
-c_2\EE f_g^2\right\}.
\]
For a probability measure $\nu$ on $\calC_d^2$, consider the metric
$d_{1,\nu}(g,\widetilde g):=\int\|g(x,y)-\widetilde g(x,y)\|_2\,\nu(dx,dy)$,
and let $\calN(\varepsilon,\estClass,d_{1,\nu})$ be the covering number of $\estClass$ at
radius $\varepsilon$ with respect to $d_{1,\nu}$.
For any $g,\widetilde g\in\estClass$, the triangle inequality gives
\begin{align}
&\frac1{MN}\sum_{\ell=1}^M\sum_{i=1}^N
\|R_g[X^\ell]_i-R_{\widetilde g}[X^\ell]_i\|_2
\notag\\
&\quad\le\frac1{MN(N-1)}
\sum_{\ell=1}^M\sum_{i=1}^N\sum_{j\ne i}
\|g(X_i^\ell,X_j^\ell)-\widetilde g(X_i^\ell,X_j^\ell)\|_2
= d_{1,\rho_M}(g,\widetilde g).
\label{eq:averaged_prediction_cover}
\end{align}
Let $\rho_{2M}$ be the exploration measure of
Definition~\ref{def:exploration_measures}, applying Theorem~\ref{thm:hamers_kohler} over the loss, using
this covering comparison with $\rho_{2M}$ in place of $\rho_M$ and $R=4B_M^2$, $c_2=(32B_M^2)^{-1}$
and $\varepsilon=1/M$ gives
\begin{equation}\label{eq:T2_averaged_expected}
\EE\widetilde T_{\mathrm{var},M}
\le \frac{CB_M^2}{M}\,
\EE\log\calN\left(\frac1{4MB_M},\estClass,d_{1,\rho_{2M}}\right)
+\frac CM.
\end{equation}
Applying Lemma~\ref{lem:sparse_covering} at radius $1/(4MB_M)$ yields

\[
\begin{aligned}
&\log\calN\left(\frac1{4MB_M},\estClass,d_{1,\rho_{2M}}\right)\\
&\qquad\le C\{K_M+\hat{H}_M(2rd+r_V(d+d_V))\}\log(CMB_MK_M\hat{H}_M).
\end{aligned}
\]
Since $\log M\le M$ for $M\ge2 $ and $B_M=\log M$,
\[
 \log(CMB_MK_M\hat{H}_M)\le C'\log(C'MK_M\hat{H}_M),\qquad M\ge2,
\]
after enlarging the fixed constant. Consequently,
\begin{align*}
\EE\widetilde T_{\mathrm{var},M}
&\le C\frac{B_M^2}{M}
\{K_M+\hat{H}_M(2rd+r_V(d+d_V))\}\log(CMK_M\hat{H}_M)+\frac CM\\
&\le C\frac{L_{3,M}}M
\{K_M+\hat{H}_M(2rd+r_V(d+d_V))\}\log(CMK_M\hat{H}_M).
\end{align*}
The final inequality follows from $B_M\ge1$ for $M\ge M_0$ and
$B_M^2\le B_M^4=L_{3,M}/C_0$ by~\eqref{eq:L3M_def_sparse}.
Combining this with \eqref{eq:T2_truncated_regression_reduction} proves
\begin{equation}\label{eq:T2_final_upper}
\EE T_{\mathrm{var},M}
\le C\lambda_M\{K_M+\hat{H}_M(2rd+r_V(d+d_V))\}
+C\frac{\log M}{M}.
\end{equation}

\paragraph*{Step 4: Bound on the truncation error $\EE[T_{\mathrm{trunc},M}]$}
For $M\ge M_0$,
\[
\norm{R_{g_\star}[X]_i}_2\le B_\phi\bar w\le B_M,
\qquad
\norm{R_{\estimator}[X]_i}_2\le B_0\bar w\le B_M.
\]
Applying Lemma~\ref{lem:truncation_remainder} with
$a=R_{g_\star}[X]_i$ and $a=R_{\estimator}[X]_i$ gives
\begin{equation}\label{eq:T3_final_upper}
|\EE T_{\mathrm{trunc},M}|
\le
C\frac{\log M}{M}.
\end{equation}

Now that all error terms are bounded, substituting the bound on
$\EE T_{\mathrm{approx},M}$ (\eqref{eq:ET_1}) together with \eqref{eq:T2_final_upper} and
\eqref{eq:T3_final_upper} into \eqref{eq:error_decomposition} proves
\begin{align*}
\sup_{g_\star\in{\Gfull(C_R)}}
\EE\|\estimator-g_\star\|_{L^2_\rho}^2
&\le
C(N-1)
\Bigg[
\Gamma_{\hat{H}_M}^{2\beta+1}K_M^{-2\beta}
+\mathbf 1_{\{\hat{H}_M<H\}}\hat{H}_M^{1-2/q}
\\&\qquad
+\lambda_M\{K_M+\hat{H}_M(2rd+r_V(d+d_V))\}
+\frac{\log M}{M}
\Bigg]
\end{align*}
with $\Gamma_{\hat{H}_M}$ as in \eqref{def:gamma_def}.
For $2\le M<M_0$, boundedness gives
$\EE\|\estimator-g_\star\|_{L^2_\rho}^2\le4B_*^2$, whereas
$\log M/M\ge\log2/M_0$. Increasing $C$ to at least
$4B_*^2M_0/\log2$ proves the same displayed bound in this range,
since $N-1\ge1$. If $C\ge 4B_*^2M_0/\log2$ we can rescale $C$ to obtain the resulting bound. This completes the proof for every $M\ge2$.
\end{proof}

Using Lemma~\ref{lemma:upper_bound_preoptimized}, we can now prove
Theorem~\ref{cor:upper_explicit_choices} by balancing the choices of $K_M$ and $\hat{H}_M$. Similar to the lower-bound optimization, these parameters control two sources of
complexity: the resolution of each activation and the number of active
heads. For fixed $\hat{H}_M$, balancing polynomial approximation against the
scalar estimation cost $K_M/M$ yields the term
$\Gamma_{\hat{H}_M} M^{-2\beta/(2\beta+1)}$, up to logarithmic factors. The same
threshold $\qc=2/(2\beta+1)$ determines whether its head-count factor grows
with $\hat{H}_M$. Increasing $\hat{H}_M$ also reduces the omitted-head error
${\hat{H}_M}^{1-2/q}$ until $\hat{H}_M=H$, when that error vanishes.

The upper bound additionally pays ${\hat{H}_M}D/M$, where
$D=2rd+r_V(d+d_V)$, for learning the head matrices. Balancing this cost
against the omitted-head error suggests $(M/D)^{q/2}$ heads rounded up
and constrained to lie between $1$ and $H$. The comparison
$\hat{H}_M\asymp(M/D)^{q/2}$ applies in the range $D\le M\le DH^{2/q}$.

We are now ready to prove our second main theorem. 

\begin{proof}[Proof of Theorem~\ref{cor:upper_explicit_choices}]
We now derive explicit choices of the parameters $K_M$ and $\hat{H}_M$
from Lemma~\ref{lemma:upper_bound_preoptimized}. Recall that
\[
\lambda_M = C\frac{L_{3,M}\log(CMK_M\hat{H}_M)}{M},
\qquad
L_{3,M}\asymp (\log M)^4 .
\]
Choose the number of estimator heads and intervals as
\begin{equation}\label{eq:mM_explicit_upper_choice}
\hat{H}_M:=H\wedge\left\lceil\left(\frac{M}{D}\right)^{q/2}\right\rceil, \quad K_M:=\left\lceil 2\hat{H}_M+\Gamma_{\hat{H}_M} M^{\frac{1}{2\beta+1}}\right\rceil.
\end{equation}

For these choices, $D\ge1$ gives $\hat{H}_M\le1+M^{q/2}$.
Since $\Gamma_{\hat{H}_M}\le\hat{H}_M$, $K_M$ is bounded by a fixed
power of $M$. Thus $\log(CMK_M\hat{H}_M)=O(\log M)$.
Therefore Lemma~\ref{lemma:upper_bound_preoptimized} implies, up to logarithmic
factors, that
\begin{align}\label{eq:upper_preoptimized_no_log}
&\sup_{g_\star\in{\Gfull(C_R)}}
\EE\|\widehat g_M-g_\star\|_{L^2_\rho}^2
\notag\\
&\lesssim
(N-1) \left[ \Gamma_{\hat{H}_M}^{2\beta+1}K_M^{-2\beta} + \frac{K_M}{M} + \frac{\hat{H}_M(2rd+r_V(d+d_V))}{M} + \mathbf 1_{\{\hat{H}_M<H\}}{\hat{H}_M}^{1-2/q} \right].
\end{align}

These choices satisfy $K_M\ge2\hat{H}_M$.
Substituting \eqref{eq:mM_explicit_upper_choice} into
\eqref{eq:upper_preoptimized_no_log} gives
\[
\Gamma_{\hat{H}_M}^{2\beta+1}K_M^{-2\beta} \le \Gamma_{\hat{H}_M} M^{-\frac{2\beta}{2\beta+1}}
\]
and
\[
\frac{K_M}{M}\le  \frac{2\hat{H}_M}{M}+2\Gamma_{\hat{H}_M} M^{-\frac{2\beta}{2\beta+1}}.
\]
The term $\hat{H}_M/M$ is absorbed by $\hat{H}_MD/M$ and \eqref{eq:upper_preoptimized_no_log} yields
\begin{equation}\label{eq:optimized_K_m_chosen}
\sup_{g_\star\in{\Gfull(C_R)}}
\EE\|\widehat g_M-g_\star\|_{L^2_\rho}^2
\lesssim
(N-1)
\left[
\Gamma_{\hat{H}_M} M^{-\frac{2\beta}{2\beta+1}} + \frac{\hat{H}_M D}{M} + \mathbf 1_{\{\hat{H}_M <H\}}{\hat{H}_M}^{1-2/q}
\right].
\end{equation}

Suppose first that $D\le M<DH^{2/q}$. Then
the choice \eqref{eq:mM_explicit_upper_choice} gives
$(M/D)^{q/2}\le\hat{H}_M\le2(M/D)^{q/2}$.

Consequently, since $1-2/q<0$,
\[
\frac{\hat{H}_M D}{M} +\mathbf 1_{\{\hat{H}_M <H\}}{\hat{H}_M}^{1-2/q}
\le 3\left(\frac{D}{M}\right)^{1-q/2}.
\]
If $q\le \qc$, then $\Gamma_{\hat{H}_M}=1$, which gives the first line of
\eqref{eq:upper_explicit_rate}. If $q>\qc$, then
\[
\Gamma_{\hat{H}_M} M^{-\frac{2\beta}{2\beta+1}} =\hat{H}_M^{1-\frac{2}{q(2\beta+1)}}M^{-\frac{2\beta}{2\beta+1}}
\le 2^{1-\qc/q}
\left(\frac{M}{D}\right)^{\frac q2-\frac{1}{2\beta+1}} M^{-\frac{2\beta}{2\beta+1}},
\]
which gives the first line of \eqref{eq:upper_explicit_rate_large_q}.

Finally, if $M\ge  DH^{2/q}$, the cap in
\eqref{eq:mM_explicit_upper_choice} gives $\hat{H}_M=H$, so the omitted-head tail
vanishes. Inserting $\hat{H}_M=H$ into \eqref{eq:optimized_K_m_chosen} and using
$\Gamma_H=1$ for $q\le \qc$ and
$\Gamma_H=H^{1-2/(q(2\beta+1))}$ for $q>\qc$ gives the second lines of
\eqref{eq:upper_explicit_rate} and \eqref{eq:upper_explicit_rate_large_q}.
\end{proof}

\section{Numerical simulations}\label{sec:simulations}

We use two controlled experiments to examine the statistical rates predicted
by the theory.  We
separately study learning the scalar functions with known matrices and
learning the matrices with known scalar functions, making the problem easier to solve. Both experiments use $M$ independent sequences and estimate the interaction error
$R=\|\widehat g-g_\star\|_{L^2_\rho}^2$ on the population distribution.
Appendix~\ref{app:simulation_details} gives the full constructions, estimators and diagnostics.

\paragraph*{Nonparametric rate and head-strength transition}
Here the interaction and value matrices are known, and the scalar
functions $\phi_\star$ are estimated. We draw tokens independently as
$X_i\sim\mathrm{Unif}([-1,1]^3)$, with independent coordinates.
Set $A_h=e_1e_2^\top$ and $W_h=e_he_3^\top$, so that
$X_i^\top A_hX_j=X_{i,1}X_{j,2}$ and $W_hX_j=e_hX_{j,3}$.
Writing $U_{ij}=(X_{i,1}X_{j,2}+1)/2$ and
$\phi_h(t)=\theta_h f_h((t+1)/2)$, the observed output is
\begin{equation}\label{eq:sim_np_observations}
 Y_{i,h}=\frac1{N-1}\sum_{j\ne i}\theta_h f_h(U_{ij})X_{j,3}
             +\epsilon_{i,h},\qquad
 \epsilon_{i,h}\sim \mathcal N(0,0.05^2),
\end{equation}
with noise independent across output coordinates.
We estimate each head by piecewise-linear least squares through this
averaging operator. 
Each head uses a different deterministic multiscale cubic B-spline function $f_h$, with a common H\"older bound of order $\beta=3/2$ independent of the head and cutoff, specified in \eqref{eq:num_fixed_rough_target}. For each of the $H$ available heads, we fit piecewise-linear candidates
at resolutions $J\in\{1,2,4,\ldots,1024\}$ using $M$ training sequences.
On a separate sample of $M$ validation sequences, we compare their mean
squared prediction errors with that of the zero function, separately for
each head. A head is retained precisely when validation selects a nonzero
candidate. Thus, the fitted head count is the number of heads retained by
validation. The target support size $s$
specifies the ground truth in each simulation; maximizing the averaged
test risk over the tested $s\le H$ produces the plotted risk envelope. 
Section~\ref{app:simulation_nonparametric} gives the precise selection rule and
implementation details. The plotted $M$ counts training sequences.
The output dimension is fixed at $d_V = 8$, with $H\in\{1,2,4,8\}$ available heads and orthogonal value directions.

\begin{figure}[!tb]
\centering
\subfloat[]{\includegraphics[height=0.33\linewidth]{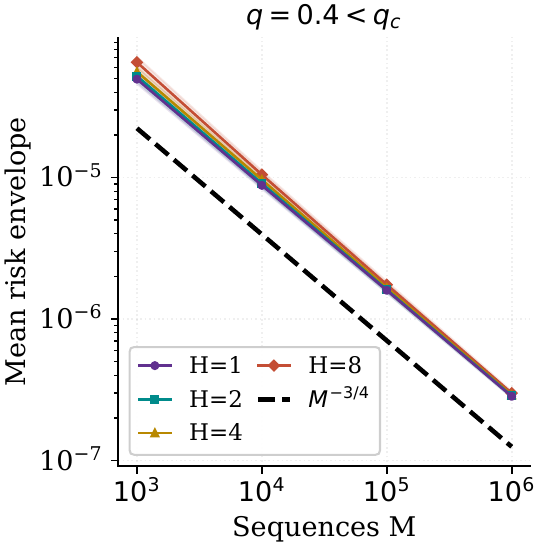}\label{fig:simulation_nonparametric_below}}
\hfill
\subfloat[]{\includegraphics[height=0.33\linewidth]{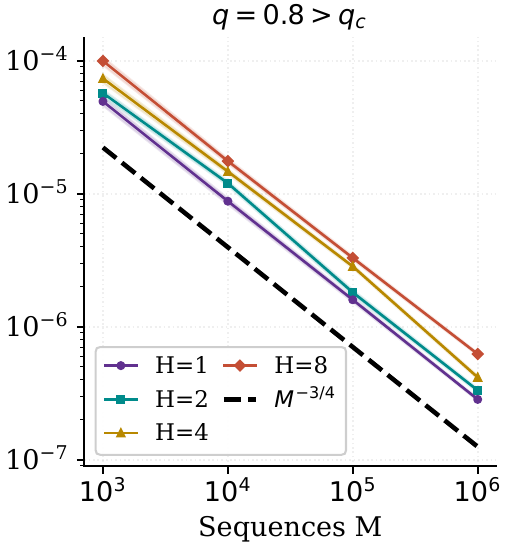}\label{fig:simulation_nonparametric_above}}
\hfill
\subfloat[]{\includegraphics[height=0.33\linewidth]{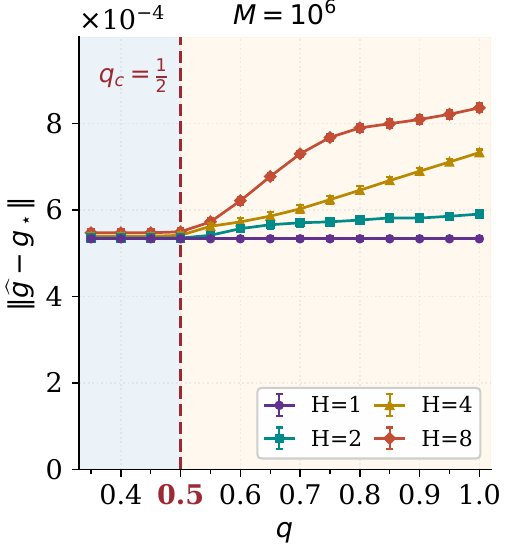}\label{fig:simulation_nonparametric_heads}}
\caption{Known matrices and learned scalar functions, with $N=8$ and
80 repetitions per setting.
(a)--(b) Mean squared error versus $M\in\{10^3,10^4,10^5,10^6\}$ at
$q=0.4$ and $q=0.8$. Dashed black lines are the $M^{-3/4}$ reference slopes.
(c) Root-mean-square error versus $q$ at $M=10^6$, for $H\in\{1,2,4,8\}$;
the vertical dashed line marks $\qc=1/2$.}
\label{fig:simulation_nonparametric}
\end{figure}

The dense nonparametric term in
\eqref{eq:lower_explicit_small_q}--\eqref{eq:lower_explicit_large_q} and
\eqref{eq:upper_explicit_rate}--\eqref{eq:upper_explicit_rate_large_q} is
\begin{equation}\label{eq:sim_np_reference}
 M^{-2\beta/(2\beta+1)}\max\{1,H^{1-2/[q(2\beta+1)]}\}.
\end{equation}
For $\beta=3/2$, the theory predicts that squared error decreases as $M^{-3/4}$.
The dependence on the number of heads changes at $\qc=1/2$.
Below this threshold, the leading error does not grow with $H$; above it,
more heads increase the error. Figure~\ref{fig:simulation_nonparametric}(a)--(b)
shows this contrast: the curves for different $H$ nearly overlap at
$q=0.4$, but separate at $q=0.8$. The measured sample-size slopes range
from $-0.779$ to $-0.734$, compared with the predicted $-0.75$.

Panel~(c) plots the root-mean-square interaction error against $q$ at
$M=10^6$, with a separate curve for each $H$ and the theoretical threshold
$\qc=1/2$ marked by a vertical dashed line. 
Increasing $H$ from one to eight raises the mean squared error by
5.3\% at $q=0.4$ and 6.2\% at $q=0.5$, versus 119.4\% at $q=0.8$.
This supports the predicted change in head dependence.

\begin{figure}[htb]
\centering
\subfloat[]{\includegraphics[height=0.35\linewidth]{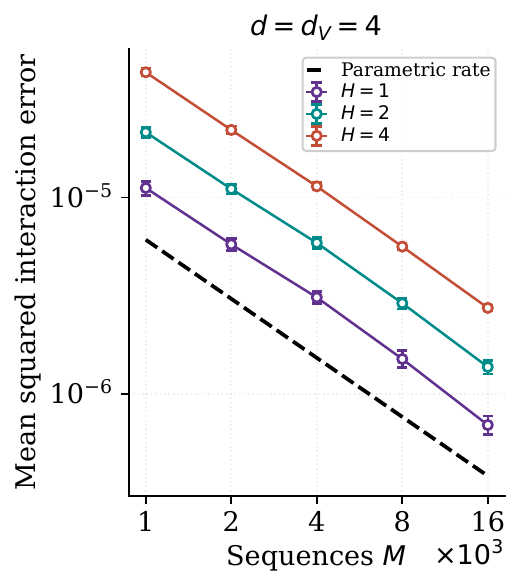}\label{fig:simulation_matrices_M}}
\hfill
\subfloat[]{\includegraphics[height=0.35\linewidth]{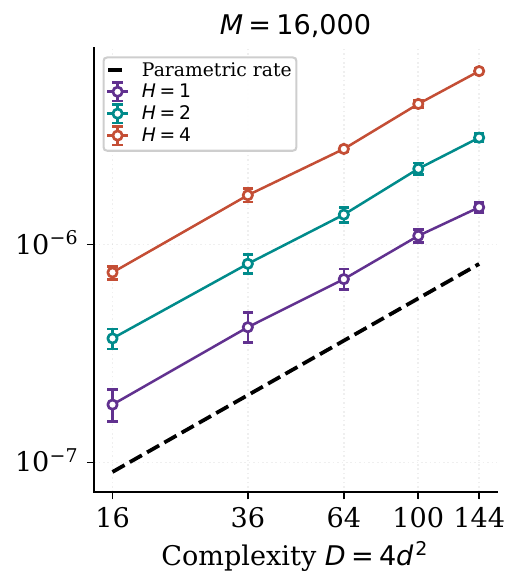}\label{fig:simulation_matrices_D}}
\hfill
\subfloat[]{\includegraphics[height=0.35\linewidth]{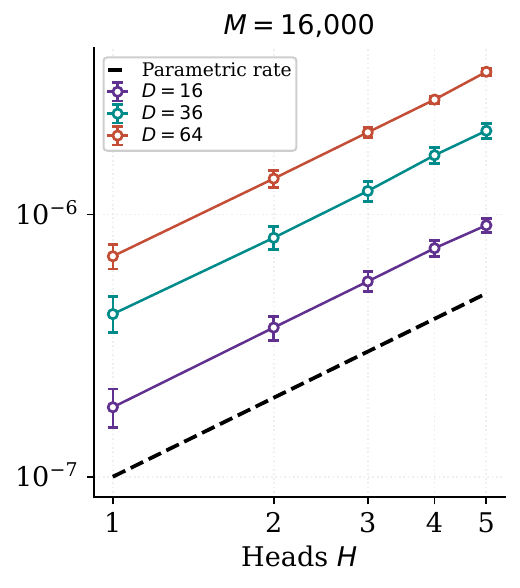}\label{fig:simulation_matrices_H}}
\caption{Full square-matrix estimation with known cosine activations and $N=8$:
(a) dependence on $M$ at $d=d_V=4$; (b) dependence on $D=4d^2$;
and (c) dependence on $H$. Panels (b)--(c)
use $M=16000$.
Each marker is averaged over 24 repetitions. Error bars are
pointwise 95\% bootstrap intervals.
}
\label{fig:simulation_matrices}
\end{figure}

\paragraph*{Matrix-estimation contribution}
Here the scalar functions $\phi_h(t)=H^{-1}\cos(t)$ are known, and all
entries of the interaction matrices $A_h$ and value matrices $W_h$ are
estimated jointly. We set $d_V=d$ and $r=r_V=d$, so that both matrices
are $d\times d$ and the dimension in our bound is
\[
 D=2rd+r_V(d+d_V)=4d^2.
\]
For $N=8$, the tokens are independent and uniform on $[-1,1]^d$.
Figure~\ref{fig:simulation_matrices}(a) uses $d=4$, $H\in\{1,2,4\}$ and
$M\in\{1000,2000,4000,8000,16000\}$;
panel~(b) uses $M=16000$, $H\in\{1,2,4\}$ and $d\in\{2,\ldots,6\}$, giving
$D\in\{16,36,64,100,144\}$; panel~(c) uses $M=16000$,
$H\in\{1,\ldots,5\}$ and $d\in\{2,3,4\}$. The noise is independent
Gaussian with covariance $\sigma^2 I_d$, $\sigma=0.02$.

To isolate statistical error from optimization error, the primary
nonlinear least-squares fits use L-BFGS-B with a hot start: the true
matrices plus perturbations of relative root-mean-squared
Frobenius size $5\%$. Section~\ref{app:simulation_parametric} gives the fitting and evaluation details. 

Figure~\ref{fig:simulation_matrices} examines the dependence on $M$, $H$
and $D$. The pre-optimized upper bound~\eqref{eq:sparse_preoptimized}
contains a matrix-estimation term proportional to $\hat{H}_M D/M$, up to
logarithmic factors. In this experiment we fit all $H$ heads and the scalar
functions are known. The term $HD/M$ defines the expected slope, giving log--log
slopes $-1$ in $M$, $+1$ in $H$, and $+1$ in $D$ when the other variables
are held fixed.
Using all five points per curve, the average fitted log--log slopes across the
three curves are $-0.994$ in $M$, $0.960$ in $D$, and $1.001$ in $H$,
compared with the reference slopes $-1$, $+1$, and $+1$, respectively.

\section{Discussion and future directions}\label{sec:discussion}
We have introduced a class of semiparametric statistical models arising from attention architectures. Through an interacting particle system formulation, learning the pairwise interaction kernel becomes an inverse problem involving unknown nonlinear activations, matrix projections, and aggregation over tokens. This formulation provides a setting in which architectural features, including the number of heads and the ranks of the projection matrices, relate to statistical recovery guarantees. Below, we list some implications of our work and future directions.

\emph{Head sparsity and model complexity.} Empirical observations that many attention heads can be removed with limited loss in predictive performance motivate understanding when fewer heads suffice \citep{michel_pruning, voita_analyzing}. Our results identify a related statistical tradeoff. Under the sparsity and compatibility assumptions, the approximation error from omitting weaker heads can be balanced against the cost of estimating additional head matrices. This balance yields a sample-dependent choice of head count that can be substantially smaller than $H$. In the proposed model, this provides a statistical rationale for restricting the number of estimated heads based on interaction sparsity, available sample size, and matrix complexity.

\emph{Phase transitions and dimensionality.} The transition at $\qc=2/(2\beta+1)$ shows that the statistical effect of adding heads depends on the interaction between sparsity and activation smoothness. Stronger sparsity prevents the dense nonparametric term from growing with the number of available heads, whereas weaker sparsity allows many small contributions to accumulate. The upper bound also shows how greater matrix complexity reduces the prescribed number of heads at a given sample size.

\emph{Sharp dimensional dependence.} A principal open problem is to close the gap between the dimensional dependence of the lower and upper bounds. The present lower-bound construction varies head supports and scalar activations while keeping an admissible matrix collection fixed. The upper bound, however, includes the cost of learning these matrices. Extending the lower-bound construction to vary the matrices would help determine whether this cost is unavoidable. Such a construction must separate the induced interaction kernels despite the nonuniqueness of their parameterizations while keeping their aggregated observation laws difficult to distinguish. Alternatively, a sharper upper-bound analysis may reveal ways to reduce the current dimensional cost.

\emph{Other attention architectures and statistical tasks.} A natural direction is to study multilayer attention and how interaction-estimation errors propagate across layers. Methods for estimating compositional functions using deep ReLU networks \citep{Schmidt_Hieber_nonparametric} may provide a starting point for this analysis. A longer-term direction is to connect the framework to in-context learning and reasoning, motivated by analyses of gradient-based updates implemented by attention \citep{von2023transformers} and of the expressive power of chain-of-thought computation \citep{li2402chain}. An open question is whether the interaction-recovery guarantees developed here translate into guarantees for in-context prediction and what additional assumptions on the task and architecture would be required.

\section*{Acknowledgments}
This project is part of the NSF-BSF grant 0603624011. 
IS and SZ were partially supported by the Israel Science Foundation grant 777/25 and by the Council for Higher Education in Israel under the Moonshot Project. We thank Xiong Wang for fruitful discussion at the initialization of this project.

\paragraph*{Statement on AI use}
The authors used ChatGPT and Codex for copyediting, proofreading and language editing; assistance in checking mathematical proofs; figure generation; code development; and assistance with numerical experiments. AI-assisted proof checking was used to identify potential errors. The authors hold full responsibility for the mathematical arguments, numerical results, figures, code and final text.

\bibliographystyle{unsrtnat}
\bibliography{ref_vectorized_transformers_IPS}

@book{gyorfi2006distribution,
  title={A distribution-free theory of nonparametric regression},
  author={Gy{\"o}rfi, L{\'a}szl{\'o} and Kohler, Michael and Krzyzak, Adam and Walk, Harro},
  year={2006},
  publisher={Springer Science \& Business Media}
}

@inproceedings{
zucker2026minimaxrateslearningpairwise,
title={Minimax Rates for Learning Pairwise Interactions in Attention-Style Models},
author={Shai Zucker and Xiong Wang and Fei Lu and Inbar Seroussi},
booktitle={The Fourteenth International Conference on Learning Representations},
year={2026}
}

@book{tsybakov2008introduction,
  title={Introduction to Nonparametric Estimation},
  author={Tsybakov, Alexandre B.},
  year={2008},
  publisher = {Springer New York, NY},
  pages ={214},
  edition = {1st},
  ISBN = {978-0-387-79051-0}
}

@article{yuan2016minimax,
  title={MINIMAX OPTIMAL RATES OF ESTIMATION IN HIGH DIMENSIONAL ADDITIVE MODELS},
  author={YUAN, MING and ZHOU, DING-XUAN},
  journal={The Annals of Statistics},
  volume={44},
  number={6},
  pages={2564--2593},
  year={2016}
}

@inproceedings{
kim2024transformers,
title={Transformers are Minimax Optimal Nonparametric In-Context Learners},
author={Juno Kim and Tai Nakamaki and Taiji Suzuki},
booktitle={ICML 2024 Workshop on In-Context Learning},
year={2024}
}

@inproceedings{
ching2026efficient,
title={Efficient and Minimax Optimal In-context Nonparametric Regression with Transformers},
author={Michelle Ching and Ioana Popescu and Nico Smith and Tianyi Ma and William G. Underwood and Richard J. Samworth},
  booktitle = {Proceedings of the 43rd International Conference on Machine Learning},
year={2026},
  note = {arXiv:2601.15014},
}

@inproceedings{suzuki_transformers_infinite,
author = {Takakura, Shokichi and Suzuki, Taiji},
title = {Approximation and estimation ability of transformers for sequence-to-sequence functions with infinite dimensional input},
year = {2023},
  publisher = {PMLR},
booktitle = {Proceedings of the 40th International Conference on Machine Learning},
articleno = {1391},
numpages = {32},
location = {Honolulu, Hawaii, USA},
  series = {Proceedings of Machine Learning Research},
  pages = {33416--33447},
  volume = {202},
}

@inproceedings{
Sato_approximation,
title={Are Transformers with One Layer Self-Attention Using Low-Rank Weight Matrices Universal Approximators?},
author={Tokio Kajitsuka and Issei Sato},
booktitle={The Twelfth International Conference on Learning Representations},
year={2024}
}

@inproceedings{Jiao_2,
  author       = {Haotian Jiang and
                  Qianxiao Li},
  editor       = {Amir Globersons and
                  Lester Mackey and
                  Danielle Belgrave and
                  Angela Fan and
                  Ulrich Paquet and
                  Jakub M. Tomczak and
                  Cheng Zhang},
  title        = {Approximation Rate of the Transformer Architecture for Sequence Modeling},
  booktitle    = {Advances in Neural Information Processing Systems 37: Annual Conference
                  on Neural Information Processing Systems 2024, NeurIPS 2024, Vancouver,
                  BC, Canada, December 10 - 15, 2024},
  year         = {2024},

}

@article{Jiao_1,
  author       = {Yuling Jiao and
                  Yanming Lai and
                  Yang Wang and
                  Bokai Yan},
  title        = {Transformers Can Overcome the Curse of Dimensionality: {A} Theoretical
                  Study from an Approximation Perspective},
  journal      = {J. Mach. Learn. Res.},
  volume       = {27},
  pages        = {50:1--50:34},
  year         = {2026},

}

@misc{Shmidt_hebier_transformers,
      title={Generalization Bounds for Transformer-Based Next-Token Prediction in a Language Model}, 
      author={Insung Kong and Niklas Dexheimer and Johannes Schmidt-Hieber},
      year={2026},
      eprint={2606.13280},
      archivePrefix={arXiv},
      primaryClass={math.ST},
  note = {arXiv preprint arXiv:2606.13280},
}

@ARTICLE{kohler_transformers,
  author={Gurevych, Iryna and Kohler, Michael and Şahin, Gözde Gül},
  journal={IEEE Transactions on Information Theory}, 
  title={On the Rate of Convergence of a Classifier Based on a Transformer Encoder}, 
  year={2022},
  volume={68},
  number={12},
  pages={8139-8155},
}

@article{kohler_transformers_overparameterized,
  author       = {Michael Kohler and
                  Adam Krzyzak},
  title        = {On the rate of convergence of an over-parametrized Transformer classifier
                  learned by gradient descent},
  journal      = {CoRR},
  volume       = {abs/2312.17007},
  year         = {2023},

  eprinttype   = {arXiv},
  eprint       = {2312.17007},

}

@inproceedings{transformers_manifolds,
  author       = {Alexander Havrilla and
                  Wenjing Liao},
  editor       = {Amir Globersons and
                  Lester Mackey and
                  Danielle Belgrave and
                  Angela Fan and
                  Ulrich Paquet and
                  Jakub M. Tomczak and
                  Cheng Zhang},
  title        = {Understanding Scaling Laws with Statistical and Approximation Theory
                  for Transformer Neural Networks on Intrinsically Low-dimensional Data},
  booktitle    = {Advances in Neural Information Processing Systems 37: Annual Conference
                  on Neural Information Processing Systems 2024, NeurIPS 2024, Vancouver,
                  BC, Canada, December 10 - 15, 2024},
  year         = {2024},

}

@article{geshkovski2023mathematical,
  title={A mathematical perspective on transformers},
  author={Geshkovski, Borjan and Letrouit, Cyril and Polyanskiy, Yury and Rigollet, Philippe},
  journal={Bulletin of the American Mathematical Society},
  volume={62},
  number={3},
  pages={427--479},
  year={2025}
}

@inproceedings{
geshkovski2024_EmergenceClusters,
title={The emergence of clusters in self-attention dynamics},
author={Borjan Geshkovski and Cyril Letrouit and Yury Polyanskiy and Philippe Rigollet},
booktitle={Thirty-seventh Conference on Neural Information Processing Systems},
year={2023}
}

@article{burger2025analysis,
    author = {Burger, Martin and Kabri, Samira and Korolev, Yury and Roith, Tim and Weigand, Lukas},
    title = {Analysis of mean-field models arising from self-attention dynamics in transformer architectures with layer normalization},
    journal = {Philosophical Transactions of the Royal Society A: Mathematical, Physical and Engineering Sciences},
    volume = {383},
    number = {2298},
    pages = {20240233},
    year = {2025},
    month = {06},
    issn = {1364-503X},



}

@article{LMT21_JMLR,
  author  = {Fei Lu and Mauro Maggioni and Sui Tang},
  title   = {Learning interaction kernels in heterogeneous systems of agents from multiple trajectories},
  journal = {Journal of Machine Learning Research},
  year    = {2021},
  volume  = {22},
  number  = {32},
  pages   = {1-67}
}

@misc{dutta2021redesigningtransformerarchitectureinsights,
      title={Redesigning the Transformer Architecture with Insights from Multi-particle Dynamical Systems}, 
      author={Subhabrata Dutta and Tanya Gautam and Soumen Chakrabarti and Tanmoy Chakraborty},
      year={2021},
      eprint={2109.15142},
      archivePrefix={arXiv},
      primaryClass={cs.LG},
  note = {arXiv preprint arXiv:2109.15142},
}

@misc{ma2026optimalincontextadaptivitydistributional,
      title={Optimal In-context Adaptivity and Distributional Robustness of Transformers}, 
      author={Tianyi Ma and Tengyao Wang and Richard J. Samworth},
      year={2026},
      eprint={2510.23254},
      archivePrefix={arXiv},
      primaryClass={stat.ML},
  note = {arXiv preprint arXiv:2510.23254},
}

@misc{shen2026understandingincontextlearningstructured,
      title={Understanding In-Context Learning on Structured Manifolds: Bridging Attention to Kernel Methods}, 
      author={Zhaiming Shen and Alexander Hsu and Rongjie Lai and Wenjing Liao},
      year={2026},
      eprint={2506.10959},
      archivePrefix={arXiv},
      primaryClass={cs.LG},
  note = {arXiv preprint arXiv:2506.10959},
}

@article{gaiffas2007optimal,
  title={Optimal rates and adaptation in the single-index model using aggregation},
  author={Ga{\"i}ffas, St{\'e}phane and Lecu{\'e}, Guillaume},
  journal={Electronic Journal of Statistics},
  volume={1},
  pages={538--573},
  year={2007},

}

@article{horowitz_rate_optimal,
  author={Joel L. Horowitz and Enno Mammen},
  title={Rate-optimal estimation for a general class of nonparametric regression models with unknown link functions},
  volume={35},
  journal={The Annals of Statistics},
  number={6},
  pages={2589--2619},
  year={2007},

}

@article{Schmidt_Hieber_nonparametric,
  author={Johannes Schmidt-Hieber},
  title={Nonparametric regression using deep neural networks with ReLU activation function},
  volume={48},
  journal={The Annals of Statistics},
  number={4},
  pages={1875--1897},
  year={2020},

}

@article{Lin_generative,
  author  = {Chenghao Li and Yuanyuan Lin},
  title   = {A Data-Augmented Contrastive Learning Approach to Nonparametric Density Estimation},
  journal = {Journal of Machine Learning Research},
  year    = {2026},
  volume  = {27},
  number  = {10},
  pages   = {1--47},

}

@misc{wang2025optimalminimaxratelearning,
      title={Optimal minimax rate of learning nonlocal interaction kernels}, 
      author={Xiong Wang and Inbar Seroussi and Fei Lu},
      year={2025},
      eprint={2311.16852},
      archivePrefix={arXiv},
      primaryClass={math.ST},
  note = {arXiv preprint arXiv:2311.16852},
}

@inproceedings{vaswani2023attentionneed,
      title={Attention Is All You Need}, 
      author={Ashish Vaswani and Noam Shazeer and Niki Parmar and Jakob Uszkoreit and Llion Jones and Aidan N. Gomez and Lukasz Kaiser and Illia Polosukhin},
  year = {2017},
      eprint={1706.03762},
      archivePrefix={arXiv},
      primaryClass={cs.CL},
  booktitle = {Advances in Neural Information Processing Systems},
  volume = {30},
  publisher = {Curran Associates, Inc.},
}

@article{meier_norm_inequality,
author = {Lukas Meier and Sara van de Geer and Peter B{\"u}hlmann},
title = {{High-dimensional additive modeling}},
volume = {37},
journal = {The Annals of Statistics},
number = {6B},
publisher = {Institute of Mathematical Statistics},
pages = {3779 -- 3821},
year = {2009},


}

@article{Yuan_Kernel_Nurom_inequality,
 ISSN = {00905364, 21688966},

 author = {Vladimir Koltchinskii and Ming Yuan},
 journal = {The Annals of Statistics},
 number = {6},
 pages = {3660--3695},
 publisher = {Institute of Mathematical Statistics},
 title = {SPARSITY IN MULTIPLE KERNEL LEARNING},

 volume = {38},
 year = {2010}
}

@article{Raskutti_Sparse_minimax,
  author  = {Garvesh Raskutti and Martin J. Wainwright and Bin Yu},
  title   = {Minimax-Optimal Rates For Sparse Additive Models Over Kernel Classes Via Convex Programming},
  journal = {Journal of Machine Learning Research},
  year    = {2012},
  volume  = {13},
  number  = {13},
  pages   = {389--427},

}

@book{Massart2007Concentration,
  title={Concentration Inequalities and Model Selection},
  author={Massart, Pascal},
  editor={Picard, Jean},
  series={Lecture Notes in Mathematics},
  volume={1896},
  publisher={Springer},
  address={Berlin, Heidelberg},
  year={2007},

}

@Article{hamers2006nonasymptotic,
author={Hamers, Michael
and Kohler, Michael},
title={Nonasymptotic Bounds on the L2 Error of Neural Network Regression Estimates},
journal={Annals of the Institute of Statistical Mathematics},
year={2006},
month={Mar},
day={01},
volume={58},
number={1},
pages={131-151},
issn={1572-9052},


}

@inproceedings{voita_analyzing,
    title = "Analyzing Multi-Head Self-Attention: Specialized Heads Do the Heavy Lifting, the Rest Can Be Pruned",
    author = "Voita, Elena  and
      Talbot, David  and
      Moiseev, Fedor  and
      Sennrich, Rico  and
      Titov, Ivan",
    editor = "Korhonen, Anna  and
      Traum, David  and
      M{\`a}rquez, Llu{\'i}s",
    booktitle = "Proceedings of the 57th Annual Meeting of the Association for Computational Linguistics",
    month = {July},
    year = "2019",
    address = "Florence, Italy",
    publisher = "Association for Computational Linguistics",


    pages = "5797--5808",
}

@inproceedings{michel_pruning,
 author = {Michel, Paul and Levy, Omer and Neubig, Graham},
 booktitle = {Advances in Neural Information Processing Systems},
 editor = {H. Wallach and H. Larochelle and A. Beygelzimer and F. d\textquotesingle Alch\'{e}-Buc and E. Fox and R. Garnett},
 pages = {},
 publisher = {Curran Associates, Inc.},
 title = {Are Sixteen Heads Really Better than One?},

 volume = {32},
 year = {2019}
}

@article{spielman2012elementary,
  title={An elementary proof of the restricted invertibility theorem},
  author={Spielman, Daniel A and Srivastava, Nikhil},
  journal={Israel Journal of Mathematics},
  volume={190},
  number={1},
  pages={83--91},
  year={2012},
  publisher={Springer}
}

@inproceedings{von2023transformers,
  title={Transformers learn in-context by gradient descent},
  author={Von Oswald, Johannes and Niklasson, Eyvind and Randazzo, Ettore and Sacramento, Jo{\~a}o and Mordvintsev, Alexander and Zhmoginov, Andrey and Vladymyrov, Max},
  booktitle={International Conference on Machine Learning},
  pages={35151--35174},
  year={2023},
  organization={PMLR}
}

@inproceedings{li2402chain,
  title={Chain of Thought Empowers Transformers to Solve Inherently Serial Problems},
  author={Li, Zhiyuan and Liu, Hong and Zhou, Denny and Ma, Tengyu},
  booktitle={The Twelfth International Conference on Learning Representations},
  year={2024}
}

@misc{guo2024activedormantattentionheadsmechanistically,
      title={Active-Dormant Attention Heads: Mechanistically Demystifying Extreme-Token Phenomena in LLMs}, 
      author={Tianyu Guo and Druv Pai and Yu Bai and Jiantao Jiao and Michael I. Jordan and Song Mei},
      year={2024},
      eprint={2410.13835},
      archivePrefix={arXiv},
      primaryClass={cs.LG},
  note = {arXiv preprint arXiv:2410.13835},
}

@INPROCEEDINGS{SimA,
  author={Koohpayegani, Soroush Abbasi and Pirsiavash, Hamed},
  booktitle={2024 IEEE/CVF Winter Conference on Applications of Computer Vision (WACV)}, 
  title={SimA: Simple Softmax-free Attention for Vision Transformers}, 
  year={2024},
  volume={},
  number={},
  pages={2595-2605},
}

@inproceedings{SOFT,
    title={SOFT: Softmax-free Transformer with Linear Complexity}, 
    author={Lu, Jiachen and Yao, Jinghan and Zhang, Junge and Zhu, Xiatian and Xu, Hang and Gao, Weiguo and Xu, Chunjing and Xiang, Tao and Zhang, Li},
  booktitle = {Advances in Neural Information Processing Systems},
    year={2021},
  volume = {34},
}

@inproceedings{sigmoid_attetion,
  title={Theory, Analysis, and Best Practices for Sigmoid Self-Attention},
  author={Jason Ramapuram and Federico Danieli and Eeshan Dhekane and Floris Weers and Dan Busbridge and Pierre Ablin and Tatiana Likhomanenko and Jagrit Digani and Zijin Gu and Amitis Shidani and Russ Webb},
  booktitle={International Conference on Learning Representations (ICLR)},
  year={2025},

}

@book{Wainwright_2019,
place={Cambridge},
series={Cambridge Series in Statistical and Probabilistic Mathematics},
title={High-Dimensional Statistics: A Non-Asymptotic Viewpoint},
publisher={Cambridge University Press},
author={Wainwright, Martin J.},
year={2019},
collection={Cambridge Series in Statistical and Probabilistic Mathematics}
}

\clearpage
\appendix

\section{Auxiliary lemmas - upper bound}\label{app:upper_bound}

We start with the proof of the coercivity inequality in Lemma~\ref{lem:coercivity}.

\begin{proof}[Proof of Lemma~\ref{lem:coercivity}]\label{sec:proof_coercivity}
Recall that
\[
R_g[X]_i=\frac{1}{N-1}\sum_{j\ne i}g(X_i,X_j),
\qquad
Y=R_{g_\star}[X]+\eta, 
\]
where $\eta$ has zero mean and bounded second moment since it satisfies Assumption~\ref{assumption:noise}. 
Let
\[
\Delta_{ij}:=(g-g_\star)(X_i,X_j)\in\R^{d_V}.
\]
Then
$
R_{g-g_\star}[X]_i=\frac1{N-1}\sum_{j\ne i}\Delta_{ij}
$
and therefore
\begin{align*}
\calE_\infty(g)-\calE_\infty(g_\star)
&=\frac1N\EE\Big[\norm{R_{g-g_\star}[X]}_2^2\Big]\\
&=\frac1N\sum_{i=1}^N\EE\Big[\Big\|\frac1{N-1}\sum_{j\ne i}\Delta_{ij}\Big\|_2^2\Big]\\
&=
\frac{1}{N(N-1)^2}\sum_{i=1}^N\sum_{j\ne i}\sum_{j'\ne i}
\EE\big[\langle \Delta_{ij},\Delta_{ij'}\rangle\big].
\end{align*}
Split the last sum into the diagonal part $j=j'$ and the off-diagonal part $j\ne j'$. By exchangeability, the diagonal contribution equals
\[
\EE\norm{\Delta_{ij}}_2^2=\EE\norm{\Delta_{12}}_2^2,
\qquad \forall i\ne j.
\]
If $N=2$, the off-diagonal contribution is empty.  Suppose $N\ge3$.  For
distinct $j,j'\ne i$, exchangeability gives
\[
\EE\big[\langle \Delta_{ij},\Delta_{ij'}\rangle\big]
=\EE\big[\langle \Delta_{12},\Delta_{13}\rangle\big].
\]
By condition~(A2), $X_2$ and $X_3$ are
conditionally independent and identically distributed given $\calX_1$, while
$X_1$ is $\calX_1$-measurable.  Hence $\Delta_{12}$ and $\Delta_{13}$ are
conditionally independent and identically distributed given $\calX_1$, and
therefore
\begin{align*}
\EE\big[\langle \Delta_{12},\Delta_{13}\rangle\big]
&=\EE\big[\langle \EE[\Delta_{12}\mid\calX_1],
\EE[\Delta_{13}\mid\calX_1]\rangle\big]\\
&=\EE\Big[\big\|\EE[\Delta_{12}\mid\calX_1]\big\|_2^2\Big]\ge0.
\end{align*}
Therefore, all off-diagonal terms are nonnegative, and
\[
\calE_\infty(g)-\calE_\infty(g_\star)
\ge
\frac1{N-1}\EE\norm{\Delta_{12}}_2^2.
\]
Finally, by the definition of $\rho$ and exchangeability,
\[
\EE\norm{\Delta_{12}}_2^2
=
\norm{g-g_\star}_{L^2_\rho}^2,
\]
which proves \eqref{eq:coercivity_multihead}.
\end{proof}

The following lemma approximates a $\beta$-H\"older activation by a
continuous piecewise polynomial with uniform error of order $K^{-\beta}$,
while preserving the amplitude and regularity bounds required by
$\Phi_K^s(a)$. It is used in Step~2 of the upper-bound proof in
Section~\ref{sec:upper_bound_proofs} to construct an approximation
to each retained head and bound $T_{\mathrm{approx},M}$.

\begin{lemma}
\label{lem:holder_stable_piecewise_approximation}
There is $C_{\mathrm{app}}>0$, depending only on $(\beta,\bar a)$, such that
for every $K\in\mathbb N$, $R\ge0$ and $f\in\calC^\beta(R,\bar a)$,
there exists $I_Kf\in\mathcal P_K^s$, with $\mathcal P_K^s$ being the class of
continuous piecewise polynomials of degree at most $s$ on
$[-\bar a,\bar a]$ with $K$ equal-length pieces, that satisfies
\begin{equation}\label{eq:holder_stable_piecewise_approximation}
\|I_Kf-f\|_\infty\le C_{\mathrm{app}}RK^{-\beta},
\qquad
\|I_Kf\|_\infty\le C_{\mathrm{app}}R,
\end{equation}
and
\[
\sup_{u\ne v}\frac{|I_Kf(u)-I_Kf(v)|}{|u-v|^{\min\{\beta,1\}}} \le C_{\mathrm{app}}R.
\]
Consequently, if $f\in\calC^\beta(La,\bar a)$,
$\|f\|_\infty\le B_\phi a$, and $a\in[0,1]$, then
$I_Kf\in\Phi_K^s(a)$ whenever
\begin{equation}\label{eq:B0_approximation_choice}
B_0\ge C_{\mathrm{app}}\max\{L,B_\phi\}.
\end{equation}
\end{lemma}

\begin{proof}
Let $m=\lceil\beta\rceil-1$ and write
\[
t_j=-\bar a+jh,\qquad h=\frac{2\bar a}{K},
\qquad J_j=[t_{j-1},t_j].
\]
On $J_j$, let
\[
p_j(x)=\sum_{r=0}^{m}
\frac{f^{(r)}(t_{j-1})}{r!}(x-t_{j-1})^r.
\]
Taylor's formula and the H\"older condition on $f^{(m)}$  (the $m$th derivative of $f$) give
\[
\|f-p_j\|_{\infty,J_j}\le Rh^\beta.
\]
In particular, for $m\ge1$, Taylor's formula with an integral remainder gives, for $x\in J_j$,
\[
f(x)-p_j(x)
=\frac{1}{(m-1)!}\int_{t_{j-1}}^x (x-u)^{m-1}
\bigl[f^{(m)}(u)-f^{(m)}(t_{j-1})\bigr]\,du.
\]
By the definition of $\calC^\beta(R,\bar a)$,
$|f^{(m)}(u)-f^{(m)}(t_{j-1})|\le R|u-t_{j-1}|^{\beta-m}$. Hence
\begin{align*}
|f(x)-p_j(x)|
&\le \frac{R(x-t_{j-1})^{\beta-m}}{(m-1)!}
\int_{t_{j-1}}^x (x-u)^{m-1}\,du\\
&=\frac{R}{m!}(x-t_{j-1})^{m+\beta-m}
\le Rh^\beta.
\end{align*}
When $m=0$, this follows directly from the H\"older continuity of $f$.

Set $e_j=f(t_j)-p_j(t_j)$ and define
\[
I_Kf(x)=p_j(x)+\frac{x-t_{j-1}}{h}\,e_j,
\qquad x\in J_j.
\]
Since $p_j(t_{j-1})=f(t_{j-1})$, the construction agrees with $f$ at both
endpoints of every cell. Thus $I_Kf$ is continuous, and its degree on each
cell is at most $\max\{m,1\}\le s$. Moreover, $|e_j|\le Rh^\beta$, so
\begin{equation}\label{eq:alternative_interpolation_bounds}
\|I_Kf-f\|_\infty\le2Rh^\beta,
\qquad
\|I_Kf\|_\infty\le R+2Rh^\beta.
\end{equation}
As $h=2\bar a/K$, these imply the two asserted sup-norm bounds in~\eqref{eq:holder_stable_piecewise_approximation}.

It remains to establish the uniform H\"older bound. If $0<\beta<1$,
then $m=0$ and $I_Kf$ is the linear interpolant. Its slope on each cell
satisfies
\[
\frac{|f(t_j)-f(t_{j-1})|}{h}
\le \frac{R|t_j-t_{j-1}|^\beta}{h}\le Rh^{\beta-1}.
\]
To obtain a bound for points in different cells, fix $u<v$ and let
$u=z_0<z_1<\cdots<z_\ell=v$ consist of the endpoints and all grid knots
strictly between them. Each $[z_{k-1},z_k]$ lies in one cell, where $I_Kf$
is linear with slope bounded in absolute value by $Rh^{\beta-1}$.
Continuity ensures that the adjacent linear pieces have the same value
at every shared point. Thus the triangle inequality gives
\begin{align*}
|I_Kf(v)-I_Kf(u)|
&\le\sum_{k=1}^{\ell}|I_Kf(z_k)-I_Kf(z_{k-1})|\\
&\le Rh^{\beta-1}\sum_{k=1}^{\ell}(z_k-z_{k-1})
=Rh^{\beta-1}(v-u).
\end{align*}
Writing $d=|u-v|$, when $0<d\le h$ this yields
\[
|I_Kf(u)-I_Kf(v)|
\le Rh^{\beta-1}d
=Rd^\beta\left(\frac{d}{h}\right)^{1-\beta}
\le Rd^\beta,
\]
because $d/h\le1$ and $1-\beta>0$.
For $d>h$, \eqref{eq:alternative_interpolation_bounds} and the
H\"older continuity of $f$ give
\begin{align*}
|I_Kf(u)-I_Kf(v)|
&\le 2\|I_Kf-f\|_\infty+|f(u)-f(v)|\\
&\le4Rh^\beta+Rd^\beta
\le5Rd^\beta.
\end{align*}
This proves the required H\"older bound for $0<\beta<1$.

If $\beta\ge1$, differentiating $p_j$ gives
\[
\|p_j'\|_{\infty,J_j}
\le R\sum_{r=1}^{m}\frac{(2\bar a)^{r-1}}{(r-1)!}
\le C_{\beta,\bar a}R,
\]
where the sum is zero when $m=0$. Consequently, the derivative of the
polynomial piece defining $I_Kf$ on $J_j$ is bounded by
\[
\|p_j'\|_{\infty,J_j}+\frac{|e_j|}{h}
\le C_{\beta,\bar a}R+Rh^{\beta-1}
\le C'_{\beta,\bar a}R.
\]
For any $u<v$, split $[u,v]$ at the intervening points and sum the cellwise
Lipschitz estimates. Continuity then yields
\[
|I_Kf(v)-I_Kf(u)|\le C'_{\beta,\bar a}R(v-u).
\]
Choosing $C_{\mathrm{app}}$ large enough to cover all preceding constants
proves the approximation and stability.

Finally, taking $R=La$ yields 
\[
\|I_Kf\|_\infty\le C_{\mathrm{app}}La\le B_0a,
\qquad
\sup_{u\ne v}
\frac{|I_Kf(u)-I_Kf(v)|}{|u-v|^{\min\{\beta,1\}}}
\le C_{\mathrm{app}}La\le B_0a.
\]
This completes the proof of the Lemma. 
\end{proof}

The following lemma optimizes the number of intervals assigned to each head in the upper-bound proof of Lemma~\ref{lemma:upper_bound_preoptimized}.  

\begin{lemma}
\label{lem:budget_allocation_upper}
Fix $\beta>0$, $\hat{H}_M\ge1$, $K>0$, and nonnegative weights
$\theta_1,\ldots,\theta_{\hat{H}_M}$.  Then
\begin{equation}\label{eq:budget_allocation_min}
\inf\left\{ \sum_{j=1}^{\hat{H}_M}\theta_j^2t_j^{-2\beta} : t_j>0,\ \sum_{j=1}^{\hat{H}_M}t_j\le K \right\} = K^{-2\beta} \left(\sum_{j=1}^{\hat{H}_M}\theta_j^{2/(2\beta+1)}\right)^{2\beta+1}.
\end{equation}
If all $\theta_j>0$, the infimum is attained at
\[
t_j = K\cdot \frac{\theta_j^{2/(2\beta+1)}}{\sum_{\ell=1}^{\hat{H}_M}\theta_\ell^{2/(2\beta+1)}}, \qquad j=1,\ldots,{\hat{H}_M}.
\]
\end{lemma}

\begin{proof}
First suppose all $\theta_j>0$. On the open set $\{t_j>0\}$, we introduce the Lagrange
multiplier $\lambda>0$ for $\sum_jt_j=K$ and set
\[
L(t,\lambda) := \sum_{j=1}^{\hat{H}_M}\theta_j^2t_j^{-2\beta} +\lambda\Bigl(\sum_{j=1}^{\hat{H}_M}t_j-K\Bigr).
\]
Differentiating in $t_j$ gives
\[
\frac{\partial L}{\partial t_j} = -2\beta\,\theta_j^2t_j^{-2\beta-1}+\lambda=0,
\]
hence
\[
t_j^{2\beta+1} = \frac{2\beta}{\lambda}\,\theta_j^2 \qquad\Longrightarrow\qquad t_j \propto \theta_j^{2/(2\beta+1)}.
\]
Since the objective function decreases in all $t_j$, the minimum is attained on the boundary $\sum_jt_j=K$, yielding the displayed allocation. Strict convexity of the objective ensures that this allocation is the unique minimizer. Substituting it into the objective gives 
\[
\sum_{j=1}^{\hat{H}_M}\theta_j^2t_j^{-2\beta} = \sum_{j=1}^{\hat{H}_M}\theta_j^2 \left( K\cdot \frac{\theta_j^{2/(2\beta+1)}}{S} \right)^{-2\beta} = K^{-2\beta}S^{2\beta} \sum_{j=1}^{\hat{H}_M}\theta_j^{2/(2\beta+1)} = K^{-2\beta}S^{2\beta+1},
\]
where $S:=\sum_{\ell=1}^{\hat{H}_M}\theta_\ell^{2/(2\beta+1)}$.  This proves
\eqref{eq:budget_allocation_min} for positive weights.
If some but not all weights vanish, dropping their coordinates gives a
lower bound on the infimum. To approach this bound, assign the zero-weight
coordinates a total budget $\varepsilon\in(0,K)$ and optimize the remaining
coordinates with budget $K-\varepsilon$. Letting $\varepsilon\rightarrow0$
gives the same infimum.
\end{proof}

The next lemma makes the two approximation terms in
\eqref{eq:T1_final_upper} in the main text uniform over the sparsity ball $\calB_{\ell^q}(1)$.
\begin{lemma}[Uniform $\ell^q$ bounds for sparse approximation]
\label{lem:lq_uniform_bounds}
Fix $\beta>0$, $0<q\le1$, and $1\le {\hat{H}_M}\le H$. Let
$\theta\in\calB_{\ell^q}(1)$ with decreasing rearrangement $\theta_{1}\ge\cdots\ge\theta_{H}$. Define
\[
\Gamma_{\hat{H}_M}
:= \max\left\{1,\hat{H}_M^{1-\frac{2}{q(2\beta+1)}}\right\},
\]
as in equation~\eqref{def:gamma_def} of the main paper. Then
\begin{equation}\label{eq:Gamma_lq_uniform_upper}
\Big(\sum_{j=1}^{\hat{H}_M}\theta_{j}^{2/(2\beta+1)}\Big)^{2\beta+1}\le\Gamma_{\hat{H}_M}^{2\beta+1},
\qquad
\sum_{j>{\hat{H}_M}}\theta_{j}^2\le\frac{q}{2-q}\,\mathbf 1_{\{\hat{H}_M<H\}}\,{\hat{H}_M}^{1-2/q}.
\end{equation}
\end{lemma}
\begin{proof}
If $q\le 2/(2\beta+1)$, then $\theta_j^{2/(2\beta+1)}\le\theta_j^q$ on $[0,1]$, so
$\sum_{j\le {\hat{H}_M}}\theta_j^{2/(2\beta+1)}\le\sum_h\theta_h^q\le1$.
If $q>2/(2\beta+1)$, H\"older's inequality with exponents $\frac{q(2\beta+1)}{2}$ and its conjugate gives
\[
\sum_{j=1}^{\hat{H}_M}\theta_{j}^{2/(2\beta+1)}
\le {\hat{H}_M}^{1-\frac{2}{(2\beta+1)q}}\Big(\sum_{j=1}^{\hat{H}_M}\theta_{j}^q\Big)^{\frac{2}{(2\beta+1)q}}
\le {\hat{H}_M}^{1-\frac{2}{(2\beta+1)q}}.
\]
Raising to the power $2\beta+1$ gives the first bound. For the tail,
$j\theta_j^q\le\sum_{k\le j}\theta_k^q\le1$, so $\theta_j\le j^{-1/q}$. For ${\hat{H}_M}<H$, since $x\mapsto x^{-2/q}$ is decreasing,
\[
\sum_{j>{\hat{H}_M}}\theta_j^2\le\sum_{j={\hat{H}_M}+1}^H j^{-2/q}\le\int_{\hat{H}_M}^\infty x^{-2/q}\,dx=\frac{q}{2-q}\,{\hat{H}_M}^{1-2/q},
\]
and the tail vanishes when ${\hat{H}_M}=H$.
\end{proof}
The next lemma bounds the effect of truncating a response on squared loss.

\begin{lemma}[Truncation remainder]\label{lem:truncation_remainder}
Let $M\ge2$ and set $B_M=\log M$. Consider
\[
Y_{i,M} =
\begin{cases}
Y_i,& \norm{Y_i}_2\le B_M,\\
B_M\dfrac{Y_i}{\norm{Y_i}_2},& \norm{Y_i}_2>B_M.
\end{cases}
\]
Under Assumption~(B1), there exists $C>0$, independent of $M$ and $N$, such that for every $i\in[N]$ and every random vector $a\in\R^{d_V}$ satisfying $\norm{a}_2\le B_M$ almost surely,

\[
\EE\big[|\norm{Y_i-a}_2^2-\norm{Y_{i,M}-a}_2^2|\big]
\le
C\frac{\log M}{M}.
\]

\end{lemma}

\begin{proof}
For any $a\in\R^{d_V}$ with $\norm{a}_2\le B_M$,
\[
\Big|\norm{Y_i-a}_2^2-\norm{Y_{i,M}-a}_2^2\Big|
=
\Big|\langle Y_i-Y_{i,M},Y_i+Y_{i,M}-2a\rangle\Big|.
\]
This vanishes on $\{\norm{Y_i}_2\le B_M\}$ since $Y_i=Y_{i,M}$. On the complementary event, $\norm{Y_{i,M}}_2=B_M\le \norm{Y_i}_2$ and $\norm{a}_2\le B_M\le \norm{Y_i}_2$, so
\begin{equation}\label{eq:trunc_pointwise}
\Big|\norm{Y_i-a}_2^2-\norm{Y_{i,M}-a}_2^2\Big|
\le 4\norm{Y_i}_2^2\mathbf 1_{\{\norm{Y_i}_2>B_M\}}.
\end{equation}
Since $Y_i=R_{g_\star}[X]_i+\eta_i$ and $\norm{R_{g_\star}[X]_i}_2\le B_\phi\bar w$, we have $\norm{Y_i}_2\le B_\phi\bar w+\norm{\eta_i}_2$. By Markov's inequality and Assumption~(B1), $\P(\norm{\eta_i}_2>s)\le C_\eta e^{-cs^2}$ for $s\ge0$. Using $(t-B_\phi\bar w)^2\ge t^2/2-B_\phi^2\bar w^2$ and $C_\eta\ge1$, this gives
\[
\P(\norm{Y_i}_2>t)\le C_\eta e^{cB_\phi^2\bar w^2}e^{-ct^2/2},
\qquad t\ge 0.
\]
Integrating this tail yields
\[
\EE\big[\norm{Y_i}_2^2\mathbf 1_{\{\norm{Y_i}_2>B_M\}}\big]
\le C_\eta e^{cB_\phi^2\bar w^2}\Big(B_M^2+\frac2c\Big)e^{-cB_M^2/2}
\le C\frac{\log M}{M}
\]
for every $M\ge2$ with big enough $C$. 

\end{proof}

In the variance argument, we use bounded responses and center the squared
loss at their conditional mean. With $Y_M$ the radially truncated response
from Lemma~\ref{lem:truncation_remainder}, write
\[
\widetilde R_i(X):=\EE[Y_{i,M}\mid X].
\]
Define the excess squared losses $\ell_g$ and $f_g$ relative to the
original regression function and the truncated conditional mean, respectively.
\begin{align*}
\ell_g(X,Y)&:=\frac1N\sum_{i=1}^N
\left(\|Y_i-R_g[X]_i\|_2^2-\|Y_i-R_{g_\star}[X]_i\|_2^2\right),\\
f_g(X,Y_M)&:=\frac1N\sum_{i=1}^N
\left(\|Y_{i,M}-R_g[X]_i\|_2^2
-\|Y_{i,M}-\widetilde R_i(X)\|_2^2\right).
\end{align*}
Let $\calD_M=\{(X^m,Y^m)\}_{m=1}^M$ consist of independent copies of
$(X,Y)$, let $Y_M^m$ be the truncation of $Y^m$, and let $\widehat g_M$
be an estimator based on $\calD_M$. In the conditional expectations below,
$(X,Y)$ is an independent test observation. The variance term $T_M$ uses
the original responses in the empirical loss, while $\widetilde T_M$ uses
the truncated responses and their conditional mean in both losses. In particular, we define 
\begin{align*}
T_M&:=\EE[\ell_{\widehat g_M}(X,Y_M)\mid\calD_M]
 -\frac{2}{M}\sum_{m=1}^M\ell_{\widehat g_M}(X^m,Y^m),\\
\widetilde T_M&:=\EE[f_{\widehat g_M}(X,Y_M)\mid\calD_M]
 -\frac{2}{M}\sum_{m=1}^M f_{\widehat g_M}(X^m,Y_M^m).
\end{align*}
The following lemma bounds the difference between $\tilde{T}_M$ and $T_M$, allowing us to bound the truncated error term in the upper bound and have that bound hold over the untruncated term $T_M$ up to an error of ${\log{M}}/{M}.$
The proof first bounds the effect of truncating the empirical responses.
It then computes the change from replacing the original regression function
by $\widetilde R_i$ in the population and empirical losses.

\begin{lemma}[Reduction to the truncated regression function]
\label{lem:truncated_regression_reduction}
Under Assumption~(B1), suppose $R_{g_\star}[X]_i=\EE[Y_i\mid X]$ and
$\|R_{g_\star}[X]_i\|_2, \|R_{\estimator}[X]_i\|_2\le B_M$ for each $i\in[N]$. Then \begin{equation}\label{eq:truncation_regression_reduction}
\left|\EE T_M-\EE\widetilde T_M\right|
\le C\frac{\log M}{M}.
\end{equation}
The constants may depend on the noise parameters.
\end{lemma}

\begin{proof}
Expanding the losses and applying the triangle inequality and
Lemma~\ref{lem:truncation_remainder} gives
\begin{align}
&\EE\left|\frac1M\sum_{m=1}^M
\big[\ell_{\widehat g_M}(X^m,Y_M^m)-\ell_{\widehat g_M}(X^m,Y^m)\big]\right|
\notag\\
&\quad\le\frac1{MN}\sum_{m=1}^M\sum_{i=1}^N
\Bigl(\EE\bigl|\|Y_{i,M}^m-R_{\widehat g_M}[X^m]_i\|_2^2
              -\|Y_i^m-R_{\widehat g_M}[X^m]_i\|_2^2\bigr|
\notag\\
&+\EE\bigl|\|Y_{i,M}^m-R_{g_\star}[X^m]_i\|_2^2
                       -\|Y_i^m-R_{g_\star}[X^m]_i\|_2^2\bigr|\Bigr)
\le C\frac{\log M}{M}.
\label{eq:trunc_empirical_comparison}
\end{align}
Next, set
\[
b_M:=\frac1N\sum_{i=1}^N
\EE\|\widetilde R_i(X)-R_{g_\star}[X]_i\|_2^2.
\]
The identity $\widetilde R_i(X)-R_{g_\star}[X]_i
=\EE[Y_{i,M}-Y_i\mid X]$ and Jensen's inequality give
\[
\|\EE[Y_{i,M}-Y_i\mid X]\|_2^2
\le \EE[\|Y_{i,M}-Y_i\|_2^2\mid X].
\]
Taking expectation over $X$ in this conditional Jensen bound and using
the law of total expectation yields
\begin{align*}
b_M
&=\frac1N\sum_{i=1}^N\EE\big[\|\EE[Y_{i,M}-Y_i\mid X]\|_2^2\big]\\
&\le\frac1N\sum_{i=1}^N\EE\big[\EE[\|Y_{i,M}-Y_i\|_2^2\mid X]\big]\\
&=\frac1N\sum_{i=1}^N\EE\|Y_{i,M}-Y_i\|_2^2.
\end{align*}
Since $\|Y_{i,M}\|_2\le B_M$, we may choose $a=Y_{i,M}$ in
Lemma~\ref{lem:truncation_remainder}.
The truncated squared loss then vanishes, so
\[
\EE\|Y_i-Y_{i,M}\|_2^2
=\EE\Big|\|Y_i-Y_{i,M}\|_2^2-\underbrace{\|Y_{i,M}-Y_{i,M}\|_2^2}_{=0}\Big|
\le C\frac{\log M}{M}.
\]
The same constant $C$ works for every $i$, so
\[
b_M\le\frac1N\sum_{i=1}^N C\frac{\log M}{M}
=C\frac{\log M}{M}.
\]
Expanding the difference between $\ell_g$ and $f_g$ we get:
\[
\ell_g(X,Y_M)-f_g(X,Y_M)
=\frac1N\sum_{i=1}^N
\left(\|Y_{i,M}-\widetilde R_i(X)\|_2^2
-\|Y_{i,M}-R_{g_\star}[X]_i\|_2^2\right).
\]
Add and subtract $\widetilde R_i(X)$ inside the second squared norm.
The identity $\|u+v\|_2^2=\|u\|_2^2+2\langle u,v\rangle+\|v\|_2^2$
then gives
\begin{align*}
\|Y_{i,M}-R_{g_\star}[X]_i\|_2^2
&=\|Y_{i,M}-\widetilde R_i(X)\|_2^2
  +\|\widetilde R_i(X)-R_{g_\star}[X]_i\|_2^2\\
&\quad+2\langle Y_{i,M}-\widetilde R_i(X),
                    \widetilde R_i(X)-R_{g_\star}[X]_i\rangle.
\end{align*}
The first term on the right cancels in the loss difference above. The cross
term vanishes after conditioning on $X$, since
\[
\EE[\langle Y_{i,M}-\widetilde R_i(X), \widetilde R_i(X)-R_{g_\star}[X]_i\rangle\mid X]
=\langle\EE[Y_{i,M}-\widetilde R_i(X)\mid X], \widetilde R_i(X)-R_{g_\star}[X]_i\rangle=0.
\]
The remaining term is $-\|\widetilde R_i(X)-R_{g_\star}[X]_i\|_2^2$.
Averaging over particles and using independence of the test observation
from $\calD_M$ gives
\[
\EE[\ell_{\widehat g_M}(X,Y_M)-f_{\widehat g_M}(X,Y_M)\mid\calD_M]=-b_M.
\]
The same cancellation of the fitted prediction holds at each training
observation, so taking the mean of the empirical average gives
\[
\EE\left[\frac1M\sum_{m=1}^M
\big[\ell_{\widehat g_M}(X^m,Y_M^m)-f_{\widehat g_M}(X^m,Y_M^m)\big]\right]
=-b_M.
\]
Consequently,
\[
\EE T_M-\EE\widetilde T_M
=b_M+\frac{2}{M}\sum_{m=1}^M\EE\big[
\ell_{\widehat g_M}(X^m,Y_M^m)-\ell_{\widehat g_M}(X^m,Y^m)\big].
\]
Combining the bound on $b_M$ with~\eqref{eq:trunc_empirical_comparison}
proves~\eqref{eq:truncation_regression_reduction}.
\end{proof}

\subsection{Covering number bound}

For a probability measure $\nu$ on $\calC_d^2$, write
\[
 d_{1,\nu}(g,\widetilde g):=\int\|g(x,y)-\widetilde g(x,y)\|_2\,\nu(dx,dy).
\]
For a class $\mathcal F$ equipped with a metric $d$, let
$\calN(\varepsilon,\mathcal F,d)$ denote the covering number, i.e., the smallest number of closed balls
of radius $\varepsilon$, with centers in $\mathcal F$, whose union contains $\mathcal F$. 

To bound the variance error in the upper bound, we use the following theorem, which bounds the expected supremum of the empirical process over a function class $\mathcal F$ in terms of its covering number.  For the proof, we refer the reader to \cite{hamers2006nonasymptotic}, where a similar upper bound is given in a different setup.

\begin{theorem}[{\cite[Theorem~3.1]{hamers2006nonasymptotic}}]
\label{thm:hamers_kohler}
Let $\mathcal F$ be a class of functions
$f:\mathbb R^p\to\mathbb R$ satisfying $|f(z)|\le R$ for all $f\in\mathcal F$
and $z\in\mathbb R^p$, where $R>0$.
Let $Z,Z_1,\ldots,Z_{2n}$ be independent, identically distributed random
vectors in $\mathbb R^p$.
For every $c_2>0$ and $\varepsilon>0$,
\begin{align}
&\EE\sup_{f\in\mathcal F}
\left\{\EE f(Z)-\frac1n\sum_{j=1}^n f(Z_j)-c_2\EE[f(Z)^2]\right\}
\notag\\
&\quad\le
\left(6c_2R^2+\frac43R+\frac{12}{5c_2}\right)
\frac{\EE\log\calN(\varepsilon,\mathcal F,d_{1,\nu_{2n}}
)}{n}
+(6c_2R+2)\varepsilon.
\label{eq:hamers_kohler}
\end{align}
Here $\nu_{2n}:=(2n)^{-1}\sum_{j=1}^{2n}\delta_{Z_j}$ and $\calN(\varepsilon,\mathcal F,d_{1,\nu_{2n}})$
is the internal covering number for the empirical $L^1$ distance
between two functions $f,\widetilde f\in\mathcal F$
\[
d_{1,\nu_{2n}}(f,\widetilde f)=\frac1{2n}\sum_{j=1}^{2n}|f(Z_j)-\widetilde f(Z_j)|.
\]
\end{theorem}

The next lemma bounds the covering number in our estimator class. 
\begin{lemma}[Covering number bound for $\estClass$]
\label{lem:sparse_covering}
Let $\estClass$ be defined in Definition~\ref{def:estimator_class},
with $\calC_d=[-1,1]^d$, $0<q\le1$, $1\le \hat{H}_M\le H$ and
$K_M\ge2\hat{H}_M$. For every probability measure $\nu$ on
$\calC_d^2$ and every $0<\varepsilon<1$,
\begin{equation}\label{eq:free_m_head_cover_bound}
 \log\calN(\varepsilon,\estClass,d_{1,\nu})
 \le C\{K_M+\hat{H}_M (2rd+r_V(d+d_V))\}
       \log\frac{CK_M \hat{H}_M}{\varepsilon}.
\end{equation}
Here $C$ depends only on $B_0,\bar a,\bar w,\beta,r,r_V$.
\end{lemma}

\begin{proof}
Since $\nu$ is a probability measure on $\calC_d^2$,
\[
d_{1,\nu}(g,\widetilde g)
\le \|g-\widetilde g\|_\infty\int 1\,d\nu
=\|g-\widetilde g\|_\infty,
\qquad
\|g-\widetilde g\|_\infty
:=\sup_{x,y\in\calC_d}\|g(x,y)-\widetilde g(x,y)\|_2.
\]
Thus a supremum-norm cover is also a $d_{1,\nu}$ cover of the same radius. Thus, we bound the covering number in the supremum norm. To do so, we first bound the interaction function error in the supremum norm in terms of errors in the matrices and the activation functions. We then construct matrix nets through bounded low-rank factorizations and activation nets in finite-dimensional piecewise-polynomial spaces. Combining these nets over all admissible interval allocations and recentering within $\estClass$ gives a cover. 

Set $\gamma=\min\{\beta,1\}$. Take $g\in\estClass$ with a representation
\[
g(x,y)=\sum_{h=1}^{\hat{H}_M}\phi_h(x^\top A_hy)W_hy,
\qquad
\phi_h\in\Phi_{K_{M,h}}^s(a_h),\quad
\sum_{h=1}^{\hat{H}_M} a_h^q\le1.
\]
Let $\widetilde g$ be another function in $\estClass$ with 
matrices $\widetilde A_h,\widetilde W_h$ and activations
$\widetilde\phi_h$. 
Write $u_h=x^\top A_hy$ and
$\widetilde u_h=x^\top\widetilde A_hy$. For each head,
\begin{align*}
&\phi_h(u_h)W_hy-\widetilde\phi_h(\widetilde u_h)\widetilde W_hy\\
=& 
  [\phi_h(u_h)-\phi_h(\widetilde u_h)]W_hy
  +\phi_h(\widetilde u_h)(W_h-\widetilde W_h)y +
  [\phi_h(\widetilde u_h)-\widetilde\phi_h(\widetilde u_h)]
  \widetilde W_hy.
\end{align*}
Using the H\"older and supremum bounds on $\phi_h$ and the value-matrix
bounds, we obtain
\begin{align}
\|g-\widetilde g\|_\infty
&\le B_0\bar w\sum_{h=1}^{\hat{H}_M} a_h
   \left(\sup_{x,y\in\calC_d}
       |x^\top(A_h-\widetilde A_h)y|\right)^\gamma \notag\\
&\quad+B_0\sum_{h=1}^{\hat{H}_M} a_h
   \sup_{y\in\calC_d}\|(W_h-\widetilde W_h)y\|_2
   +\bar w\sum_{h=1}^{\hat{H}_M}
       \|\phi_h-\widetilde\phi_h\|_\infty.
\label{eq:decomposition_1}
\end{align}

Next, we construct per-head nets of radius $\delta$ for both matrix distances
in \eqref{eq:decomposition_1} and of radius $\delta_\phi$ for the
activation supremum norm. Specifically, we require that:
\[
\sup_{x,y\in\calC_d}|x^\top(A_h-\widetilde A_h)y| \le \delta, \quad \sup_{y\in\calC_d}\|(W_h-\widetilde W_h)y\|_2  \le \delta, 
\]
and $\|\phi_h-\widetilde\phi_h\|_\infty \le \delta_\phi$. It then follows that 
the right-hand side of \eqref{eq:decomposition_1} is bounded by
$B_0\bar w\delta^\gamma+B_0\delta+\hat{H}_M\bar w\delta_\phi$ since $\sum_h a_h\le\sum_h a_h^q\le1$.
Accordingly, for such $\delta$-nets, choosing
\[
\delta=c\varepsilon^{1/\gamma},
\qquad
\delta_\phi=\min\left\{1,\frac{\varepsilon}{6\hat{H}_M\bar w}\right\}
\]
with $0<c<\min\{1,\bar a,\bar w\}$ satisfying
$B_0\bar w c^\gamma+B_0c\le1/3$, we have that $\|g-\widetilde g\|_\infty\le\varepsilon/2$. 
In the following, we construct a $\delta$-net for the interaction matrices $A_h$ and value matrices $W_h$ and a $\delta_\phi$-net for the activation functions $\phi_h$. We then combine these nets to obtain a covering number bound for the entire class $\estClass$. 

\emph{Covering the interaction matrix.}
Let $A\ne0$, $E=\operatorname{range}(A)$ and
$k=\operatorname{rank}(A)\le r$. Fix linear coordinates on $E$.
Choose $q_1,\ldots,q_k$ in its $\ell^1$ unit ball to maximize the
absolute determinant of their coordinate matrix. The maximum exists by
compactness and is positive, so the $q_i$ form a basis.
If $z=\sum_i c_iq_i\ne0$, replacing column $i$ by the coordinates of
$z/\|z\|_1$ multiplies the absolute determinant by $|c_i|/\|z\|_1$.
Thus $|c_i|\le\|z\|_1$, which also holds for $z=0$.
The $i$th coordinate of $Ay$ in this basis is linear in $y$, so it has
the form $v_i^\top y$. Hence
\[
A=\sum_{i=1}^k q_iv_i^\top,\qquad
\|q_i\|_1\le1,\qquad
\|v_i\|_1=\sup_{\|y\|_\infty \le 1}|v_i^\top y|
\le\sup_{y\in\calC_d}\|Ay\|_1
=\sup_{x,y\in\calC_d}|x^\top Ay|\le\bar a.
\]
The equalities for the suprema follow from $\ell^1$--$\ell^\infty$
duality.
Cover the $\ell^1$ balls containing $q_i$ and $v_i$ at radii
$\eta_q=\delta/(4r\bar a)$ and $\eta_v=\delta/(4r)$.
For the corresponding net points $\widetilde q_i,\widetilde v_i$,
set $\widetilde A=\sum_{i=1}^r\widetilde q_i\widetilde v_i^\top$.
Using
\[
q_iv_i^\top-\widetilde q_i\widetilde v_i^\top
=(q_i-\widetilde q_i)v_i^\top
+\widetilde q_i(v_i-\widetilde v_i)^\top
\]
and $\sup_{x,y\in\calC_d}|x^\top uv^\top y|=\|u\|_1\|v\|_1$ gives
\begin{align*}
\sup_{x,y\in\calC_d}|x^\top(A-\widetilde A)y|
&\le\sum_{i=1}^r
\left(\bar a\|q_i-\widetilde q_i\|_1
+\|v_i-\widetilde v_i\|_1\right)\\
&\le r(\bar a\eta_q+\eta_v)=\delta/2.
\end{align*}
Thus every matrix lies within distance $\delta/2$ of a product-net
approximant in the bilinear-form distance. For a ball of radius $R$
in a $d$-dimensional normed space, equipped with
$d_{\|\cdot\|}(u,v):=\|u-v\|$, the covering bound in
\cite[Example~5.8]{Wainwright_2019} gives
\begin{equation}\label{eq:all_norm_ball_covering}
  \calN(\eta,\mathcal B_R,d_{\|\cdot\|})
  \le\left(1+\frac{2R}{\eta}\right)^d.
\end{equation}
Applying \eqref{eq:all_norm_ball_covering}, the number of factor tuples 
covering the $q_i$ and $v_i$ balls is at most
\[
\left[(1+2/\eta_q)^d(1+2\bar a/\eta_v)^d\right]^r
=(1+8r\bar a/\delta)^{2rd}.
\]
To ensure that all representatives adhere to the constraint
$\sup_{x,y\in\calC_d}|x^\top Ay|\le\bar a$, we consider only
representatives whose balls meet the rank-constrained matrix class satisfying
$\sup_{x,y\in\calC_d}|x^\top Ay|\le\bar a$ in their $\delta/2$-ball.
This ensures a cover of all the matrices $A$ under consideration.
We then change each center to one of these matrices in its
ball, yielding a $\delta$-net by the triangle inequality.

\emph{Covering the value matrices.}
For $W$ of rank $k\le r_V$, choose an orthonormal basis
$q_1,\ldots,q_k$ of its range and set $v_i^\top=q_i^\top W$. Then
\[
W=\sum_{i=1}^k q_iv_i^\top,\qquad
\|q_i\|_2=1,\qquad
\|v_i\|_1=\sup_{y\in\calC_d}|q_i^\top Wy|\le\bar w.
\]
Cover the Euclidean unit ball containing $q_i$ in $\mathbb R^{d_V}$
at radius $\eta_q=\delta/(4r_V\bar w)$ and the $\ell^1$ ball containing
$v_i$ in $\mathbb R^d$ at radius $\eta_v=\delta/(4r_V)$. Set
$\widetilde W=\sum_{i=1}^{r_V}\widetilde q_i\widetilde v_i^\top$ for
the corresponding net points. The same rank-one decomposition, now using
$\sup_{y\in\calC_d}\|uv^\top y\|_2=\|u\|_2\|v\|_1$, gives
\begin{align*}
\sup_{y\in\calC_d}\|(W-\widetilde W)y\|_2
&\le\sum_{i=1}^{r_V}
\left(\bar w\|q_i-\widetilde q_i\|_2
+\|v_i-\widetilde v_i\|_1\right)\\
&\le r_V(\bar w\eta_q+\eta_v)=\delta/2.
\end{align*}
As before, the number of tuples bounds the size of the cover of radius $\delta$ obtained by recentering. That number is
bounded by
\[
\left[(1+2/\eta_q)^{d_V}(1+2\bar w/\eta_v)^d\right]^{r_V}
=(1+8r_V\bar w/\delta)^{r_V(d+d_V)}.
\]

\emph{Covering the activations.}
Fix a positive-integer allocation $(K_{M,h})_{h=1}^{\hat{H}_M}$ with
$\sum_h K_{M,h}\le K_M$. For each head, the continuous piecewise
polynomials on its fixed grid form a space of dimension at most
$(s+1)K_{M,h}$, and $\Phi_{K_{M,h}}^s(1)$ is contained in its
supremum-norm ball of radius $B_0$. Cover that ball at radius
$\delta_\phi/2$ using \eqref{eq:all_norm_ball_covering} and recenter
within $\Phi_{K_{M,h}}^s(1)$. This gives a $\delta_\phi$ cover of size
at most $(1+4B_0/\delta_\phi)^{(s+1)K_{M,h}}$. It covers every
$\Phi_{K_{M,h}}^s(a_h)$ since $a_h\le1$. 
Finally, multiplying the per-head covering numbers yields at most $(1+4B_0/\delta_\phi)^{(s+1)K_M}$ tuples for each head allocation. 
The partial sums $\bigl(\sum_{j=1}^h K_{M,j}\bigr)_{h=1}^{\hat{H}_M}$
give a bijection between the allocations and strictly increasing
$\hat{H}_M$-tuples in $\{1,\ldots,K_M\}$. Thus there are
$\binom{K_M}{\hat{H}_M}\le(eK_M/\hat{H}_M)^{\hat{H}_M}$ allocations.

\emph{Combining the covers.}
For each $(K_{M,h})_{h=1}^{\hat{H}_M}$, form kernels from all the matrix
and activation net points. By \eqref{eq:decomposition_1}, these kernels
give a supremum-norm cover at radius $\varepsilon/2$.
The activation net points were chosen head by head, so their joint
strengths may exceed the $\ell^q$ budget. Keep each $\varepsilon/2$-ball
that meets $\estClass$ and replace its center by a member of $\estClass$
in that ball. The triangle inequality gives a cover of
radius $\varepsilon$ where all heads adhere to the conditions. Taking logarithms yields
\begin{align*}
\log\calN(\varepsilon,\estClass,\|\cdot\|_\infty)
&\le \hat{H}_M\log(eK_M/\hat{H}_M)
     +(s+1)K_M\log(1+4B_0/\delta_\phi)\\
&\quad +2rd\,\hat{H}_M\log(1+8r\bar a/\delta)\\
&\quad +r_V(d+d_V)\hat{H}_M\log(1+8r_V\bar w/\delta)\\
&\le C\{K_M+\hat{H}_M(2rd+r_V(d+d_V))\}
   \log(CK_M\hat{H}_M/\varepsilon).
\end{align*}
In the last inequality, we used the choices of $\delta$ and $\delta_\phi$.
The comparison at the start of the proof gives the stated bound for
$d_{1,\nu}$.

\end{proof}

\section{Auxiliary lemmas - lower bound}

\subsection{Proof of compatible interaction existence - Proposition~\ref{prop:sigma_interaction_collection}}
\label{subsec:proof_compatible_interaction}
\begin{proof}
Choose a collection of matrix pairs and intervals supplied by
Assumption~\ref{assump:conditional_sigma}.
Fix the smooth bump function
\[
 \delta(u):=
 \begin{cases}
  \exp\!\left(-\dfrac{1}{u(1-u)}\right),&0<u<1,\\
  0,&u\notin(0,1).
 \end{cases}
\]
It is nonzero, belongs to $C^\infty(\mathbb R)$, and is supported on
$[0,1]$; all its derivatives vanish at the endpoints.
The functions $\psi_{h,k}$ below are translated and rescaled copies
of this one fixed bump. Put $\ell:=\min\{\ell_*,1\}$.
At any integer resolution $L_0\ge1$, define
\[
 \Delta:=\frac{\ell}{2L_0},\qquad
 t_{h,k}:=\alpha_h+2(k-1)\Delta,\qquad
 \psi_{h,k}(u):=\Delta^\beta
       \delta\!\left(\frac{u-t_{h,k}}{\Delta}\right).
\]
The supports lie in $I_h$ (defined in Assumption~\ref{assump:conditional_sigma} in the main text) and are separated by gaps of at least $\Delta$.

Write $D_j:=\|\delta^{(j)}\|_\infty$ and
\[
 K_\delta:=
 \sup_{\substack{u,v\in\mathbb R\\u\ne v}}
 \frac{|\delta^{(\ell_\beta)}(u)-\delta^{(\ell_\beta)}(v)|}
      {|u-v|^{\beta-\ell_\beta}}<\infty,
\]
where $\ell_\beta = \lceil\beta\rceil-1$.
Fix $b\in[-1,1]^{L_0}$ and put
$F_{h,b}(u):=\sum_k b_k\psi_{h,k}(u)$.
Disjoint supports and $\Delta\le1$ give
\[
 \|F_{h,b}^{(j)}\|_\infty
 \le D_j\Delta^{\beta-j}\le D_j,
 \qquad 0\le j\le\ell_\beta.
\]
To bound the last term in~\eqref{eq:holder_class_def} in the main text, fix $u\ne v$.
If $u,v$ lie in the same bump support, or at least one lies outside
all bump supports, the definition of $K_\delta$ and
$\beta-\ell_\beta$ give
\[
 \frac{|F_{h,b}^{(\ell_\beta)}(u)-F_{h,b}^{(\ell_\beta)}(v)|}
       {|u-v|^{\beta-\ell_\beta}}
 \le K_\delta\Delta^{\beta-\ell_\beta-(\beta-\ell_\beta)}=K_\delta.
\]
If both points lie outside all supports, the numerator is zero.
If $u,v$ lie in distinct bump supports, then $|u-v|\ge\Delta$, so
\[
 \frac{|F_{h,b}^{(\ell_\beta)}(u)-F_{h,b}^{(\ell_\beta)}(v)|}
       {|u-v|^{\beta-\ell_\beta}}
 \le\frac{2D_{\ell_\beta}\Delta^{\beta-\ell_\beta}}
            {|u-v|^{\beta-\ell_\beta}}
 \le2D_{\ell_\beta}.
\]
Consequently,
\[
 \sup_{\substack{u,v\in[-\bar a,\bar a]\\u\ne v}}
 \frac{|F_{h,b}^{(\ell_\beta)}(u)-F_{h,b}^{(\ell_\beta)}(v)|}
      {|u-v|^{\beta-\ell_\beta}}
 \le\max\{K_\delta,2D_{\ell_\beta}\}.
\]
Together with
$\|F_{h,b}\|_\infty\le D_0\Delta^\beta
=(\ell/2)^\beta D_0L_0^{-\beta}$, this proves property (i) of
Definition~\ref{def:ri_interaction_collection} in the main text with
\[
 C_b:=\sum_{j=0}^{\ell_\beta}D_j+
             \max\{K_\delta,2D_{\ell_\beta}\},
 \qquad B_b:=(\ell/2)^\beta D_0.
\]

For the energy bound, abbreviate $\psi=\psi_{h,k}$ and recall that $U_h=X^\top A_h {X'}$ and $\Sigma_h(u):=\EE[X' (X')^\top\mid U_h=u]$. 
The identity $\|W_hX'\|_2^2=\operatorname{tr}(W_h^\top W_hX'(X')^\top)$
and Assumption~\ref{assump:conditional_sigma} give
\begin{equation}\label{eq:sigma_interaction_norm}
 \begin{aligned}
 \|v_{hk}\|_{L^2_\rho}^2
 &=\EE[\psi(U_h)^2\operatorname{tr}(W_h^\top W_hX'(X')^\top)]\\
 &=\int_{I_h}\psi(u)^2
       \operatorname{tr}(W_h^\top W_h\Sigma_h(u))\,\mu_h(du).
 \end{aligned}
\end{equation}
The factor $\psi(U_h)^2$ is fixed when conditioning on $U_h$,
and its support lies in $I_h$. Applying
\eqref{eq:second_moment_lower_bound} and
\eqref{eq:mu_lower_bound} in the main text now yields
\begin{align}
 \|v_{hk}\|_{L^2_\rho}^2
 &\ge\kappa\int_{I_h}\psi_{h,k}(u)^2\,\mu_h(du)\notag\\
 &\ge\kappa c_{\mathrm{sc}}\int_{I_h}\psi_{h,k}(u)^2\,du\notag\\
 &=\kappa c_{\mathrm{sc}}\Delta^{2\beta+1}
                      \|\delta\|_{L^2(\mathbb R)}^2
 =c_bL_0^{-2\beta-1},
 \label{eq:sigma_bump_energy}
\end{align}
where  $c_b:=\kappa c_{\mathrm{sc}}(\ell/2)^{2\beta+1}
                         \|\delta\|_{L^2(\mathbb R)}^2>0$.
This proves property (ii). The chosen collection is
$C_R$-compatible by Assumption~\ref{assump:conditional_sigma}.
Applying \eqref{eq:compatibility} with
$f_h=\sum_k a_{hk}\psi_{h,k}$ therefore gives property (iii).
The same collection works at every resolution, and all three constants
are uniform as asserted.
\end{proof}

\subsection{Construction of Orthogonal heads}

The next proposition provides an example of a function that satisfies Assumption~\ref{assump:conditional_sigma} in the main text with $C_R =1$.
\begin{proposition}
\label{prop:CR_ddV_example}

Suppose the tokens are i.i.d.\ uniform on $\calC_d=[-1,1]^d$.
For every $1\le H\le dd_V$, there are rank-one matrix pairs satisfying
Assumption~\ref{assump:conditional_sigma} of the main paper with $C_R=1$. For any fixed
$0<a\le\bar a$ and $0<w\le\bar w$, the construction gives
$\ell_*=a/4$, $c_{\mathrm{sc}}=(\log 2)/(2a)$ and $\kappa=w^2/16$.
\end{proposition}
\label{sec:proof_sigma_normalized_example}
\begin{proof}
Since the tokens are drawn i.i.d., they are both exchangeable and independent; therefore, they satisfy Assumption~\ref{assumption:data_dist}. 
We shall now prove that all of the constraints of Assumption~\ref{assump:conditional_sigma} hold.
Let $(X,X')\sim\rho$ be a pair of independent tokens.
Choose $H$ distinct pairs $(j_h,b_h)\in[d_V]\times[d]$ and set
\[
 A_h:=ae_1e_1^\top,\qquad
 W_h:=w\varepsilon_{j_h}e_{b_h}^\top,\qquad h\in[H],
\]
where $e_b$ and $\varepsilon_j$ are coordinate vectors in $\R^d$ and
$\R^{d_V}$, respectively. The matrices have rank one, 
$|x^\top A_hy|\le a$ and $\|W_hy\|_2\le w$ for all $x,y\in\calC_d$.

The interaction is common across all heads and has the following form 
\[
U:= X^\top A_h {X'} = aX_1X'_1.
\]

Conditionally on $X_1=x\ne0$, $U$ is uniform on
$[-a|x|,a|x|]$. Integrating over $X_1$ gives the density
\begin{align*}
 p_U(u)
 &=\int_{\{x\in[-1,1]:\,|x|\ge |u|/a\}}\frac{1}{2a|x|}\,\frac{dx}{2}\\
 &=\frac{1}{2a}\int_{|u|/a}^1\frac{dx}{x}
  =\frac{1}{2a}\log\frac{a}{|u|},
 \qquad 0<|u|<a .
\end{align*}
On the interval $I=[a/4,a/2]$, this density is bounded below by
$(\log 2)/(2a)$, as required in equation~\eqref{eq:mu_lower_bound} of the main paper.

Write $\Sigma(u):=\EE[X'(X')^\top\mid U=u]$. For $b\ge2$, the coordinate
$X'_b$ is centered and independent of the joint vector
$(U,(X'_c)_{c\ne b})$. The off-diagonal
entries of $\Sigma(u)$ therefore vanish, and for $b\ge2$,
\[
 \Sigma_{bb}(u)=\EE[(X'_b)^2]=\frac12\int_{-1}^1 t^2\,dt=\frac13 .
\]
Also
$|X'_1|\ge |U|/a$ because $|X_1|\le1$. Thus, for almost every
$u\in I$, $\Sigma_{11}(u)\ge (u/a)^2\ge 1/16$. For each head,
\[
 \operatorname{tr}(W_h^\top W_h\Sigma(u))
 =w^2\Sigma_{b_hb_h}(u)\ge w^2/16
 \qquad\text{for almost every $u\in I$}.
\]
This gives the projected second-moment bound in equation~\eqref{eq:second_moment_lower_bound} and verifies the two nondegeneracy conditions in Assumption~\ref{assump:conditional_sigma} of the main paper.

Next, we show compatibility. First, take bounded activations $f_h$.
For $h\ne k$, the corresponding head interactions have zero inner
product if $j_h\ne j_k$, since their outputs lie in different
coordinates. If $j_h=j_k$, then $b_h\ne b_k$, and both outputs lie in
the same coordinate. Substituting $W_hX'=wX'_{b_h}\varepsilon_{j_h}$
and the corresponding expression for $W_kX'$ gives
\[
 \langle f_h(U)W_hX',f_k(U)W_kX'\rangle
 =w^2 f_h(U)f_k(U)X'_{b_h}X'_{b_k}.
\]
Taking the conditional expectation given $U$ gives 
\begin{align*}
 \EE\!\left[\langle f_h(U)W_hX',f_k(U)W_kX'\rangle\mid U\right]
 &=w^2 f_h(U)f_k(U)\EE[X'_{b_h}X'_{b_k}\mid U]\\
 &=w^2 f_h(U)f_k(U)\Sigma_{b_hb_k}(U)=0, 
\end{align*}
since the off-diagonal entry
$\Sigma_{b_hb_k}(U) = 0$.
Hence, we have orthogonality of the kernel function between heads, and the squared $L^2_\rho$ norm of the sum equals the sum of
the individual squared norms, giving equation~\eqref{eq:compatibility} of the main paper
with $C_R=1$.
\end{proof}

\subsection{Selection of localized interaction functions}
\label{sec:proof_ri_rectengular_selection}
\begin{lemma}
\label{lem:ri_rectangular_selection}
Set
\[
 H_0=\max\{1,\lfloor H/(16C_R)\rfloor\}.
\]
For an integer $J\ge1$, fix a collection of interaction functions as in
Definition~\ref{def:ri_interaction_collection} with $L_0=\lceil32C_R\rceil J$.
There are $H_0$ distinct heads and exactly $J$
selected bumps in each such head whose corresponding
interaction functions, relabelled
$\widetilde v_{h\ell}$, satisfy, for every real array $a$,
\begin{equation}\label{eq:ri_selected_lower}
 \left\|\sum_{h=1}^{H_0}\sum_{\ell=1}^J
 a_{h\ell}\widetilde v_{h\ell}\right\|_{L^2_\rho}^2
 \ge \frac14\sum_{h,\ell}a_{h\ell}^2
          \|\widetilde v_{h\ell}\|_{L^2_\rho}^2
 \ge c_* J^{-2\beta-1}\sum_{h,\ell}a_{h\ell}^2,
\end{equation}
where $c_*=(c_b/4)\lceil32C_R\rceil^{-2\beta-1}$.
The chosen bump indices may differ between heads.
\end{lemma}

We prove Lemma~\ref{lem:ri_rectangular_selection} using the quantitative
restricted-invertibility theorem stated below. We refer the reader to
\cite[Theorem~2]{spielman2012elementary} for its proof. 

\begin{theorem}[Restricted-invertibility]
    \label{thm:quantitative_restricted_invertibility}
    Let $u_1,\ldots,u_K\in\mathbb R^D$ satisfy
    \[
     \sum_{i=1}^K u_i u_i^\top=I_D.
    \]
    For a nonzero linear operator $U:\mathbb R^D\to\mathbb R^D$ and
    $0<\varepsilon<1$, there exists a subset $\sigma\subseteq[K]$ such that
    \[
     |\sigma|\ge
     \left\lfloor\varepsilon^2
     \frac{\|U\|_F^2}{\|U\|_{\op}^2}\right\rfloor,
    \]
    the vectors $\{Uu_i:i\in\sigma\}$ are linearly independent and
    \[
     \lambda_{\min}\!\left(
     \left.\sum_{i\in\sigma}(Uu_i)(Uu_i)^\top
     \right|_{\operatorname{span}\{Uu_i:i\in\sigma\}}
     \right)
     >
     (1-\varepsilon)^2\frac{\|U\|_F^2}{K}.
    \]
\end{theorem}

\begin{proof}[Proof of Lemma~\ref{lem:ri_rectangular_selection}]

We start with the full collection
$\{v_{hk}:h\in[H],\,k\in[L_0]\}$ before selecting any heads
or bumps. Define
\[
 u_{hk}:=\frac{v_{hk}}{\|v_{hk}\|_{L^2_\rho}}.
\]
These functions are well defined by the positive lower bound
on the bump energies in
Definition~\ref{def:ri_interaction_collection} in the main text.

Let $G$ be the Gram matrix of this normalized collection.

We now proceed in 4 steps:

\emph{Step 1: Orthogonality within a head and normalization.}
For a fixed head $h$ and distinct bump indices $k\ne k'$, the disjoint
scalar supports in Definition~\ref{def:ri_interaction_collection}\allowbreak\textup{(i)} give
$\psi_{h,k}(u)\allowbreak\psi_{h,k'}(u)=0$ for every $u$.
Consequently,
\begin{equation}\label{eq:ri_within_head_orthogonality}
 \langle v_{hk},v_{hk'}\rangle_{L^2_\rho}
 =\int
 \psi_{h,k}(x^\top A_hy)\psi_{h,k'}(x^\top A_hy)
 \|W_hy\|_2^2\,\rho(dx,dy)=0.
\end{equation}
By Definition~\ref{def:ri_interaction_collection}\textup{(ii)}, every function $v_{hk}$ has a positive norm.
Let $e_{hk}$ denote the coordinate vector with a one in position $(h,k)$
and zeros elsewhere, and define
\[
 T:\mathbb R^{HL_0}\longrightarrow L^2(\rho;\mathbb R^{d_V}),
 \qquad Ta:=\sum_{h=1}^H\sum_{k=1}^{L_0}a_{hk}\frac{v_{hk}}{\|v_{hk}\|_{L^2_\rho}}.
\]
By this definition, $Te_{hk}=v_{hk}/\|v_{hk}\|_{L^2_\rho}$, so
\begin{equation}\label{eq:ri_unit_columns}
 \|Te_{hk}\|_{L^2_\rho}
 =\frac{\|v_{hk}\|_{L^2_\rho}}{\|v_{hk}\|_{L^2_\rho}}=1.
\end{equation}
To bound $T$, apply\ Definition~\ref{def:ri_interaction_collection} {{\textup  {(iii)}}} to the real coefficient
array $(a_{hk}/\|v_{hk}\|_{L^2_\rho})$. Orthogonality
\eqref{eq:ri_within_head_orthogonality} and normalization then yield

\begin{equation}\label{eq:ri_normalized_upper}
 \begin{aligned}
 \|Ta\|_{L^2_\rho}^2
 =\left\|\sum_{h,k}\frac{a_{hk}}{\|v_{hk}\|_{L^2_\rho}}v_{hk}
   \right\|_{L^2_\rho}^2
 & \le C_R\sum_h
       \left\|\sum_k\frac{a_{hk}}{\|v_{hk}\|_{L^2_\rho}}v_{hk}
       \right\|_{L^2_\rho}^2\\
 &=C_R\sum_{h,k}\frac{a_{hk}^2}{\|v_{hk}\|_{L^2_\rho}^2}
                     \|v_{hk}\|_{L^2_\rho}^2
 =C_R\sum_{h,k}a_{hk}^2.
 \end{aligned}
\end{equation}

\emph{Step 2: A subset with a lower Gram bound.}
The Gram matrix of the normalized interaction functions
is the $HL_0\times HL_0$ matrix with the following elements:

\begin{equation}\label{eq:ri_gram_definition}
 \begin{aligned}
 G_{(h,k),(h',k')}
 &:=\left\langle
 \frac{v_{hk}}{\|v_{hk}\|_{L^2_\rho}},
 \frac{v_{h'k'}}{\|v_{h'k'}\|_{L^2_\rho}}
 \right\rangle_{L^2_\rho}\\
 &=\frac{\langle v_{hk},v_{h'k'}\rangle_{L^2_\rho}}
        {\|v_{hk}\|_{L^2_\rho}\|v_{h'k'}\|_{L^2_\rho}},
 \qquad G=T^*T.
 \end{aligned}
\end{equation}

For every coefficient vector $a$, $a^\top Ga=\|Ta\|_{L^2_\rho}^2$.
Thus~\eqref{eq:ri_unit_columns} and~\eqref{eq:ri_normalized_upper} imply
\begin{equation}\label{eq:ri_gram_bounds}
 G_{(h,k),(h,k)}=1,\qquad
 \operatorname{tr}G=HL_0,\qquad
 0\preceq G\preceq C_R I.
\end{equation}

Put $Q:=G^{1/2}$. Equation~\eqref{eq:ri_gram_bounds} gives
$\|Q\|_F^2=HL_0$ and $\|Q\|_{\op}^2\le C_R$.
Apply Theorem~\ref{thm:quantitative_restricted_invertibility} with $D=K=HL_0$, $U=Q$, the vectors $u_i$ equal
to the canonical basis vectors $e_{hk}$ of $\mathbb R^{HL_0}$, and
$\varepsilon=1/2$. The basis satisfies
$\sum_{h,k}e_{hk}e_{hk}^{\top}=I$, as required by that theorem.
It provides an index set $\mathcal I\subseteq[H]\times[L_0]$ with
\begin{equation}\label{eq:ri_selected_cardinality}
 |\mathcal I|
 \ge\left\lfloor\frac{\|Q\|_F^2}{4\|Q\|_{\op}^2}\right\rfloor
 \ge\left\lfloor\frac{HL_0}{4C_R}\right\rfloor,
\end{equation}
whose selected columns are linearly independent. If $Q_{\mathcal I}$
denotes the matrix of those columns, the theorem bounds the eigenvalues
of $Q_{\mathcal I}Q_{\mathcal I}^{\top}$ on its range below by
$(1-\varepsilon)^2\|Q\|_F^2/(HL_0)=1/4$.
Its nonzero eigenvalues are those of
$Q_{\mathcal I}^{\top}Q_{\mathcal I}=G_{\mathcal I\mathcal I}$.
Column independence therefore gives
\begin{equation}\label{eq:ri_selected_gram}
 G_{\mathcal I\mathcal I}\succeq\tfrac14 I.
\end{equation}

To remove the floor in~\eqref{eq:ri_selected_cardinality}, note that
$L_0=\lceil32C_R\rceil J\ge32C_RJ$, and hence
$t:=HL_0/(4C_R)\ge8HJ\ge8$. Since
$\lfloor t\rfloor\ge t-1\ge t/2$ whenever $t\ge2$, we obtain
\begin{equation}\label{eq:ri_selected_fraction}
 |\mathcal I|\ge\frac{HL_0}{8C_R}.
\end{equation}

\emph{Step 3: Counting heads with enough selected bumps.}
Set $\delta:=1/(8C_R)$, and for each head define
$n_h:=|\{k:(h,k)\in\mathcal I\}|$. Let
\[
 \mathcal H:=\{h\in[H]:n_h\ge\delta L_0/2\},
 \qquad p:=|\mathcal H|.
\]
Every head contributes at most $L_0$ indices, and each head outside
$\mathcal H$ contributes fewer than $\delta L_0/2$. Therefore
\eqref{eq:ri_selected_fraction} implies
\begin{equation}\label{eq:ri_head_counting}
 \delta HL_0\le|\mathcal I|=\sum_{h=1}^H n_h
 \le pL_0+(H-p)\frac{\delta L_0}{2}.
\end{equation}
Dividing by $L_0$ and rearranging~\eqref{eq:ri_head_counting} gives
\begin{equation}\label{eq:ri_number_of_heads}
 p\ge\frac{\delta H}{2-\delta}
 \ge\frac{\delta H}{2}
 =\frac{H}{16C_R}>0.
\end{equation}
Since $p$ is an integer, it is at least one and at least
$\lfloor H/(16C_R)\rfloor$. Thus $p\ge H_0$, including when
$H<16C_R$. Every head in $\mathcal H$ has
\begin{equation}\label{eq:ri_bumps_per_head}
 n_h\ge\frac{\delta L_0}{2}
 =\frac{L_0}{16C_R}
 =\frac{\lceil32C_R\rceil J}{16C_R}\ge2J.
\end{equation}
Choose any $H_0$ distinct heads from $\mathcal H$, and 
$J$ of their selected bump indices. Denote the resulting index set by
$\mathcal S\subseteq\mathcal I$.

\emph{Step 4: Restriction and restoration of the original norms.}
The lower bound~\eqref{eq:ri_selected_gram} remains valid on
$\mathcal S$. Indeed, given $b\in\mathbb R^{\mathcal S}$, extend it by
zeros to $\bar b\in\mathbb R^{\mathcal I}$. Then
\begin{equation}\label{eq:ri_subset_gram}
 b^\top G_{\mathcal S\mathcal S}b
 =\bar b^\top G_{\mathcal I\mathcal I}\bar b
 \ge\tfrac14\|\bar b\|_2^2
 =\tfrac14\|b\|_2^2.
\end{equation}

Relabel the retained interaction functions as $\widetilde v_{h\ell}$,
$h\in[H_0]$, $\ell\in[J]$.
For an arbitrary real array $(a_{h\ell})$, use
$b_{h\ell}:=a_{h\ell}\|\widetilde v_{h\ell}\|_{L^2_\rho}$ in
\eqref{eq:ri_subset_gram}. This gives
\begin{align*}
 \left\|\sum_{h,\ell}a_{h\ell}\widetilde v_{h\ell}\right\|_{L^2_\rho}^2
 &=\left\|\sum_{h,\ell}b_{h\ell}
       \frac{\widetilde v_{h\ell}}{\|\widetilde v_{h\ell}\|_{L^2_\rho}}
       \right\|_{L^2_\rho}^2 =b^\top G_{\mathcal S\mathcal S}b\\
 &\ge\frac14\sum_{h,\ell}a_{h\ell}^2
                  \|\widetilde v_{h\ell}\|_{L^2_\rho}^2\\
 &\ge\frac{c_b}{4}L_0^{-2\beta-1}\sum_{h,\ell}a_{h\ell}^2\\
 &=\frac{c_b}{4}\lceil32C_R\rceil^{-2\beta-1}J^{-2\beta-1}
       \sum_{h,\ell}a_{h\ell}^2.
\end{align*}

Definition~\ref{def:ri_interaction_collection}{{\textup  {(ii)}}} gives the inequality.
This proves~\eqref{eq:ri_selected_lower}.
\end{proof}

\subsection{Proof of the pre-optimized lower bound Theorem~\ref{thm:preoptimized_lower_bound}}
\label{sec:proof_preoptimized_lower_bound}
\begin{proof}

Set
\[
 a_R:=\lceil32C_R\rceil,\qquad
 H_0:=\max\{1,\lfloor H/(16C_R)\rfloor\}.
\]
We first obtain a bound using the $H_0$ heads retained by
Lemma~\ref{lem:ri_rectangular_selection}, keeping the compatibility
factors explicit. We then compare this bound with the $H$-head
expression in \eqref{eq:ri_preoptimized} in the main text.
Proposition~\ref{prop:sigma_interaction_collection} provides compatible collections of localized interaction functions at every resolution.
We use these collections in the following packing argument.
Fix $1\le m\le H_0$ and an integer $J\ge1$, and use the collection at
resolution $L_0=a_RJ$. Apply Lemma~\ref{lem:ri_rectangular_selection},
and denote its selected scalar bumps and interaction functions by
$\widetilde\psi_{h\ell}$ and $\widetilde v_{h\ell}$.
Apply Lemma~\ref{lem:matrix_packing} with $P=H_0$ candidate rows to obtain
$\mathcal B\subset\{-1,0,1\}^{H_0\times J}$. Write $K=|\mathcal B|\ge2$ and
\begin{equation}\label{eq:am_def}
 D_{m,J}=m^{1-2/q}J^{-2\beta},\qquad
 V_{m,J}=m\log(eH_0/m)+mJ.
\end{equation}
Thus $\log K\ge c_0V_{m,J}$, every $B\in\mathcal B$ has exactly $m$
nonzero rows, $\|B\|_F^2=mJ$, and
$\|B-B'\|_F^2\ge mJ/2$ for distinct packing elements.

To obtain a lower bound, we apply Lemma~\ref{lem:holder_fano_risk}. We first construct a set of hypothesis functions. We show that these functions are within the target class and that the conditions in Lemma~\ref{lem:holder_fano_risk} are satisfied.  
For $0<\tau\le\tau_0$, define
\begin{equation}\label{eq:phi_B_def}
 \phi_{B,h}^{\tau}
 =\tau m^{-1/q}\sum_{\ell=1}^J b_{h\ell}\widetilde\psi_{h\ell},
\end{equation}
\begin{equation}\label{eq:gB_def}
 g_B^\tau=\tau m^{-1/q}\sum_{h=1}^{H_0}\sum_{\ell=1}^J
 b_{h\ell}\widetilde v_{h\ell}.
\end{equation}
We show that $g_B^\tau \in\Gfull(C_R)$. All unselected heads are set to zero. In
Definition~\ref{def:ri_interaction_collection}\textup{(i)}, put zero coefficients on unselected
bumps. The resulting scalar sum has H\"older norm at most $C_b$ and
supremum norm at most $B_bL_0^{-\beta}$. Consequently we may choose
\[
 \tau_0^{-1}=\max\{1,C_b/L,B_b/B_\phi\},\qquad
 \theta_h=\frac{\tau}{\tau_0} m^{-1/q}\quad\text{on active heads}.
\]
For each active head, the choice of $\tau_0$ ensures that
$\phi_{B,h}^{\tau}\in\calC^\beta(L\theta_h,\bar a)$ and
$\|\phi_{B,h}^{\tau}\|_\infty\le B_\phi\theta_h$.
Set $\theta_h=0$ on inactive heads, whose activations are zero.
Since $\sum_h\theta_h^q=(\tau/\tau_0)^q\le1$,
we obtain $g_B^\tau\in\Gfull$.
Proposition~\ref{prop:sigma_interaction_collection} constructs this collection
using a $C_R$-compatible collection of matrix pairs in the sense of
Definition~\ref{def:compatible_matrix_collection}. Every hypothesis retains that
collection, with zero activations on unselected heads. Consequently its
representation satisfies the compatibility condition independently of the
chosen bump coefficients, and $g_B^\tau\in\Gfull(C_R)$.
The same collection with all activations zero represents $g_0=0$; include
it as an additional hypothesis.

Next, we show that the constructed hypothesis functions are well separated and bounded in norm. By the lower bound~\eqref{eq:ri_selected_lower} in
Lemma~\ref{lem:ri_rectangular_selection} and the packing distance
\eqref{eq:packing_separation} in Lemma~\ref{lem:matrix_packing},
\begin{align}
 \|g_B^\tau-g_{B'}^\tau\|_{L^2_\rho}^2
 &\ge \frac{c_b}{4}\tau^2m^{-2/q}(a_RJ)^{-(2\beta+1)}
       \|B-B'\|_F^2\notag\\
 &\ge \frac{c_b}{8}\tau^2a_R^{-(2\beta+1)}D_{m,J}.
 \label{eq:hypothesis_pairwise_separation}
\end{align}
The same calculation with $B'=0$ and $\|B\|_F^2=mJ$ proves separation
from zero. For each active head, the uniform bound on the value vectors
$\|W_hy\|_2\le\bar w$ gives a squared norm at most
$\bar w^2B_b^2\tau^2m^{-2/q}(a_RJ)^{-2\beta}$.
Summing and 
applying Definition~\ref{def:ri_interaction_collection}\textup{(iii)}, we obtain
\begin{equation}\label{eq:hypothesis_norm_upper}
 \|g_B^\tau\|_{L^2_\rho}^2
 \le U C_R\tau^2a_R^{-2\beta}D_{m,J},\qquad U=\bar w^2B_b^2.
\end{equation}

We move to bound the KL divergence. 
The input law is common to all hypotheses. Independence of the $M$
sequences, the chain rule for relative entropy, and Assumption ~2.1(B2) in the main text give
\[
 \KL(\mathbb P_{g_B^\tau},\mathbb P_0)
 \le c_\eta\sum_{s=1}^M
       \mathbb E\|R_{g_B^\tau}[X^s]\|_F^2.
\]
For a single sequence, Jensen's inequality gives
\[
 \|R_g[X]\|_F^2
 =\sum_{i=1}^N\left\|\frac1{N-1}\sum_{j\ne i}g(X_i,X_j)\right\|_2^2
 \le\frac1{N-1}\sum_{i=1}^N\sum_{j\ne i}\|g(X_i,X_j)\|_2^2.
\]
Taking expectations and using the pair law $\rho$ yields
$\mathbb E\|R_g[X]\|_F^2\le N\|g\|_{L^2_\rho}^2$. Therefore
\begin{equation}\label{eq:ri_kl}
 \KL(\mathbb P_{g_B^\tau},\mathbb P_0)
 \le c_\eta U MN C_R\tau^2a_R^{-2\beta}D_{m,J}.
\end{equation}

Fix $0<\alpha<1/8$ and set
\begin{equation}\label{eq:tau_choice}
 \tau^2=\min\left\{\tau_0^2,
 \frac{\alpha c_0}{c_\eta U}
 \frac{a_R^{2\beta}V_{m,J}}{MNC_RD_{m,J}}\right\}.
\end{equation}
Then every divergence in~\eqref{eq:ri_kl} is at most
$\alpha c_0V_{m,J}\le\alpha\log K$.
We can now apply Lemma~\ref{lem:holder_fano_risk} with the function class $\Gfull(C_R)$ and
$\delta^2=(c_b/32)\tau^2a_R^{-(2\beta+1)}D_{m,J}$.
Equations~\eqref{eq:hypothesis_pairwise_separation} and~\eqref{eq:tau_choice}
give
\[
 \inf_{\widehat g}\sup_{g\in\Gfull(C_R)}
 \mathbb E_g\|\widehat g-g\|_{L^2_\rho}^2
 \ge c\min\left\{
 a_R^{-(2\beta+1)}D_{m,J},\frac{V_{m,J}}{MNC_Ra_R}\right\}.
\]

Maximizing over $1\le m\le H_0$ and $J\ge1$ gives the bound with explicit
compatibility factors:
\begin{equation}\label{eq:ri_selected_preoptimized}
 \begin{aligned}
 &\inf_{\widehat g}\sup_{g\in\Gfull(C_R)}
 \mathbb E_g\|\widehat g-g\|_{L^2_\rho}^2\\
 &\quad\ge c\max_{\substack{1\le m\le H_0\\J\in\mathbb N,\ J\ge1}}
 \min\left\{
 a_R^{-(2\beta+1)}m^{1-2/q}J^{-2\beta},
 \frac{m\log(eH_0/m)+mJ}{MNC_Ra_R}
 \right\}.
 \end{aligned}
\end{equation}
Here the dependence on $C_R$ is explicit when the class, bump, and noise
parameters are held fixed.

Absorbing the factors $a_R^{-(2\beta+1)}$ and $(C_Ra_R)^{-1}$ from
\eqref{eq:ri_selected_preoptimized} into a positive constant depending
on the fixed $C_R$ gives
\begin{equation}\label{eq:ri_normalized_selected}
 \begin{aligned}
 &\inf_{\widehat g}\sup_{g_\star\in\Gfull(C_R)}
 \mathbb E_{g_\star}\|\widehat g-g_\star\|_{L^2_\rho}^2\\
 &\quad\ge c
 \max_{\substack{1\le m\le H_0\\J\in\mathbb N,\ J\ge1}}
 \min\left\{m^{1-2/q}J^{-2\beta},
       \frac{m\log(eH_0/m)+mJ}{MN}\right\}.
 \end{aligned}
\end{equation}
The definition $H_0=\max\{1,\lfloor H/(16C_R)\rfloor\}$ gives
\[
 \frac{H}{32C_R}\le H_0\le H.
\]
Indeed, when $H/(16C_R)\ge2$, its integer part is at least half its
value; otherwise the lower bound follows from $H_0\ge1$.

Fix any integers $1\le m\le H$ and $J\ge1$, and use
$m':=\min\{m,H_0\}$ in the preceding bound. Since $1-2/q<0$,
\[
 (m')^{1-2/q}J^{-2\beta}\ge m^{1-2/q}J^{-2\beta}.
\]
We also compare the counting terms. If $m\le H_0$, then $m'=m$ and
\begin{align*}
 \log(eH/m)
 &=\log(eH_0/m)+\log(H/H_0)\\
 &\le\log(eH_0/m)+\log(32C_R)\\
 &\le\log(32eC_R)\log(eH_0/m),
\end{align*}
where the last step uses $\log(eH_0/m)\ge1$.
If $m>H_0$, then
\[
 m'=H_0\ge\frac{m}{32C_R},\qquad
 \log(eH_0/m')=1,\qquad
 \log(eH/m)\le\log(32eC_R).
\]
Consequently, in both cases,
\[
 m'\log(eH_0/m')+m'J
 \ge
 \frac{m\log(eH/m)+mJ}{32C_R\log(32eC_R)}.
\]
Thus every choice with $m\le H$ corresponds to a choice
with $m'\le H_0$, losing only a positive factor depending on $C_R$.
Applying this comparison in \eqref{eq:ri_normalized_selected} and taking
the maximum over $m\le H$ and $J\ge1$ proves
\eqref{eq:ri_preoptimized}. The hypotheses used in the construction
still involve at most $H_0$ selected heads. Conversely, the $H_0$-head
maximum is no larger than the $H$-head maximum, so for fixed $C_R$ this
reduction preserves the order of the variational bound.
The conclusion for the full class follows from the inclusion
\[
 \Gfull(C_R)\subseteq\Gfull.
\]
\end{proof}

\subsection{Proof of the matrix packing lemma}
Here $P\ge1$ is an arbitrary integer denoting the number of candidate rows.
The Gram-matrix construction in Section~\ref{sec:proof_preoptimized_lower_bound} uses $P=H_0$.

This section provides a proof for the following matrix packing
lemma.

\begin{lemma}[Support-sign matrix packing]
\label{lem:matrix_packing}
Let $P\ge1$, $1\le m\le P$, and $J\ge1$ be integers. There exists a collection
$\calB\subset\{-1,0,1\}^{P\times J}$ such that every $B\in\calB$ has exactly
$m$ nonzero rows and
\begin{align}
\log|\calB|
&\ge
c_0\left(m\log\frac{eP}{m}+mJ\right),
\label{eq:packing_cardinality}\\
\norm{B-B'}_F^2
&\ge
\frac{mJ}{2},
\qquad B\ne B',
\label{eq:packing_separation}
\end{align}
where $c_0>0$ is universal. 
\end{lemma}

The proof follows the strategy in \cite{yuan2016minimax} and uses two main lemmas which we present here without proof. One is the Varshamov--Gilbert (see \cite[Lemma 2.9]{tsybakov2008introduction} for the proof), and the other appears in
\cite[Lemma~4.10]{Massart2007Concentration} which we refer to as the fixed-weight Varshamov--Gilbert. 

\begin{lemma}[Fixed-weight Varshamov--Gilbert packing]
\label{lem:varshamov_gilbert_fixed_weight}
Let $\{0,1\}^N$ be equipped with Hamming distance $\delta(x,y):=\sum_{i=1}^N |x_i-y_i|$. For
$1\le D<N$ define the fixed-weight shell
\[
\{0,1\}^N_D:=\{x\in\{0,1\}^N:\delta(0,x)=\sum_{i=1}^N |x_i|=D\}.
\]
For every $\alpha,\gamma\in(0,1)$ with $D\le\alpha\gamma N$, there exists a subset
$\Theta\subset\{0,1\}^N_D$ such that
\begin{align}
\delta(\theta,\theta')&>2(1-\alpha)D,
\qquad \theta\neq\theta',\ \theta,\theta'\in\Theta,
\label{eq:VG_fixed_distance}\\
\ln|\Theta|&\ge c_{\alpha,\gamma} D\ln\frac{N}{D},
\label{eq:VG_fixed_cardinality}
\end{align}
where $c_{\alpha,\gamma}:=\frac{\alpha}{-\ln(\alpha\gamma)}\big(-\ln\gamma+\gamma-1\big)$.
\end{lemma}

\begin{lemma}[Varshamov--Gilbert packing]
\label{lem:varshamov_gilbert}
Let $\{0,1\}^D$ be equipped with the Hamming distance. Given any
$\alpha\in(0,1)$, there exists a subset $\Theta\subset\{0,1\}^D$ such that
\begin{align}
\delta(\theta,\theta') &> (1-\alpha)D/2
\quad\text{for every distinct }\theta,\theta'\in\Theta,
\label{eq:VG_distance}\\
\ln|\Theta| &\ge c_{\alpha} D/2,
\label{eq:VG_cardinality}
\end{align}
where $c_{\alpha}:=(1+\alpha)\ln(1+\alpha)+(1-\alpha)\ln(1-\alpha)$.
In particular, $c_{\alpha}>1/4$ when $\alpha=1/2$.
\end{lemma}

We can now prove Lemma~\ref{lem:matrix_packing}.

\begin{proof}[Proof of Lemma~\ref{lem:matrix_packing}]
We split the proof into two cases $m\le P/2$ and $P/2<m\le P$.

\paragraph*{Case 1: $m\le P/2$}
The construction has two independent layers: a support layer, which selects
the $m$ active rows, and a sign layer, which selects the $\{\pm1\}$ pattern
inside those rows.

\emph{Support layer.}
Identify each support $S\subset[P]$ with $|S|=m$ with its indicator vector
$\omega(S)\in\{0,1\}^{P}$, so that $\|\omega(S)\|_1=m$ and
\[
\delta(\omega(S),\omega(S')) = |S\setminus S'|+|S'\setminus S| = |S\triangle S'|.
\]
We write $S\triangle S':=(S\setminus S')\cup(S'\setminus S)$ for the symmetric difference of supports.
Thus, supports of size $m$ correspond to the fixed-weight shell
\[
\{0,1\}^{P}_m := \{\omega\in\{0,1\}^{P}:\|\omega\|_1=m\}.
\]
Apply Lemma~\ref{lem:varshamov_gilbert_fixed_weight} with
$N=P$, $D=m$, $\alpha=3/4$ and
\[
\gamma:=\max\left\{\frac13,\frac{4m}{3P}\right\}.
\]
Since $m\le P/2$, we have $\gamma\in[1/3,2/3]$ and
\[
m\le \alpha\gamma P.
\]
Hence the fixed-weight lemma gives a set
$\Theta\subset\{0,1\}^{P}_m$ such that
\[
\delta(\theta,\theta')
>
2(1-\alpha)m
=
\frac m2,
\qquad
\theta\neq\theta',
\]
and \eqref{eq:VG_fixed_cardinality} implies that 
\begin{align*}
    \log|\Theta|\ge c_{\alpha,\gamma}m\log\frac{P}{m}\ge
C_\Theta m\log\frac{P}{m}\,,
\end{align*}
for some $C_\Theta>0$ independent of $P,m$, and $J$.
If $\omega(S)\in\Theta$, then we must have $|S|=m$ by definition. Let
\[
\mathcal S_{\Theta} := \{S\subset[P]: |S|=m,\ \omega(S)\in\Theta\}.
\]
Then,
\[
|S\triangle S'|
=
\delta(\omega(S),\omega(S'))
>
\frac m2,
\qquad S\neq S',\quad S,S'\in\mathcal S_{\Theta},
\]
and
\[
\log|\mathcal S_{\Theta}| =\log|{\Theta}|
\ge
C_\Theta m\log\frac{P}{m}.
\]

\emph{Sign layer.}
Apply Lemma~\ref{lem:varshamov_gilbert} with dimension $D=mJ$ and
$\alpha=1/2$. There exists $\Lambda\subset\{0,1\}^{D}$ such that
\[
\log|\Lambda|\ge \frac{D}{8}= \frac{mJ}{8};  \quad 
\delta(\theta,\theta')>\frac{D}{4}=\frac{mJ}{4},
\qquad \forall \theta\neq\theta' \in \Lambda. 
\]
For $\theta=(\theta_1,\ldots,\theta_{mJ})\in\Lambda$, define
$\Gamma(\theta)\in\{\pm1\}^{m\times J}$ by
\[
\Gamma(\theta)_{a,k}
:=
2\theta_{(a-1)J+k}-1,
\qquad
1\le a\le m,\quad 1\le k\le J.
\]
Set
\[
\mathcal M:=\{\Gamma(\theta):\theta\in\Lambda\}.
\]
If $G=\Gamma(\theta)$ and $G'=\Gamma(\theta')$ with $\theta\neq\theta'$,
then
\[
\|G-G'\|_F^2 = 4\delta(\theta,\theta') > mJ.
\]
Moreover, 
\[
\log|\mathcal M|=\log|\Lambda|\ge mJ/8.
\]
For $S=\{h_1<\cdots<h_m\}\in\mathcal S_{\Theta}$ and
$G\in\mathcal M$, define $B(S,G)\in\{-1,0,1\}^{P\times J}$ by
\[
B(S,G)_{h,k}
:=
\begin{cases}
G_{a,k} & h=h_a\quad S=\{h_1<\cdots<h_m\}\\
0 & h\notin S
\end{cases}
\qquad 1\le h\le P,\quad 1\le k\le J.
\]
Let
\[
\mathcal B:=\{B(S,G):S\in\mathcal S_{\Theta},\ G\in\mathcal M\}.
\]
The map $(S,G)\mapsto B(S,G)$ is injective, and hence
\[
\log|\mathcal B|
=
\log|\mathcal S_{\Theta}|+\log|\mathcal M|
\ge
C_\Theta m\log\frac{P}{m}+\frac{mJ}{8}.
\]
Since $m\le P/2$, we have
$\log(eP/m)=1+\log(P/m)\le C\log(P/m)$ for a universal constant $C$.
Therefore, for a sufficiently small universal $c_0>0$,
\[
\log|\mathcal B|
\ge
c_0\left(m\log\frac{eP}{m}+mJ\right).
\]

It remains to prove separation. Let $B=B(S,G)$ and $B'=B(S',G')$ be
distinct. 
If $S=S'$, then $G\neq G'$, and
\[
\|B-B'\|_F^2
=
\|G-G'\|_F^2
>
mJ.
\]
If $S\neq S'$, then every row in $S\triangle S'$ is active in exactly one
of $B,B'$. Each such row contributes exactly $J$ to the squared Frobenius
distance. Hence
\[
\|B-B'\|_F^2
\ge
J|S\triangle S'|
>
\frac{mJ}{2}.
\]
This proves Case 1. 

\paragraph*{Case 2: $P/2<m\le P$}
In this range, the support is no longer sparse. We therefore fix one support
$S_0\subset[P]$ with $|S_0|=m$ and pack only the signs on
$S_0\times[J]$. 
Applying Lemma~\ref{lem:varshamov_gilbert} with dimension $D=mJ$ and
$\alpha=1/2$ exactly as above gives a set
$\mathcal M\subset\{\pm1\}^{m\times J}$ satisfying
\begin{equation}\label{eq:case2_sign_cardinality}
\log|\mathcal M|
\ge
\frac{mJ}{8}.
\end{equation}
Define $\mathcal B$ by placing each $G\in\mathcal M$ on the fixed support
$S_0$ and setting all other rows to zero: $\mathcal B :=\{B(S_0,G):\ G\in\mathcal M\}$. 
Then every $B\in\mathcal B$ has
exactly $m$ nonzero rows and
\[
\|B-B'\|_F^2=\|G-G'\|_F^2>mJ\ge \frac{mJ}{2}.
\]
Moreover, since $m>P/2$ and $J\ge1$,
\[
\log\frac{eP}{m}\le \log(2e)
\]
and since $J\ge 1$
\[
m\log\frac{eP}{m}+mJ\le (1+\log(2e))mJ.
\]
Hence, for some universal $c_0>0$
\begin{equation} \label{eq:final_m_larger_H_2}
\log|\mathcal B|
\ge
c_0\left(m\log\frac{eP}{m}+mJ\right).
\end{equation}
Combining the two cases proves the lemma.
\end{proof}
\subsection{Fano risk lower bound}
The following lemma is a standard result in statistical learning theory that provides a lower bound on the minimax risk of a hypothesis test; it relies on the lemma proven in \cite[Corollary~2.6]{tsybakov2008introduction}.

\begin{lemma}[Lower bound for hypothesis test error]\label{lemma:tsybakov} 
	Let $\Theta= \{\theta_k\}_{k=0}^K$ with $K\geq 2$ be a set of $2s$-separated hypotheses, i.e., $d(\theta_k,\theta_{k'})\geq 2s>0$ for all $ 0\leq k<k'\leq K$, for a given metric $d$ on $\Theta$.  Denote $\P_{k}=\P_{\theta_k}$ and suppose they satisfy $\P_{k}\ll \P_{0}$ for each $ k\geq 1$ and 
			\begin{equation}\label{Ineq:Kullback}
				\frac{1}{K+1} \sum_{k=1}^K \KL(\P_{k}, \P_{0}) \leq \alpha \log(K)  \quad \text{with } 0<\alpha<1/8 .
			\end{equation}
	Then, the average probability of the hypothesis testing error has a lower bound:  
	   \begin{equation}\label{Main:Lower_bd}
		   \inf_{k_{\textup{test}}} \frac{1}{K+1} \sum_{k=0}^K \P_{k}\big(k_{\textup{test}} \neq k  \big) \geq \frac{\log(K+1)-\log(2)}{\log(K)}-\alpha  , 
	   \end{equation}
	   where $\inf_{k_{\textup{test}}}$ denotes the infimum over all tests.  
\end{lemma}
This Lemma can then be used to lower bound the risk. The key idea is to first reduce the lower bound to a finite set of hypotheses, then use Lemma~\ref {lemma:tsybakov} to lower bound the average probability of the hypothesis-testing error, and finally take the infimum over all estimators to obtain the lower bound. This result is known in the literature as the Fano method; we provide the proof for completeness. The technique is also described in \cite{tsybakov2008introduction}. 

\begin{lemma}[Fano risk lower bound]
\label{lem:holder_fano_risk}
Let $\mathcal F$ be a function class and let
$K\ge2$ and $\calG = \{g_0:=0,g_1,\ldots,g_K\}\subseteq\mathcal F$ satisfy
\begin{equation} \label{eq:hypotheses_seperation_fano}
\norm{g_k-g_\ell}_{L^2_\rho}^2\ge4\delta^2,
\qquad 0\le k<\ell\le K
\end{equation}
and
\begin{equation} \label{eq:KL_inequality_fano}
\frac1K\sum_{k=1}^K\KL(\P_{g_k},\P_{g_0})
\le
\alpha\log K
\qquad\text{for some }0<\alpha<1/8.
\end{equation}
Then 
\[
\inf_{\widehat g}\sup_{g\in\mathcal F}
\EE_g\norm{\widehat g-g}_{L^2_\rho}^2
\ge
c\delta^2,
\]
where the infimum is over all measurable estimators, $c>0$ depends only on $\alpha$ and $\P_g$ is the law of 
$\calD_M=\{(X^m,Y^m)\}_{m=1}^M$ generated by the observation model and $\EE_g
$ denotes its expectation.

\end{lemma}

\begin{proof}
Fix an estimator $\widehat g$, reducing the supremum to the finite set of hypotheses $\calG$
\[
   \sup_{g\in\mathcal F}\, 
    \EE_g\norm{\widehat g-g}_{L^2_\rho}^2 \ge\sup_{g\in\calG}\EE_g\norm{\widehat g-g}_{L^2_\rho}^2,
\]
define the closest-hypothesis test
\[
\widehat k := \argmin_{0\le \ell\le K} \norm{\widehat g-g_\ell}_{L^2_\rho}.
\]
If the true index is $k$ and
$\norm{\widehat g-g_k}_{L^2_\rho}<\delta$, then for every $\ell\neq k$,
\[
\norm{\widehat g-g_\ell}_{L^2_\rho}
\ge
\norm{g_k-g_\ell}_{L^2_\rho}
-
\norm{\widehat g-g_k}_{L^2_\rho}
>
2\delta-\delta
=
\delta,
\]
so the closest-hypothesis test must satisfy $\widehat k=k$. Thus
\[
\{\widehat k\neq k\}
\subseteq
\{\norm{\widehat g-g_k}_{L^2_\rho}\ge\delta\}.
\]
Therefore, by applying the Markov inequality,
\[
\EE_{g_k}\norm{\widehat g-g_k}_{L^2_\rho}^2
\ge
\delta^2\P_{g_k}(\widehat k\neq k).
\]
Averaging over $k=0,\ldots,K$ and bounding the supremum from below by the average,
\begin{equation}\label{eq:fano_avg_to_test}
\sup_{g\in\calG}\EE_g\norm{\widehat g-g}_{L^2_\rho}^2
\ge
\frac1{K+1}\sum_{k=0}^K\EE_{g_k}\norm{\widehat g-g_k}_{L^2_\rho}^2
\ge
\frac{\delta^2}{K+1}\sum_{k=0}^K\P_{g_k}(\widehat k\neq k).
\end{equation}
By \eqref{eq:KL_inequality_fano}, since $\tfrac1{K+1}\le\tfrac1K$,
\[
\frac{1}{K+1}\sum_{k=1}^K\KL(\P_{g_k},\P_{g_0})
\le
\frac{1}{K}\sum_{k=1}^K\KL(\P_{g_k},\P_{g_0})
\le
\alpha\log K,
\]
using Lemma~\ref{lemma:tsybakov} on the $2\delta$-separated family
$\{g_0,\ldots,g_K\}$ with the test $\widehat k$  yields
\[
\frac{1}{K+1}\sum_{k=0}^K\P_{g_k}(\widehat k\neq k) \ge \frac{\log(K+1)-\log 2}{\log K}-\alpha.
\]
Thus, we have a constant depending only on $\alpha$ (using $0<\alpha<1/8$). Combining with
\eqref{eq:fano_avg_to_test},
\[
\sup_{g\in\calG}\EE_g\norm{\widehat g-g}_{L^2_\rho}^2 \ge c\delta^2.
\]
Taking the infimum over $\widehat g$ completes the proof.
\end{proof}

\section{Details of the numerical simulations} \label{app:simulation_details}

This appendix gives the additional details of the experiments summarized in Section~\ref{sec:simulations}.

\subsection{Nonparametric Simulations}\label{app:simulation_nonparametric}
Here we test the estimation error for a setting with known matrices $A_\star^h, W_\star^h$ and estimated functions $\phi_\star^h$. 

To remove the effects of optimization error, we construct a setting in which the optimal solution can be derived without optimization; consider $\beta=3/2$, so $q_{\text{c}}=1/2$ and the predicted sample-size slope on the log scale is $-3/4$. We consider a uniform law of the tokens $X\sim\mathrm{Unif}([-1,1]^3)$,
with independent coordinates, for training, validation and testing.
Set $N=8$,
$A_h=e_1e_2^\top$ and $W_h=e_he_3^\top$. The dimensions are
$d=3$ and $d_V=8$ for every tested $H\in\{1,2,4,8\}.$ Since the value matrices $W_h^\star$ are orthogonal, we get $C_R=1$. We construct the scalar functions as a multiscale expansion in cubic B-splines, with coefficients that decay across scales:

\begin{equation}\label{eq:num_fixed_rough_target}
\begin{aligned}
  \phi_h(t) &= \theta_h f_h((t+1)/2),\\
  f_h(u) &= \sum_{j=0}^{12} 2^{-3j/2}\eta_{h,j}
  \sum_{k=-3}^{2^j-1}(-1)^k B_3(2^j u-k).
\end{aligned}
\end{equation}

Here $B_3$ is the normalized cubic B-spline supported on $[0,4]$, $j$ denotes the scale, and $k$ denotes the translation. The factor $2^{-3j/2}$ controls the decay of the coefficients toward finer scales.
For each head $h$, we set $\eta_{h,0}=1$ and choose the signs at
scales $j\geq 1$ by cyclically repeating a head-specific triple.

The triples for heads $h=1,\ldots,8$, in order, are
\[
  (+,+,+),\; (-,+,+),\; (+,-,+),\; (-,-,+),\;
  (+,+,-),\; (-,+,-),\; (+,-,-),\; (-,-,-),
\]
where $+$ and $-$ denote $+1$ and $-1$, respectively.
Thus, if head $h$ has triple $(s_{h,1},s_{h,2},s_{h,3})$, then
\[
  \eta_{h,j}=s_{h,\,1+((j-1)\bmod 3)}, \qquad j=1,\ldots,12.
\]
These sign sequences are held fixed across all experimental
settings and repetitions.

To verify the common H\"older bound, write $F_{h,j}$ for the scale-$j$
summand in \eqref{eq:num_fixed_rough_target}. Since $|\eta_{h,j}|=1$, uniformly in $h$ we have
\[
 \|F_{h,j}'\|_\infty\le C2^{-j/2},\qquad
 \|F_{h,j}''\|_\infty\le C2^{j/2}.
\]
Let $\delta=|u-v|\in(0,1]$ and choose the integer $j_0\ge0$ so that
$2^{j_0}\delta\le1<2^{j_0+1}\delta$.
For the coarse scales $j\le j_0$, the mean value theorem bounds the
derivative increment by $\delta\|F_{h,j}''\|_\infty$.
For the fine scales $j>j_0$, we instead use
$2\|F_{h,j}'\|_\infty$, since the derivative itself is small.
Extending the resulting nonnegative sums beyond the cutoff if necessary,
we obtain
\[
\begin{aligned}
 |f_h'(u)-f_h'(v)|
 &\le C\delta\sum_{j=0}^{j_0}2^{j/2}
       +C\sum_{j=j_0+1}^{\infty}2^{-j/2}\\
 &\le C\bigl(\delta 2^{j_0/2}+2^{-j_0/2}\bigr)
 \le C\delta^{1/2}.
\end{aligned}
\]
This gives $\phi_h\in\calC^{3/2}(L\theta_h,1)$.
The target in \eqref{eq:num_fixed_rough_target} is computed using
levels $j=0,\ldots,12$, so its finest spline grid has spacing $2^{-12}$.

\paragraph*{Fitting}
For a candidate function $v$, define its prediction on sequence $m$ by the aggregation operator
\[
 (R_v^m)_i=\frac1{N-1}\sum_{j\ne i}
 v\!\left(\frac{X_{i,1}^mX_{j,2}^m+1}{2}\right)X_{j,3}^m,
 \qquad i=1,\ldots,N.
\]
For $J\in\mathcal J:=\{1,2,4,\ldots,1024\}$, let $\mathcal V_J$
be the space of functions that are linear polynomials on each of the
$J$ equal intervals partitioning $[0,1]$:
\[
 \mathcal V_J=\left\{\sum_{b=1}^J(a_b+c_bu)\mathbf1_{I_{J,b}}(u):
 a_b,c_b\in\mathbb R\right\}.
\]
We fit each head using all outputs of the training sequences:
\[
 \widehat f_{h,J}\in\underset{v\in\mathcal V_J}{\arg\min}\,
 \frac1{MN}\sum_{m=1}^M\sum_{i=1}^N
       \bigl(Y_{i,h}^m-(R_v^m)_i\bigr)^2.
\]
Each fit is solved by linear least squares.

We use validation to choose the resolution $J$; the theoretically optimal resolution depends
on head strengths and approximation constants that are unknown to the
estimator. An independent sample of $M$ validation sequences selects
the resolution or the zero function:
\[
\begin{aligned}
 \mathcal C_h&=\{0\}\cup\{\widehat f_{h,J}:J\in\mathcal J\},\\
 \widehat f_h&\in\underset{v\in\mathcal C_h}{\arg\min}\,
 \frac1{MN}\sum_{m=1}^M\sum_{i=1}^N
 \bigl(Y_{i,h}^{m,\mathrm{val}}
       -(R^{m,{\mathrm{val}}}_v)_i\bigr)^2.
\end{aligned}
\]

Each repetition uses $M$ training sequences and $M$ validation sequences.
The plotted $M$ refers to the number of training sequences. We use $R=80$ repetitions
for each setting, keeping the target fixed.
For the sweep in Figure~\ref{fig:simulation_nonparametric}(c), we fix
$M=10^6$ and use
\[
 q=0.35+0.05k,\quad k=0,\ldots,13,
 \qquad H\in\{1,2,4,8\}.
\]
The construction, fitting procedure and test evaluation are unchanged
across these settings.

\paragraph*{Risk and numerical checks}
For each repetition, draw $n_{\mathrm{test}}=2^{20}$  test token
pairs $(X_\ell^{\mathrm{test}},\allowbreak\widetilde X_\ell^{\mathrm{test}})$,
independently from $\mathrm{Unif}([-1,1]^3)$ and independently of training
and validation. The same test pairs are reused across $(M,H,q,s)$ within
a repetition. Set
\[
 U_\ell^{\mathrm{test}}
 =\frac{X_{\ell,1}^{\mathrm{test}}\widetilde X_{\ell,2}^{\mathrm{test}}+1}{2},
 \qquad V_\ell^{\mathrm{test}}=\widetilde X_{\ell,3}^{\mathrm{test}}.
\]
Orthogonal value directions give the empirical interaction risk
\[
 \widehat{\mathcal E}^{\mathrm{test}}_{r,s}(M,H,q)
 =\frac{1}{n_{\mathrm{test}}}\sum_{\ell=1}^{n_{\mathrm{test}}}
 (V_\ell^{\mathrm{test}})^2\sum_{h=1}^H
 \bigl(\widehat f_h^{(r,s)}(U_\ell^{\mathrm{test}})
       -\theta_h^{(s,q)}f_h(U_\ell^{\mathrm{test}})\bigr)^2,
\]
where $\theta_h^{(s,q)}=s^{-1/q}\mathbf1_{\{h\le s\}}$,
$r$ indexes repetitions, and $s$ is the number of nonzero target heads.
This compares fitted interactions with the noiseless target on actual
test token pairs. Test data are used only after validation has selected
the estimator. We average over repetitions before maximizing over
tested supports:
\[
 \widehat{\mathcal E}(M,H,q)
 =\max_{s\in\{1,2,4,8\}:\,s\le H}
       \frac1R\sum_{r=1}^R
       \widehat{\mathcal E}^{\mathrm{test}}_{r,s}(M,H,q).
\]
Panels~(a)--(b) report $\widehat{\mathcal E}(M,H,q)$, whereas panel~(c)
reports
\[
 \widehat{\mathcal E}_{\mathrm{RMS}}(M,H,q)
 =\sqrt{\widehat{\mathcal E}(M,H,q)}.
\]
Thus the norm label in panel~(c) denotes a root-mean-square $L^2_\rho$
interaction error over repetitions, maximized over tested supports.

\subsection{Parametric matrix estimation}\label{app:simulation_parametric}
With known activations $\phi_h(t)=H^{-1}\cos(t)$, define
\[
 g_{A,W}(x,y)=\frac1H\sum_{h=1}^H\cos(x^\top A_hy)W_hy.
\]
For each fixed $(d,H,M)$, all $2Hd^2$ matrix entries are fitted jointly
using $M$ independent sequences of $N=8$ tokens. The tokens are
independent and uniform on $[-1,1]^d$, and the observed outputs are taken with independent
Gaussian noise with covariance $\sigma^2 I_d$, where $\sigma=0.02$.
We use L-BFGS-B to minimize the nonlinear least-squares objective numerically,
\[
 L_M(A,W)=\frac1{MN}\sum_{m=1}^M\sum_{i=1}^N
 \left\|Y_i^m-\frac1{N-1}\sum_{j\ne i}
 g_{A,W}(X_i^m,X_j^m)\right\|_2^2,
\]
subject to the entrywise bounds $|(A_h)_{ab}|\le4$ and
$|(W_h)_{ab}|\le2$.

The target matrices are generated once from Gaussian entries and
rescaled to $\|A_h^\star\|_F=3$ and $\|W_h^\star\|_F=1$.
For the primary fits, initialization is
\[
 A_h^{(0)}=A_h^\star+\frac{0.05\cdot3}{d}G_h,
 \qquad
 W_h^{(0)}=W_h^\star+\frac{0.05}{d}E_h,
\]
where $G_h,E_h$ have independent standard Gaussian entries. This gives
relative root-mean-squared Frobenius perturbations of $5\%$ and focuses
the experiment on local statistical accuracy. 

Interaction risk is evaluated on $n_{\mathrm{test}}=2^{20}$ independent
test token pairs $(x_r,y_r)$ sampled from the same law as training.

\[
 \widehat{\mathcal E}
 =\frac{1}{n_{\mathrm{test}}}\sum_{r=1}^{n_{\mathrm{test}}}
 \bigl\|g_{\widehat A,\widehat W}(x_r,y_r)
             -g_{A^\star,W^\star}(x_r,y_r)\bigr\|_2^2.
\]
The main figures report the primary fits over 24 independent repetitions
per setting; the scalar functions remain known throughout.

\paragraph*{Theoretical slope guides}
Dashed lines in Figure~\ref{fig:simulation_matrices} indicate the
squared-error scalings $M^{-1}$, $D$, and $H$ in panels (a)--(c),
respectively. These correspond to slopes $-1$, $+1$, and $+1$ on
log--log axes. Their vertical positions are chosen for visibility;
only their slopes serve as references.

\end{document}